\documentclass{article} % For LaTeX2e
\PassOptionsToPackage{table}{xcolor} % ensure [table] before any package loads xcolor
\usepackage{iclr2027_conference,times}

\usepackage{amsmath,amsfonts,bm}

\def\eqref#1{equation~\ref{#1}}
\def\1{\bm{1}}

\DeclareMathAlphabet{\mathsfit}{\encodingdefault}{\sfdefault}{m}{sl}
\SetMathAlphabet{\mathsfit}{bold}{\encodingdefault}{\sfdefault}{bx}{n}

\newcommand{\E}{\mathbb{E}}

\newcommand{\KL}{D_{\mathrm{KL}}}
\newcommand{\Var}{\mathrm{Var}}

\usepackage[T1]{fontenc}
\usepackage{amsmath,amssymb,amsthm}
\usepackage{thmtools,thm-restate}
\usepackage{mathtools}
\usepackage{microtype}
\usepackage[hidelinks]{hyperref}
\usepackage{url}
\usepackage{xspace}
\xspaceaddexceptions{\,} % so "\wbc\,+\," does not pick up a stray word space
\usepackage{xcolor} % [table] option passed in main.tex via \PassOptionsToPackage
\usepackage{graphicx}
\usepackage{needspace}
\usepackage{booktabs}
\usepackage{placeins}
\usepackage{pifont}
\usepackage{multirow}
\usepackage{subcaption}
\usepackage{capt-of}   % \captionof for tables typeset inside a minipage
\definecolor{HighlightGray}{gray}{0.85} % Highlighted row (Diana, our method)
\definecolor{StripeGray}{gray}{0.95}    % Row striping
\definecolor{ConceptBlue}{HTML}{2E5FA3} % concept figure: domain-typical
\definecolor{ConceptRed}{HTML}{B03A34}  % concept figure: memorized
\definecolor{DeltaGray}{gray}{0.90}     % Delta rows (after Rho-1's shaded Delta cells)
\definecolor{TableHead}{HTML}{E3E7EB}
\definecolor{TableGroup}{gray}{0.93}
\definecolor{TableStripe}{gray}{0.965}
\definecolor{TableAccent}{HTML}{DCE7F0}
\colorlet{TableDiana}{ConceptRed!10}
\colorlet{TableFocus}{black!5}
\newcommand{\dianatablestyle}{\fontsize{9}{11}\selectfont\renewcommand{\arraystretch}{1.02}}
\newcommand{\uncert}[1]{\,{\scriptsize$\pm$\,#1}}

\newcount\dianatablefitpass
\newcommand{\dianafitwidth}[2]{%
  \def\dianatablecontent{#2}%
  \dianatablefitpass=0%
  \loop
    \sbox0{\dianatablecontent}%
    \ifdim\wd0<\linewidth
      \addtolength{\tabcolsep}{\dimexpr(\linewidth-\wd0)/#1\relax}%
    \fi
    \advance\dianatablefitpass by 1%
  \ifnum\dianatablefitpass<8\repeat
  \dianatablecontent}
\newcommand{\cmark}{{\color{black!75}\ding{51}}}
\newcommand{\xmark}{{\color{black!35}\ding{55}}}
\newcommand{\priorbest}[1]{\underline{#1}}
\newcommand{\oursbest}[1]{\textbf{#1}}
\renewcommand{\arraystretch}{1.18}
\newcommand{\fittable}[1]{%
  \sbox0{#1}%
  \ifdim\wd0>\textwidth \resizebox{\textwidth}{!}{\usebox0}\else \usebox0 \fi}
\usepackage{enumitem}
\usepackage{tikz}
\usetikzlibrary{arrows.meta, positioning, calc, fit, backgrounds, shapes.geometric, decorations.pathreplacing, patterns}
\usepackage{pgfplots}
\pgfplotsset{compat=1.18}
\usepackage[ruled,vlined,linesnumbered]{algorithm2e}
\usepackage{wrapfig}
\usepackage{appendix}
\usepackage{cleveref}
\renewcommand{\autoref}{\Cref}
\crefname{appendix}{appendix}{appendices}
\Crefname{appendix}{Appendix}{Appendices}
\crefname{subappendix}{appendix}{appendices}
\Crefname{subappendix}{Appendix}{Appendices}
\crefname{subsubappendix}{appendix}{appendices}
\Crefname{subsubappendix}{Appendix}{Appendices}\usepackage[normalem]{ulem}
\renewcommand{\sectionautorefname}{\S\kern-0.30em}
\renewcommand{\subsectionautorefname}{\S\kern-0.30em}
\renewcommand{\subsubsectionautorefname}{\S\kern-0.30em}

\newcommand{\mypara}[1]{\vspace*{0.04in}\noindent\textbf{#1.} \xspace}
\newcommand{\rev}[1]{#1}
\newcommand{\revcolor}{} % rebuttal definition: \color{blue}

\newcommand{\ourmethod}{\textsc{Diana}\xspace}
\newcommand{\wbc}{\textsc{WBC}\xspace}
\newcommand{\olmoe}{\textsc{OLMoE}\xspace}
\newcommand{\pythia}{\textsc{Pythia}\xspace}

\newcommand{\mtarget}{\ensuremath{\mathcal{M}^{\mathrm{T}}}\xspace}
\newcommand{\mref}{\ensuremath{\mathcal{M}^{\mathrm{R}}}\xspace}
\newcommand{\ptarget}{\ensuremath{p^{\mathrm{T}}}\xspace}
\newcommand{\pref}{\ensuremath{p^{\mathrm{R}}}\xspace}

\newcommand{\gain}{\ensuremath{G}\xspace}                       % gain function G(v)=log p^T/p^R
\newcommand{\nullvar}{\ensuremath{\sigma^2}}                    % target-weighted gain variance
\newcommand{\scal}{\ensuremath{s}\xspace}                       % centered gain s_j = G_j^{obs} - mu_j
\newcommand{\pcal}{\ensuremath{\tilde{s}}\xspace}               % variance-weighted centered gain (Diana)

\providecommand{\E}{\mathop{\mathbb{E}}}
\providecommand{\KL}{\mathop{\mathrm{KL}}}
\providecommand{\Var}{\mathop{\mathrm{Var}}}

\crefname{theorem}{theorem}{theorems}
\Crefname{theorem}{Theorem}{Theorems}

\crefname{proposition}{proposition}{propositions}
\Crefname{proposition}{Proposition}{Propositions}
\newtheorem{lemma}{Lemma}
\crefname{lemma}{lemma}{lemmas}
\Crefname{lemma}{Lemma}{Lemmas}

\usepackage{todonotes}

\title{\ourmethod: Calibrating the Per-Token Null for\\ Membership Inference on Fine-Tuned LLMs}

\author{Yuetian Chen$^{1}$, Yuntao Du$^{1}$, Kaiyuan Zhang$^{2}$, Daniel Zhang$^{1}$, \\
\textbf{Charles Fleming$^{3}$, Ashish Kundu$^{3}$, Bruno Ribeiro$^{1}$, \& Ninghui Li$^{1}$} \\
$^{1}$Purdue University \quad $^{2}$Rutgers University \quad $^{3}$Cisco Research}

\iclrfinalcopy % arXiv preprint. Comment out to return to the anonymous submission layout.

\begin{document}

\maketitle

\begin{abstract}
Membership inference attacks on language models detect whether a specific text was included in the training data. 
Fine-tuning on a domain complicates this task: an increase in a token's log-probability over the pre-trained model, which we call its gain, may reflect domain-level learning rather than memorization of the target sequence itself, inflating false positives in reference-based attacks. 
We introduce \ourmethod (\textbf{D}istribution-\textbf{I}nformed \textbf{A}ttacks with \textbf{N}ull \textbf{A}djustment), a plug-and-play calibration that isolates memorization from domain adaptation. 
Our two key observations are: (i) for non-members, the target model's own next-token distribution approximates the domain distribution. This motivates centering: subtracting the target-weighted mean gain over possible next tokens from the observed gain. 
(ii) Under our modeling assumptions, the centered gain has zero conditional mean for non-members and positive conditional mean for members. To account for differences in background variability, \ourmethod divides the centered gain by the regularized gain variance to obtain a calibrated gain. 
Hence, \ourmethod requires only the log-probabilities of the target and pre-trained models---no auxiliary data or additional training---and integrates with any reference-based attacks, which then aggregate the calibrated gains under their original rules. 
Across six corpora, \textsc{Ratio}$+$\ourmethod achieves $4.2\times$ the mean true-positive rate of \textsc{Ratio} at a $0.1\%$ false-positive rate and outperforms all evaluated prior attacks on every corpus.

\end{abstract}

\section{Introduction}
\label{sec:intro}

\begin{figure*}[!!t]
\centering
\includegraphics[width=\linewidth]{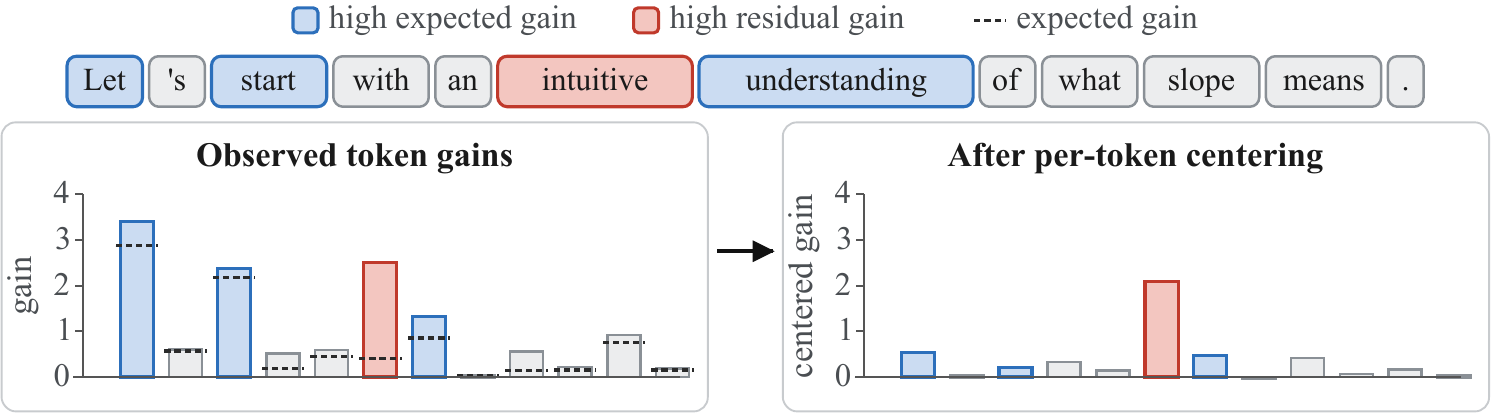}
\vspace{-15pt}
\caption{\textbf{Recurring tutorial language can mimic membership evidence.} In $10{,}000$ held-out Cosmopedia-Khan Academy documents~\citep{benallal2024cosmopedia}, \emph{Let's start} appears in $17.5\%$ and \emph{understanding} in $67.2\%$ (case-insensitive counts). \emph{Left:} observed gains in a member sentence; dashed lines show the expected gain over possible next tokens under the target at each prefix. \emph{Right:} subtracting that baseline from every token, before variance weighting. The gain on \emph{Let} falls from $3.41$ to $0.53$ nats, while \emph{intuitive} retains $2.09$ of its $2.50$ nats, a larger excess over its local baseline. \ourmethod computes these baselines from model outputs, without corpus-frequency information.}
\label{fig:concept}
\vspace{-5pt}
\end{figure*}

Membership inference on fine-tuned language models determines whether a candidate sequence belongs to the fine-tuning set~\citep{shokri2017membership}. We consider an adversary with query access to a fine-tuned target $\mtarget$ and its pre-trained reference $\mref$, but no access to the fine-tuning data or knowledge of its distribution. Fine-tuning can increase a sequence's likelihood through both memorization of individual training examples~\citep{carlini2021extracting,mireshghallah2022empirical} and adaptation to patterns shared across the domain. For instance, tutorial language can become more predictable even in documents not in training (\Cref{fig:concept}). A likelihood improvement therefore provides ambiguous membership evidence: it may reflect exposure to the candidate sequence or generalization from other sequences in the same domain. Distinguishing these effects requires a baseline for the domain improvement expected without membership.

Reference-based attacks, such as \textsc{Diff} and \textsc{Ratio}, calibrate for sequence difficulty by comparing target and reference likelihoods~\citep{carlini2021extracting,watson2021importance}. Their scores can be expressed in terms of per-token \emph{gains}, the differences between target and reference log-probabilities. With auxiliary in-domain data, shadow-model attacks estimate a non-member baseline by training models on datasets that exclude the candidate sequence~\citep{ye2022enhanced,carlini2022membership,hayes2026exploring}. Without such auxiliary data, Window-Based Comparison (\wbc)~\citep{chen2026window} limits the influence of extreme gains through windowed sign comparisons, while EZ-MIA~\citep{ilic2026powerful} selects positions where the target's top prediction is incorrect. These rules change how gains are selected or aggregated, but do not estimate the gain expected from domain adaptation at each prefix. A positive gain can therefore count as membership evidence even when it is typical of non-members.

\mypara{Our approach} We introduce \ourmethod (Distribution-Informed Attacks with Null Adjustment), a calibration for reference-based membership inference that estimates a token-level non-member baseline from the target and reference predictions, without auxiliary data or additional training. At each prefix, \ourmethod computes the target-to-reference log-probability gain across the vocabulary and subtracts its target-weighted mean from the observed token's gain. The target's predictive distribution provides a proxy for domain continuations, but memorization can raise both the observed gain and the baseline being subtracted. We therefore analyze both cases, establishing conditions under which the resulting \emph{centered gain} has zero conditional mean for non-members (\Cref{prop:null}) and strictly positive conditional mean for members (\Cref{prop:member}); \Cref{fig:concept} shows a representative real-world illustration of the centering operation. \ourmethod then divides the centered gain by the target-weighted gain variance plus a positive hyperparameter $\tau$, down-weighting prefixes with high gain variability. The hyperparameter acts as a variance floor, bounding the weight at low variance (\Cref{eq:diana}). We fix $\tau=1$, supported by stable AUC across tested values between $0.25$ and $4$ (\Cref{app:floor}). \ourmethod is a plug-and-play calibration for attacks such as \textsc{Diff} and \textsc{Ratio}, as it replaces their per-token gains with calibrated gains, leaving the rest of the scoring rules unchanged. The calibration just requires full next-token distributions from $\mtarget$ and $\mref$, available in one forward pass per model.

Across all six corpora in our primary \olmoe-1B-7B evaluation, \textsc{Ratio}$+$\ourmethod improves AUC and true-positive rate (TPR) over \textsc{Ratio}, raising mean TPR at $0.1\%$ false-positive rate (FPR) from $11.2\%$ to $47.4\%$ (\Cref{tab:main,app:systematic}). AutoMathText illustrates one of the largest relative gains: TPR rises from $2.5\%$ to $35.4\%$ ($14.2\times$). Ablations show that centering supplies most of the improvement, with variance weighting providing further gains (\Cref{tab:ablation}, \Cref{app:ablations}). Further evaluations span five additional model families, three extra corpora, and diverse training and access settings (\Cref{app:transfer,app:topk}).

\vspace{-5pt}
\section{Preliminaries}
\label{sec:pre}
\vspace{-5pt}

% Incorporated 2026-09-21; original comment preserved: \ninghui{This is an alternative version of Section 2.}
% Resolved 2026-09-21 by placing the threat model first: \ninghui{I think the threat model should be moved to the beginning of this section, if it stays in this section.}

% Resolved 2026-09-25 in the threat model below; original comment preserved: \yuetian{say consider 2 settings. one is full, one is limited}
% Resolved 2026-09-25 in the threat model below; original comment preserved: \yuetian{add ez-mia to threat model}
\mypara{Threat model} Let $M\in\{0,1\}$ indicate whether a target sequence $\mathbf x$ belongs to the private fine-tuning set of a target model \mtarget. The adversary seeks to infer $M$ using query access to the target model and its pre-trained base \mref, as in prior fine-tuning MIAs~\citep{chen2026window,ilic2026powerful}. The adversary has no access to the fine-tuning data or its distribution, to gradients, or to model parameters. We consider two levels of output access. (i)~\emph{Full-distribution access}: the adversary obtains both models' complete next-token distributions at every prefix of the target sequence, the output access also assumed by Min-K\%++~\citep{zhang2025}. For released fine-tuned checkpoints, these probabilities come from ordinary forward passes; a hosted target supports this setting when its interface returns full-vocabulary probabilities. Our main results use this setting. (ii)~\emph{Top-$k$ probability access}: at each prefix, the adversary obtains both models' probabilities only for the observed token and for the union of the two models' $k$ most likely next tokens. In this setting, \ourmethod approximates the mean and variance on that union. Our evaluation shows gains even at $k=5$ (\Cref{subsec:topk,app:topk}).

\mypara{Reference-based membership inference} Let $\mathbf{x}=(x_1,\dots,x_n)$ be a target text sequence, and $\mathcal V=\{1,\dots,V\}$ be the shared vocabulary. At each scored position $j\in\{2,\dots,n\}$, the prefix is $x_{<j}=(x_1,\dots,x_{j-1})$ and the observed next token is $x_j$. Write $p_j^{\mathrm T}(v)\coloneqq p^{\mathrm T}(v\mid x_{<j})$ and $p_j^{\mathrm R}(v)\coloneqq p^{\mathrm R}(v\mid x_{<j})$ for the next-token probability mass functions of the fine-tuned target \mtarget and the pre-trained reference \mref, respectively. Both models use the same tokenizer and assign positive probability to every token. Their \emph{conditional log-gain function} is
\begin{equation}
\gain_j(v)\coloneqq\log\frac{p_j^{\mathrm T}(v)}{p_j^{\mathrm R}(v)}
=\log p_j^{\mathrm T}(v)-\log p_j^{\mathrm R}(v),
\qquad v\in\mathcal V.
\label{eq:gain}
\end{equation}
All logarithms are natural. At a fixed prefix, $(\gain_j(v))_{v\in\mathcal V}$ records how fine-tuning changes the log-probability of every possible next token.

Existing reference-based attacks such as \textsc{Diff} and \textsc{Ratio}~\citep{carlini2021extracting,watson2021importance} use this function at the observed next token:
\begin{equation}
\gain_j^{\mathrm{obs}}\coloneqq\gain_j(x_j)
=\log\ptarget_j(x_j)-\log\pref_j(x_j).
\label{eq:dll}
\end{equation}

% Retained 2026-09-21 to connect the loss definitions to token gains; original comment preserved: \ninghui{It is okay to remove the next two equations or move them to the appendix if the point that DIFF and RATIO can be expressed using the gain function is not critical.}
Write $\ell^{\mathrm T}(\mathbf x)\coloneqq-\frac{1}{n-1}\sum_{j=2}^{n}\log\ptarget_j(x_j)$ for the target's mean negative log-likelihood, and define the reference loss $\ell^{\mathrm R}(\mathbf x)$ analogously. \textsc{Diff} uses the sentence-level loss reduction:
\begin{equation}
\ell^{\mathrm R}-\ell^{\mathrm T}
=\frac{1}{n-1}\sum_{j=2}^{n}\left(\log\ptarget_j(x_j)-\log\pref_j(x_j)\right)
=\frac{1}{n-1}\sum_{j=2}^{n}\gain_j^{\mathrm{obs}}.
\label{eq:diffgain}
\end{equation}
\textsc{Ratio} assumes that a larger reduction gives stronger evidence of membership, and uses the sentence-level loss ratio, with smaller values giving stronger evidence. This can be expressed as follows:
 %Expressing the target loss as the reference loss minus the reduction gives
\begin{equation}
\frac{\ell^{\mathrm T}}{\ell^{\mathrm R}}
=\frac{\ell^{\mathrm R}-(\ell^{\mathrm R}-\ell^{\mathrm T})}{\ell^{\mathrm R}}
=1-\frac{\ell^{\mathrm R}-\ell^{\mathrm T}}{\ell^{\mathrm R}}
=1-\frac{1}{(n-1)\ell^{\mathrm R}}\sum_{j=2}^{n}\gain_j^{\mathrm{obs}}.
\label{eq:ratiogain}
\end{equation}

% Addressed 2026-09-22 with the Python initializer example; original comment preserved: \ninghui{Use a concrete example here}
\mypara{Signal model} A positive observed gain $\gain_j^{\mathrm{obs}}$ means that the target model has lower loss than the reference model at the $j$-th position of the sequence $\mathbf{x}$. Intuitively, this is evidence that  $\mathbf{x}$ is a member when training the target model.  One might naturally assume that the larger $\gain_j^{\mathrm{obs}}$ is, the more confidence one should have regarding the membership.  A key observation in \citet{chen2026window} is that this assumption is actually incorrect due to the \textbf{domain adaptation} effect.  A large $\gain_j^{\mathrm{obs}}$ can occur only when the fine-tuning process encounters $x_{\le j}=(x_1,\dots,x_{j})$ or similar sequences many times, which can happen only when similar patterns appear in many instances. In that case, however, this significant loss reduction is not a good signal for membership of $\mathbf{x}$ because it will happen whether $\mathbf{x}$ is a member or not.  For example, in Python code, \texttt{self} commonly follows \texttt{def \_\_init\_\_(}.
 %in an instance initializer. 
 %Fine-tuning on other classes with this pattern can increase the probability of \texttt{self} at this position even when the target class was never included in training. 
A large gain on this token therefore does not indicate membership of any individual  sequence.  In other words, domain adaptation has a confounding effect when using $\gain_j^{\mathrm{obs}}$ as membership signal.  Membership of $\mathbf{x}$ manifest not as large gain in one or a few positions, but as consistent small gain over many positions. 

In \citet{chen2026window}, the impact of this domain adaptation effect is mitigated by computing the sign of the average $\gain_j^{\mathrm{obs}}$ within each small window of multiple positions and combining the signs across many overlapping windows to determine membership. Since tokens affected by domain adaptation are expected to occur only rarely, they influence only a small fraction of the windows. This approach, however, does not directly address the domain adaptation effect itself, but instead reduces its adverse impact through aggregation. In this paper, we show how to directly remove the domain adaptation effect, yielding a cleaner membership signal than $\gain_j^{\mathrm{obs}}$.

\section{\ourmethod: Distribution-Informed Attacks with Null Adjustment}
\label{sec:method}
\label{sec:confound}

To distinguish memorization from domain adaptation, we need a baseline: how much gain a token would receive if the target sequence had not been used for training. Without access to the fine-tuning data, this baseline cannot be estimated with shadow models, which are trained on in-domain data that excludes the target sequence~\citep{carlini2022membership,ye2022enhanced}. \ourmethod instead estimates baseline from the target and reference predictions at each prefix. % It averages the gains of all possible next tokens, weighted by the target's next-token distribution, subtracts this target-weighted mean gain from the observed gain, and divides the result by the variance of these gains. 
\Cref{subsec:overview} defines the resulting calibrated gain, and \Cref{subsec:measure} shows when it separates members from non-members.

% Resolved 2026-09-25 by the terminology pass; original comment preserved: \yuetian{update from shared floor to variance floor or hyper-param tau}
\subsection{The Calibrated Gain}
\label{subsec:overview}

We now define \ourmethod's calibrated gain $\pcal_j$ and explain the role of each term. To obtain the calibrated gain $\pcal_j$, we start with $\gain_j^{\mathrm{obs}}=\gain_j(x_j)$, first subtract from it the target-weighted mean gain, and then normalize it by dividing by the target-weighted variance plus a hyperparameter $\tau>0$:

 %compares the observed gain with gains on other possible continuations of the same prefix. At $x_{<j}$, $\gain_j^{\mathrm{obs}}=\gain_j(x_j)$ is the gain on the target sequence's token, while $\gain_j(v)$ is available for every token $v$. \ourmethod subtracts the target-weighted mean gain, then divides by the target-weighted variance plus a shared floor $\tau>0$:

\begin{equation}
\begin{gathered}
\pcal_j
\coloneqq
\frac{
\gain_j^{\mathrm{obs}}-\displaystyle\sum_{v\in\mathcal V}\ptarget_j(v)\gain_j(v)
}{
\tau+\displaystyle\sum_{v\in\mathcal V}\ptarget_j(v)
\left[\gain_j(v)-\sum_{u\in\mathcal V}\ptarget_j(u)\gain_j(u)\right]^2
}
=\frac{\scal_j}{\tau+\nullvar_j},
\\[4pt]
\mu_j\coloneqq\E_{W\sim\ptarget_j}[\gain_j(W)],
\qquad
\nullvar_j\coloneqq\Var_{W\sim\ptarget_j}(\gain_j(W)),
\qquad
\scal_j\coloneqq\gain_j^{\mathrm{obs}}-\mu_j.
\end{gathered}
\label{eq:diana}
\end{equation}
Here $\mu_j$ is the target-weighted mean and and $\nullvar_j$ is the variance of the gain over possible next tokens. We call subtracting $\mu_j$ from the observed gain as \emph{centering}, which results in the centered gain $\scal_j$. The sign of $\scal_j$ indicates whether the observed gain is above or below the target-weighted mean. The variance $\nullvar_j$ measures the spread of possible next-token gains. For a non-member, the observed token is essentially one draw from the next-token distribution:%so its gain is one draw from this spread
the same positive centered gain is weaker evidence of membership where the variance is large, and dividing by $\tau+\nullvar_j$ down-weights such prefixes. The hyperparameter $\tau > 0$ keeps the weight bounded when the variance is almost zero. It is fixed across all target sequences and positions, 
 %deal with the situation , fixed across positions and target sequences for a given target model, keeps near-deterministic prefixes, whose variance is nearly zero, from receiving excessive weight. Both choices hold up in practice. 
% The target-derived variance predicts the spread of held-out non-member centered gains without fitted parameters, with $R^2$ of $0.993$--$0.999$ across six corpora (\Cref{app:nullvariance}). Adding the weighting to centering raises mean TPR at $0.1\%$ FPR from $0.418$ to $0.474$, whereas removing the floor collapses it to $0.002$ (\Cref{tab:ablation}). AUC stays within $0.005$ of the best tested floor for every $\tau\in[0.25,4]$ (\Cref{subsec:sensitivity,app:floor}), so we fix $\tau=1$.
and results are not sensitive to its value (\Cref{subsec:sensitivity,app:floor}).

% Resolved 2026-09-25: the KL identity moved to the opening of Appendix app:broadness; original comment preserved: \yuetian{move KL to appendix}
%The $\KL$ term is thus the expected gain removed by centering.

\ourmethod's calibrated gain $\pcal_j$ can be used to replace $\gain_j^{\mathrm{obs}}$ in a reference-based attack such as \textsc{Diff} or \textsc{Ratio} (\Cref{eq:diffgain,eq:ratiogain}), leaving the rest of the attack unchanged; we refer to the results as \textsc{Diff}$+$\ourmethod and \textsc{Ratio}$+$\ourmethod. \Cref{app:algo} gives the pseudocode, which needs one forward pass of each model over the target sequence. \Cref{subsec:measure} shows when the calibrated gain separates members from non-members in expectation, including how $\tau$ keeps the member mean positive.

\subsection{Mean Separation of the Calibrated Gain}
\label{subsec:measure}
\label{subsec:model}

We now show that, under the conditions below, the calibrated gain $\pcal_j$ has zero expectation for a non-member and positive expectation for a member. This helps make $\pcal_j$ a better membership signal than $\gain_j^{\mathrm{obs}}$.  Let $\mathcal D$ denote the distribution of texts in the fine-tuning domain. Given the target sequence's prefix $x_{<j}$, write $p_j^{\mathcal D}(v)$ for the probability that a continuation drawn from this domain has next token $v$. Formally, $p_j^{\mathcal D}(v)\coloneqq\Pr_{\mathbf X\sim\mathcal D}(X_j=v\mid X_{<j}=x_{<j})$. This describes how text in the domain continues the prefix, independently of whether the target sequence was included in training.

Different fine-tuning datasets and training runs can produce different model predictions. Write $p_j^{-}$ and $p_j^{+}$ for the next-token predictions averaged over these choices under the same training procedure when training excludes or includes the target sequence, respectively: $p_j^{-}(v)=\E_{\mathrm{train}}[p_j^{\mathrm T}(v)\mid M=0]$ and $p_j^{+}(v)=\E_{\mathrm{train}}[p_j^{\mathrm T}(v)\mid M=1]$, with the target sequence and prefix fixed. A queried target model supplies one realization of the corresponding training case. % In the results below, both $\scal_j$ and $\pcal_j$ are evaluated using the idealized mean predictions. Their expectations average over a next token drawn from $p_j^{\mathcal D}$ at the fixed prefix $x_{<j}$, using the prediction for the corresponding membership case. 
For this analysis, we assume that the domain and reference distributions assign positive probability to every token in a vocabulary with at least two tokens.

\mypara{Non-members} Fine-tuning with domain data can make $p_j^{-}$ differ substantially from the pre-trained $p_j^{\mathrm R}$. If the model learns the domain well and excluding one target sequence has little effect on that learning, $p_j^{-}$ should approximate $p_j^{\mathcal D}$. We analyze the simplifying scenario where $p_j^{-}=p_j^{\mathcal D}$. For a next token drawn from this domain, the observed gain and the mean subtracted during centering then have the same expectation.
\begin{restatable}[Exact conditional null centering]{proposition}{dianaNullCentering}
\label{prop:null}
For a target sequence $\mathbf{x}$ not used in training $\mtarget$, under the assumption $p_j^{-}=p_j^{\mathcal D}$, every scored position $j\in\{2,\ldots,n\}$ satisfy
\begin{equation}
\E[\pcal_j]=0,
\label{eq:nullzero}
\end{equation}
where $\pcal_j$ is as defined in \Cref{eq:diana}.
\end{restatable}
\begin{proof}[Proof sketch]
The next token follows $p_j^{\mathcal D}$, while centering subtracts the expected gain under $p_j^{-}$. The numerator of $\pcal_j$ therefore has mean $\sum_v(p_j^{\mathcal D}(v)-p_j^{-}(v))\gain_j(v)$, which vanishes when $p_j^{-}=p_j^{\mathcal D}$. The denominator $\tau+\sigma_j^2$ is constant at this prefix, so $\E[\pcal_j]=0$. \Cref{app:nullproof} gives the full proof.
\end{proof}

% Resolved 2026-09-22 by the empirical bridge below; original comment preserved: \bruno{here say it happens in practice, pointing to results.}
% Previous wording preserved: \Cref{subsec:stat} empirically tests  on \Cref{prop:null} on held-out text (\Cref{fig:theory}b, Cablibrated plot).
\rev{\Cref{prop:null} concerns the mean prediction $p_j^{-}$; the same proof covers a trained target with $\ptarget_j=p_j^{\mathcal D}$ (\Cref{app:nullproof}). \Cref{subsec:stat} measures how closely this holds on held-out text (\Cref{fig:theory}b).}

% Previous wording preserved: \mypara{Members} In our theoretical analysis, \ourmethod's calibrated gain $\pcal_j$ (\Cref{eq:diana}) for non-members, we use a \emph{single-spike model} for a member token: the difference between the domain distribution and the target distribution is that at the $j$-th token $x_j$ of a member target text, $j \in \{1,\ldots,n\}$, is higher than the domain distribution by a constant $\alpha_j$ compared to other tokens,
\mypara{Members} We use a \emph{single-spike model} for a member token: memorizing the target sequence increases the probability of its observed token $x_j$ by mixing the domain prediction with a point mass at that token,
\begin{equation}
p_j^{+}(v)=(1-\alpha_j)p_j^{\mathcal D}(v)+\alpha_j\mathbf 1_{\{v=x_j\}},
\qquad 0<\alpha_j<1,\quad v\in\mathcal V,
\label{eq:mixture}
\end{equation}
where $\alpha_j$ is the memorization strength. 
%To compute the expected member signal, we consider each possible next token $z$ and reinforce that token using this mixture, holding $p_j^{-}$, $p_j^{\mathrm R}$, and $\alpha_j$ fixed. We then average the resulting centered gains with weights $p_j^{\mathcal D}(z)$. Reinforcement changes both the observed gain and the subtracted mean, but leaves a positive average difference.
% The previous member statement used \E[\pcal_j]>0. The proof establishes positivity of the centered gain \scal_j; token-dependent variance weighting need not preserve this expectation.
% Resolved 2026-09-23: Theorem 1 now includes a sufficient-floor condition; the original counterexample is preserved below.
% \yuetian{Use $s_j$ for the centering results: variance weighting need not preserve a positive mean. For $p_j^{\mathcal D}=p_j^-=(0.01,0.99)$, $p_j^{\mathrm R}=(10^{-5},1-10^{-5})$, $\alpha_j=0.01$, and $\tau=1$, we obtain $\E[s_j]\approx0.00694$ but $\E[\pcal_j]\approx-0.01110$, because the denominator varies with the memorized token.}
% Revised 2026-09-23: the statement now holds for every floor above a finite threshold; Appendix A.2 gives the explicit threshold, and the counterexample above shows that a threshold is needed.
\begin{restatable}[Positive conditional member mean]{theorem}{dianaMemberMean}
\label{prop:member}
For a target sequence $\mathbf{x}$ included in training $\mtarget$, $\exists \tau > 0$ such that under the member next-token distribution $p_j^{+}$ in \Cref{eq:mixture}, each scored position $j\in\{2,\ldots,n\}$ satisfies
\begin{equation}
\E[\pcal_j]>0,
\label{eq:membermean}
\end{equation}
where $\pcal_j$ is as defined in \Cref{eq:diana}.
\end{restatable}
\begin{proof}[Proof sketch]
\Cref{eq:mixture} separates the numerator of $\pcal_j$ into a zero-mean baseline deviation and a strictly positive average gain due to memorization. % The variance $\sigma_j^2$ depends on which token is memorized, so the weights $1/(\tau+\sigma_j^2)$ differ across memorized tokens and could reverse the sign of this positive mean. 
Once $\tau$ is large enough, $\E[\pcal_j]>0$. \Cref{app:memberproof} gives the full proof, an explicit $\tau$ threshold that guarantees $\E[\pcal_j]>0$, and an example showing why this threshold is needed.
\end{proof}

\mypara{Behavior near memorization saturation} \Cref{prop:member} guarantees a positive member mean but does not say how it changes as memorization strengthens. As  memorization approaches saturation, the model assigns almost all probability to the memorized token. The mean subtracted during centering then approaches that token's observed gain, driving the centered gain back toward zero. The expansion in the proof of \Cref{prop:member} makes this shape precise.
\begin{restatable}[Concavity in memorization strength]{proposition}{dianaConcavity}
\label{prop:concave}
Under the single-spike assumptions of \Cref{prop:member}, the expected centered member gain $\E[\scal_j]$ is strictly concave in $\alpha_j$ (memorization strength).
\end{restatable}
\begin{proof}[Proof sketch]
After the baseline term averages to zero, each remaining memorization contribution is strictly concave in $\alpha_j$. Their average under the fixed domain distribution is therefore strictly concave as well. \Cref{app:concaveproof} gives the full proof.
\end{proof}

\Cref{subsec:stat} confirms \Cref{prop:concave} experimentally (\Cref{fig:theory}a), empirically showing the concavity of $\E[\scal_j]$ over the training data.

\subsection{Empirical Validation of Theoretical Results}
\label{subsec:stat}

We check two predictions of the analysis on Cosmopedia-Stanford~\cite{benallal2024cosmopedia} with \olmoe~\cite{muennighoff2024olmoe} (\Cref{fig:theory}). Panel (a) asks whether the member mean rises and then falls as memorization strengthens (\Cref{prop:concave}). Panel (b) asks whether the target-weighted mean gain predicts the gain on non-member tokens, so that calibration leaves a mean near zero (\Cref{prop:null}). These moments come from a trained target rather than the idealized prediction $p_j^{-}$, so we write $\hat{\sigma}_j^2$ for the variance computed from the target.

\begingroup
\setlength{\columnsep}{16pt}
\setlength{\intextsep}{3pt}
\textbf{Members (a).} Memorization strength is not observable, so we use the target's mean probability on member tokens as a proxy; it increases throughout training. We track $800$ member sequences per seed for twenty epochs with three seeds. The mean centered gain rises, peaks at epoch six, and then declines in all three seeds, and the theoretical shape fits this trajectory with $R^2=0.952$. The calibrated member mean with $\tau=1$ follows the same pattern: it peaks at epoch four and remains positive at every checkpoint, consistent with \Cref{prop:member}. \Cref{app:ladder} gives the fit and checkpoint protocol.

\begin{wrapfigure}{r}{0.61\textwidth}
\centering
\includegraphics[width=\linewidth]{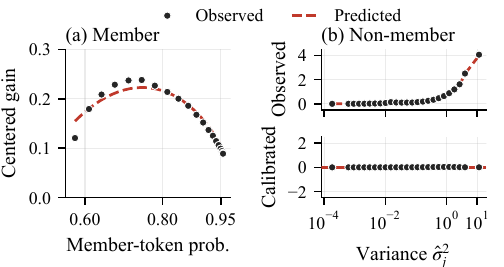}
\caption{\textbf{Checking the predictions on Stanford.} (a) Mean centered member gain at each training checkpoint; the dashed curve is the fitted theoretical shape. (b) Non-member tokens grouped by computed variance. Top: observed gain and target-weighted mean gain $\mu_j$ (dashed). Bottom: calibrated gain with $\tau=1$ and its predicted mean of zero.}
\label{fig:theory}
\end{wrapfigure}
\textbf{Non-members (b).} 
We score $5{,}000$ held-out sequences with the one-epoch target and group their tokens by $\hat{\sigma}_j^2$. This grouping shows where the domain adaptation described in \Cref{sec:pre} inflates non-member gains. The variance $\hat{\sigma}_j^2$ is zero when the target and reference predict the same next-token distribution, and it grows as fine-tuning changes the log-probabilities of likely tokens by different amounts. Because these sequences were not in the training set, such changes come from fine-tuning on other text in the domain; the red dashed curve shows that $\mu_j$, which equals $\KL(\ptarget_j\|\pref_j)$ (\Cref{app:broadness}) and is another measure of this change, rises with $\hat{\sigma}_j^2$. At high-variance prefixes, the observed gain is large even though these sequences were never trained on: the mean gain rises from nearly zero to $4.06$ nats in the highest-variance group, and tokens with $\hat{\sigma}_j^2>1$, $16.5\%$ of the total, carry $50.7\%$ of all observed non-member gain. An uncalibrated attack counts these gains as membership evidence. \Cref{prop:null} predicts that $\mu_j$ matches the observed gain at every prefix. In the top plot, the dashed curve (mean $\mu_j$) follows the points across the whole range, accounting for $90.6$--$98.8\%$ of the observed gain in each group and $93.3\%$ overall ($0.400$ of $0.429$ nats). The bottom plot applies the full calibration $\pcal_j=\scal_j/(1+\hat{\sigma}_j^2)$ at each token before averaging, on a y-axis with the same span. \Cref{prop:null} predicts a zero mean in every group, and the measured means stay within $0.033$ of zero in all groups; in the highest-variance group, the $4.06$-nat observed gain becomes a calibrated mean of $0.003$. The overall calibrated mean is $0.016$ (95\% interval $[0.0155,0.0167]$), small but positive, because $\mu_j$ slightly underestimates the observed gain; dividing by $1+\hat{\sigma}_j^2$ shrinks this remainder, especially at high-variance prefixes. \Cref{app:null} repeats the non-member check on all six corpora, verifies that members retain higher centered means, and checks the variance used for calibration.

\par
\endgroup

% Professor comments retained; the measured before/after comparison and empirical-variance notation address the requested checks.
% \yuetian{if tau is 1, is it concave again?}
% \yuetian{$\pcal_j$ it is just measure and show it is no longer concavity... remember that $\sigma$ should change to $\hat{\sigma}$}
% \yuetian{change a to s tilta}
% \yuetian{before and after}
% \yuetian{change all sigma to sigma head as sigma is a empirical variable. tau is constant. so use sigma head instead}
% \yuetian{signa head square is a random example}
% \par\vfill

\begin{table}[!t]
\centering
\caption{\textbf{Membership inference on three \olmoe fine-tunes}, using the same Cosmopedia corpora as \citet{chen2026window}. Best bold; second best underlined. Access: sequence likelihoods (Seq.), observed-token probabilities (Token), Token plus the target's top prediction (Top-1), full distributions (Vocab.), model weights (Weights), or gradients (Grad.). Seq.+M additionally uses known members; Bag-of-Words is a supervised control that uses only the text.}
% Resolved 2026-09-20 in the caption: \yuetian{say at the begining: using the same dataset used in xxx paper (wbc)}
\label{tab:main}
% Generated by analysis/make_evaluation_assets.py; fixed shared floor tau=1.
\begingroup
\fontsize{9}{11}\selectfont
\setlength{\tabcolsep}{1pt}\renewcommand{\arraystretch}{1.02}
\colorlet{MainDiana}{ConceptRed!10}
\newcommand{\methodcite}[1]{\,{\fontsize{7}{8}\selectfont\citep{#1}}}
\def\evaltablecontent{
\begin{tabular}{lc*{3}{rrr>{\columncolor{black!5}}r}}
\toprule[.8pt]
\multirow{3}{*}{\bfseries Method} & \multirow{3}{*}{\bfseries Access} & \multicolumn{4}{c}{\bfseries Stanford} & \multicolumn{4}{c}{\bfseries AutoMathText} & \multicolumn{4}{c}{\bfseries WikiHow} \\
\cmidrule(lr){3-6}\cmidrule(lr){7-10}\cmidrule(lr){11-14}
 &  & \multirow{2}{*}{AUC} & \multicolumn{3}{c}{TPR at FPR} & \multirow{2}{*}{AUC} & \multicolumn{3}{c}{TPR at FPR} & \multirow{2}{*}{AUC} & \multicolumn{3}{c}{TPR at FPR} \\
\cmidrule(lr){4-6}\cmidrule(lr){8-10}\cmidrule(lr){12-14}
 &  &  & 10\% & 1\% & \fontsize{8}{9}\selectfont\bfseries 0.1\% &  & 10\% & 1\% & \fontsize{8}{9}\selectfont\bfseries 0.1\% &  & 10\% & 1\% & \fontsize{8}{9}\selectfont\bfseries 0.1\% \\
\midrule
\rowcolor{TableGroup}\multicolumn{14}{l}{\textit{Text-only control}} \\
Bag-of-Words\methodcite{das2025blind} & Text & .501 & .101 & .011 & .001 & .498 & .102 & .010 & .001 & .503 & .102 & .010 & .001 \\
\midrule
\rowcolor{TableGroup}\multicolumn{14}{l}{\textit{Reference-free}} \\
Loss\methodcite{yeom2018} & Seq. & .674 & .270 & .070 & .012 & .609 & .174 & .023 & .003 & .689 & .279 & .058 & .012 \\
ZLIB\methodcite{carlini2021extracting} & Seq. & .608 & .190 & .030 & .006 & .589 & .144 & .017 & .002 & .628 & .201 & .026 & .002 \\
Lowercase\methodcite{carlini2021extracting} & Seq. & .680 & .281 & .054 & .013 & .609 & .179 & .028 & .002 & .698 & .299 & .052 & .001 \\
Min-K\%\methodcite{shi2024} & Token & .702 & .309 & .098 & .025 & .647 & .208 & .031 & .004 & .723 & .339 & .077 & .021 \\
Min-K\%++\methodcite{zhang2025} & Vocab. & .805 & .531 & .224 & .080 & .747 & .374 & .072 & .013 & .798 & .501 & .185 & .053 \\
\textsc{ReCall}\methodcite{xie2024recall} & Seq. & .677 & .248 & .038 & .010 & .648 & .214 & .032 & .005 & .669 & .249 & .035 & .006 \\
Neighborhood\methodcite{mattern2023neighbourhood} & Seq. & .574 & .146 & .015 & .002 & .565 & .146 & .017 & .002 & .559 & .129 & .014 & .001 \\
Con-ReCall\methodcite{wang2025recall} & Seq.+M & .505 & .125 & .013 & .003 & .496 & .116 & .017 & .002 & .474 & .105 & .015 & .002 \\
DC-PDD\methodcite{zhang2024dcpdd} & Token & .653 & .220 & .025 & .001 & .647 & .216 & .030 & .000 & .660 & .220 & .001 & .001 \\
\midrule
\rowcolor{TableGroup}\multicolumn{14}{l}{\textit{White-box}} \\
MoPe\methodcite{li2023mope} & Weights & .802 & .514 & .154 & .023 & .759 & .460 & .158 & .029 & .804 & .518 & .186 & .036 \\
GradNorm\methodcite{nasr2019comprehensive} & Grad. & .780 & .465 & .141 & .019 & .633 & .234 & .032 & .005 & .736 & .414 & .106 & .021 \\
\midrule
\rowcolor{TableGroup}\multicolumn{14}{l}{\textit{Reference-based}} \\
\textsc{Diff}\methodcite{watson2021importance} & Seq. & .810 & .533 & .235 & .093 & .757 & .452 & .159 & .006 & .808 & .519 & .175 & .055 \\
\cellcolor{MainDiana}\bfseries \textsc{Diff}\,+\,\ourmethod & \cellcolor{MainDiana}Vocab. & \cellcolor{MainDiana}.918 & \cellcolor{MainDiana}.799 & \cellcolor{MainDiana}.623 & \cellcolor{MainDiana}.470 & \cellcolor{MainDiana}.886 & \cellcolor{MainDiana}.722 & \cellcolor{MainDiana}.462 & \cellcolor{MainDiana}.254 & \cellcolor{MainDiana}\priorbest{.904} & \cellcolor{MainDiana}\priorbest{.775} & \cellcolor{MainDiana}\priorbest{.576} & \cellcolor{MainDiana}\priorbest{.406} \\
\addlinespace[2pt]
EZ-MIA\methodcite{ilic2026powerful} & Top-1 & .894 & .755 & .542 & .367 & .873 & .706 & .467 & .285 & .891 & .744 & .494 & .284 \\
\cellcolor{MainDiana}\bfseries EZ-MIA\,+\,\ourmethod & \cellcolor{MainDiana}Vocab. & \cellcolor{MainDiana}.906 & \cellcolor{MainDiana}.778 & \cellcolor{MainDiana}.602 & \cellcolor{MainDiana}.447 & \cellcolor{MainDiana}.880 & \cellcolor{MainDiana}.722 & \cellcolor{MainDiana}\priorbest{.493} & \cellcolor{MainDiana}\priorbest{.308} & \cellcolor{MainDiana}.897 & \cellcolor{MainDiana}.761 & \cellcolor{MainDiana}.563 & \cellcolor{MainDiana}.395 \\
\addlinespace[2pt]
\wbc\methodcite{chen2026window} & Token & .894 & .746 & .514 & .341 & .840 & .618 & .343 & .170 & .876 & .696 & .406 & .204 \\
\cellcolor{MainDiana}\bfseries \wbc\,+\,\ourmethod & \cellcolor{MainDiana}Vocab. & \cellcolor{MainDiana}\priorbest{.919} & \cellcolor{MainDiana}\priorbest{.808} & \cellcolor{MainDiana}\priorbest{.630} & \cellcolor{MainDiana}\priorbest{.488} & \cellcolor{MainDiana}\priorbest{.891} & \cellcolor{MainDiana}\priorbest{.739} & \cellcolor{MainDiana}.483 & \cellcolor{MainDiana}.288 & \cellcolor{MainDiana}.900 & \cellcolor{MainDiana}.772 & \cellcolor{MainDiana}.555 & \cellcolor{MainDiana}.354 \\
\addlinespace[2pt]
\textsc{Ratio}\methodcite{carlini2021extracting} & Seq. & .876 & .690 & .380 & .146 & .842 & .606 & .211 & .025 & .830 & .559 & .171 & .049 \\
\cellcolor{MainDiana}\bfseries \textsc{Ratio}\,+\,\ourmethod & \cellcolor{MainDiana}Vocab. & \cellcolor{MainDiana}\oursbest{.925} & \cellcolor{MainDiana}\oursbest{.824} & \cellcolor{MainDiana}\oursbest{.678} & \cellcolor{MainDiana}\oursbest{.542} & \cellcolor{MainDiana}\oursbest{.900} & \cellcolor{MainDiana}\oursbest{.764} & \cellcolor{MainDiana}\oursbest{.551} & \cellcolor{MainDiana}\oursbest{.354} & \cellcolor{MainDiana}\oursbest{.911} & \cellcolor{MainDiana}\oursbest{.793} & \cellcolor{MainDiana}\oursbest{.618} & \cellcolor{MainDiana}\oursbest{.473} \\
\bottomrule[.8pt]
\end{tabular}
}
\sbox0{\evaltablecontent}\ifdim\wd0<\linewidth
\addtolength{\tabcolsep}{\dimexpr(\linewidth-\wd0)/28\relax}\fi
\evaltablecontent
\endgroup

% Keep the main table and its ROC comparison together in the same float.
\par\vspace{0.5\baselineskip}
\begin{minipage}{\linewidth}
\captionsetup{type=figure}
\centering
\includegraphics[width=\linewidth]{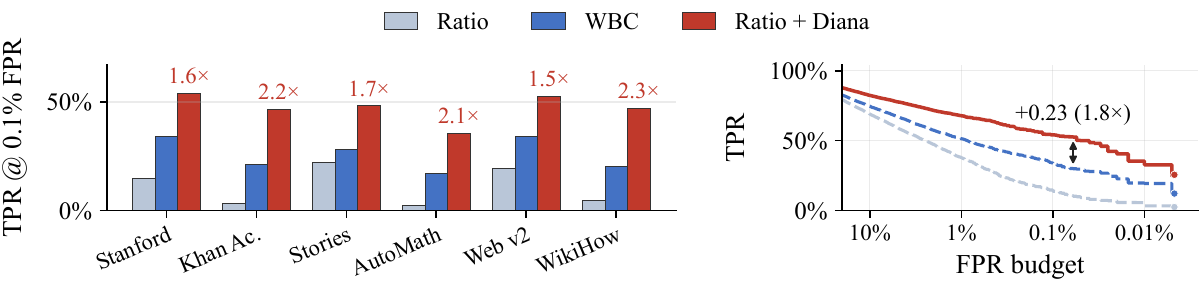}
\caption{\textbf{Detection at low false-positive rates.} Baselines: \textsc{Ratio}~\citep{carlini2021extracting} and \wbc~\citep{chen2026window}. \emph{Left:} \textsc{Ratio}$+$\ourmethod detects $1.5$--$2.3\times$ as many members as \wbc at $0.1\%$ FPR across six corpora. \emph{Right:} Stanford ROC; the arrow marks the gap to \wbc at $0.06\%$ FPR, and right-edge circles mark the zero-FPR TPR ($25.5\%$ with \ourmethod versus $12.1\%$ for \wbc).}
% Resolved 2026-09-20: \yuetian{move to eval after master table}
% Resolved 2026-09-20: \yuetian{cite baselines}
\label{fig:hero}
\end{minipage}
\vspace{-12pt} % tighten the gap between this top float and the text below
\end{table}
\begin{table}[t]
\centering
% Measure both captions so their common height determines the table start.
\begingroup
\newsavebox{\transfercaptionbox}
\newsavebox{\ablationcaptionbox}
\newlength{\pairedcaptionheight}
\sbox{\transfercaptionbox}{%
\begin{minipage}[t]{0.51\linewidth}
\caption{\textbf{Transfer across targets and corpora.} \mbox{\ourmethod} improves \textsc{Ratio} in both AUC and TPR at $1\%$ FPR for every target and corpus. Each target uses its pre-trained base as reference.}
% Resolved 2026-09-20 in the caption and discussion: \yuetian{add one sentence: we see that...}
% Resolved 2026-09-20 in the caption and discussion: \yuetian{1+ xxx in denominator, but we have tau=4 in exp}
\label{tab:crossmodel}
\end{minipage}%
}
\sbox{\ablationcaptionbox}{%
\begin{minipage}[t]{0.46\linewidth}
\caption{\textbf{Gain ablations.} Removing centering, variance weighting, or the variance floor ($\tau=0$) lowers both AUC and TPR. TPR is measured at $0.1\%$ FPR; $\tau=1$ when used.}
% Resolved 2026-09-20 in the caption and discussion: \yuetian{add caption what is the lesson from the table}
\label{tab:ablation}
\end{minipage}%
}
\setlength{\pairedcaptionheight}{\dimexpr\ht\transfercaptionbox+\dp\transfercaptionbox\relax}
\ifdim\dimexpr\ht\ablationcaptionbox+\dp\ablationcaptionbox\relax>\pairedcaptionheight
  \setlength{\pairedcaptionheight}{\dimexpr\ht\ablationcaptionbox+\dp\ablationcaptionbox\relax}
\fi
\begin{minipage}[t][\pairedcaptionheight][t]{0.51\linewidth}
\usebox{\transfercaptionbox}
\end{minipage}\hfill
\begin{minipage}[t][\pairedcaptionheight][t]{0.46\linewidth}
\usebox{\ablationcaptionbox}
\end{minipage}
\endgroup
\par\nointerlineskip
\begin{minipage}[t]{0.51\linewidth}
\vspace{0pt}
\centering
% Retired 2026-09-20 pending a provenance-clean replacement: SmolLM2-1.7B & \priorbest{.521} & \oursbest{.570} & \priorbest{.010} & \oursbest{.019} \\
% Generated by analysis/make_evaluation_assets.py; do not edit numbers by hand.
\begingroup
\dianatablestyle
\renewcommand{\arraystretch}{1.15}
\setlength{\tabcolsep}{1.5pt}
\dianafitwidth{10}{
\begin{tabular}{lr>{\columncolor{TableDiana}}r>{\columncolor{TableFocus}}r>{\columncolor{TableDiana}}r}
\toprule[.8pt]
 & \multicolumn{2}{c}{\bfseries AUC} & \multicolumn{2}{c}{\bfseries TPR at $1\%$ FPR} \\
\cmidrule(lr){2-3}\cmidrule(l){4-5}
\bfseries Target / corpus & \textsc{Ratio} & $+$\ourmethod & \textsc{Ratio} & $+$\ourmethod \\
\midrule
\multicolumn{5}{l}{\textit{Stanford: target model}} \\
Llama-3.1-8B & \priorbest{.939} & \oursbest{.960} & \priorbest{.696} & \oursbest{.851} \\
\pythia-2.8B & \priorbest{.765} & \oursbest{.864} & \priorbest{.099} & \oursbest{.406} \\
OPT-1.3B & \priorbest{.708} & \oursbest{.837} & \priorbest{.058} & \oursbest{.302} \\
Qwen2.5-1.5B & \priorbest{.709} & \oursbest{.780} & \priorbest{.045} & \oursbest{.096} \\
Mamba-1.4B & \priorbest{.735} & \oursbest{.859} & \priorbest{.055} & \oursbest{.276} \\
\midrule
\multicolumn{5}{l}{\textit{\olmoe: non-generated corpus}} \\
XSum & \priorbest{.917} & \oursbest{.967} & \priorbest{.021} & \oursbest{.835} \\
% Revised 2026-11-13 (rebuttal): non-members sharing >50% of their 8-word sequences with members removed (rebuttal/analysis/results/dedup_eval.json). Previous row: CC-News & .875 & .928 & .017 & .039
\rev{CC-News} & \rev{\priorbest{.920}} & \rev{\oursbest{.972}} & \rev{\priorbest{.052}} & \rev{\oursbest{.788}} \\
Wikipedia & \priorbest{.926} & \oursbest{.972} & \priorbest{.251} & \oursbest{.879} \\
\bottomrule[.8pt]
\end{tabular}
}
\endgroup

\end{minipage}\hfill
\begin{minipage}[t]{0.46\linewidth}
\vspace{0pt}
\centering
% Generated by analysis/make_evaluation_assets.py; do not edit numbers by hand.
\begingroup
\dianatablestyle
\setlength{\tabcolsep}{1.5pt}
\dianafitwidth{12}{
\begin{tabular}{lcccr>{\columncolor{TableFocus}}r}
\toprule[.8pt]
 & \multicolumn{3}{c}{\bfseries Components} & \multicolumn{2}{c}{\bfseries Detection} \\
\cmidrule(lr){2-4}\cmidrule(l){5-6}
\bfseries Variant & $-\mu_j$ & $w_j$ & $\tau>0$ & AUC & TPR \\
\midrule
\multicolumn{6}{l}{\textit{Components and $\tau$}} \\
Observed gain & \xmark & \xmark & \xmark & .854 & .112 \\
Weighting only & \xmark & \cmark & \cmark & .873 & .110 \\
Centered gain & \cmark & \xmark & \xmark & \priorbest{.901} & \priorbest{.418} \\
$\tau=0$ & \cmark & \cmark & \xmark & .827 & .002 \\
\rowcolor{TableDiana}
\bfseries \ourmethod & \cmark & \cmark & \cmark & \oursbest{.911} & \oursbest{.474} \\
\midrule
\multicolumn{6}{l}{\textit{Weight denominator in \Cref{eq:diana}}} \\
$\tau+\mu_j$ & \cmark & \cmark & \cmark & .909 & .466 \\
$\tau+\sigma_j$ & \cmark & \cmark & \cmark & \priorbest{.909} & .463 \\
$\sqrt{\tau+\sigma_j^2}$ & \cmark & \cmark & \cmark & .909 & \priorbest{.467} \\
\rowcolor{TableDiana}
\bfseries $\tau+\sigma_j^2$ & \cmark & \cmark & \cmark & \oursbest{.911} & \oursbest{.474} \\
\bottomrule[.8pt]
\end{tabular}
}

% Resolved 2026-09-20 with Section 3 terminology: \yuetian{update the no floor to no tau for consistency}
% Resolved 2026-09-20 with Section 3 terminology: \yuetian{replace weight with more consistent terms}
% Resolved 2026-09-20 in the caption: \yuetian{add lesson from table 3 caption}
\endgroup

\end{minipage}
\par\vspace{0.5\baselineskip}
\begin{minipage}{\linewidth}
\captionsetup{type=figure}
% Resolved 2026-09-20 in the plots and notation audit: \yuetian{floor scale notation consistency}
% Resolved 2026-09-20 in the plots and notation audit: \yuetian{not rho, it is tau}
% Resolved 2026-09-20 in the caption and discussion: \yuetian{add the lesson learned back }
% Resolved 2026-09-20 by the labeled per-corpus plot in Appendix H: \yuetian{floor scale b, add to appendix about which is which}
% Resolved 2026-09-20 in the plots and notation audit: \yuetian{top-k per model to top-k prob probability}
% Resolved 2026-09-20 in panel (c): \yuetian{diff to baseline diff, move the diff caption above}

\centering
\includegraphics[width=\linewidth]{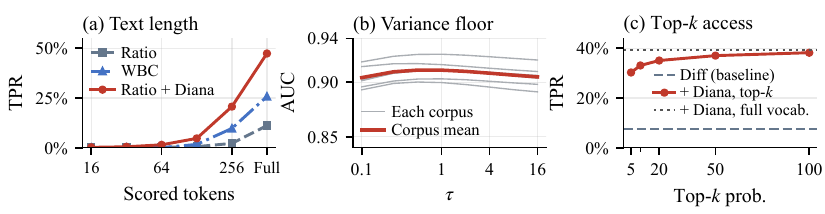}
\caption{\textbf{Sensitivity to text length, $\tau$, and probability access.} (a) Longer target sequences strengthen detection. (b) \textsc{Ratio}$+$\ourmethod has a broad AUC plateau across values of $\tau$. (c) Top-$50$ moments approach full-vocabulary detection with \textsc{Diff} calibration. Panels (a,c) show six-corpus mean TPR at $0.1\%$ FPR; ``Full'' in (a) is $512$ tokens.}
\label{fig:sensitivity}
\end{minipage}
\vspace{-12pt} % tighten the gap between this top float and the text below
\end{table}
\section{Experiments}
\label{sec:exp}

We evaluate \ourmethod across attack rules, model families, and fine-tuning domains. Our primary comparison uses \olmoe-1B-7B~\citep{muennighoff2024olmoe} on the six Cosmopedia corpora evaluated by \wbc~\citep{chen2026window}. We choose its LLM-generated texts to reduce the risk of pre-training contamination when measuring fine-tuning membership~\citep{benallal2024cosmopedia}. More experiments cover Llama-3.1~\citep{grattafiori2024llama3}, \pythia~\citep{biderman2023pythia}, OPT~\citep{zhang2022opt}, Qwen2.5~\citep{qwen2024qwen25}, and Mamba~\citep{gu2024mamba}, plus three additional non-generated corpora: XSum~\citep{narayan2018xsum}, CC-News~\citep{hamborg2017newsplease}, and Wikipedia~\citep{wikimedia2023wikipedia}. We compare reference-free, white-box, and reference-based attacks, then isolate the contributions of centering and variance weighting and test sensitivity to text length, $\tau$, and probability access. We further vary the target size (\pythia{}-160M to 6.9B), the reference for a fixed target, training duration, and LoRA fine-tuning (\Cref{subsec:targets}).
% Resolved 2026-09-25 by the DP-SGD defense paragraph after the setup; original comment preserved: \yuetian{add a defense paragraph. dpsgd as defense an say no utility at a valid defense "param"}
% Resolved 2026-09-25 in the setup paragraph; original comment preserved: \yuetian{say what TPR, FPR mean when we first use it}

% Partially addressed 2026-09-20: overview and dataset rationale added; pre-training exclusion remains unverified.
% \yuetian{say why pick cosmopedia (used in wbc; llm generated corpus, not in pretrain domain), before setup, describe what we do. convince reviewer}
% Resolved as a qualified rationale and a protocol note, 2026-09-20; no zero-overlap claim is made.
% \yuetian{Remaining dataset-choice issue: verify pre-training overlap before claiming that Cosmopedia was absent from pre-training.}
% Resolved 2026-09-20 in the overview: \yuetian{add citation}
\mypara{Setup} We fine-tune each primary \olmoe target for one epoch with learning rate at $5\times10^{-6}$, using its pre-trained base as reference. We partition each corpus and evaluate on $20$k members and $20$k non-members ($10$k per class for Khan), tokenized to $512$-token records. We report AUC and the true-positive rate (TPR), the fraction of members detected, at false-positive rates (FPR), the fraction of non-members wrongly flagged, of $10\%$, $1\%$, and $0.1\%$~\citep{carlini2022membership}. All evaluations use \Cref{eq:diana} with $\tau=1$, except the $\tau$ sweep and the $\tau=0$ ablation. \Cref{app:compute,app:utility} give the protocols and model-utility checks.

\mypara{Defense} We evaluate DP-SGD~\citep{abadi2016deep} on \pythia-410M fine-tuned on Khan Academy (\Cref{app:transfer}, \Cref{tab:defense}). At $\varepsilon\approx8$ and $4$, \ourmethod and every compared attack are near chance (AUC at most $0.505$), but fine-tuning then reduces held-out perplexity by only $4.8\%$ and $3.4\%$, compared with $35.5\%$ without DP (\Cref{app:utility}): privacy budgets strong enough to stop \ourmethod remove most of the model's utility.

\subsection{Membership Inference Performance}
\label{subsec:main}

\Cref{tab:main} compares attacks on the same complete target-sequence splits for three representative corpora; \Cref{app:systematic} gives all six with uncertainty. \ourmethod improves AUC and TPR at $0.1\%$ FPR for \textsc{Diff}, \textsc{Ratio}, and \wbc on every corpus. \textsc{Ratio}$+$\ourmethod leads all four reported metrics, raising mean TPR at $0.1\%$ FPR from $0.112$ to $0.474$. Applied to EZ-MIA~\citep{ilic2026powerful}, it also raises mean TPR from $0.323$ to $0.393$, with gains on all six corpora. Calibration also reverses the ranking of the host attacks. Before calibration, \textsc{Ratio} detects fewer members than \wbc ($0.112$ versus $0.258$ mean TPR at $0.1\%$ FPR), because averaging raw gains lets domain-adapted tokens dominate the score. After calibration, \textsc{Ratio}$+$\ourmethod ($0.474$) exceeds \wbc$+$\ourmethod ($0.397$): once each token's domain baseline is removed, averaging the full magnitude of the evidence outperforms \wbc's robust sign test. Gains are largest where uncalibrated \textsc{Ratio} is weakest, on Khan Academy and AutoMathText (\Cref{app:systematic}). % AUC improves on five, with a small decrease on Khan ($0.883$ to $0.881$).

\Cref{fig:hero} complements these fixed operating points with all six corpora and the Stanford ROC. The gains over \textsc{Ratio} and \wbc persist as the FPR budget tightens, with \textsc{Ratio}$+$\ourmethod detecting $25.5\%$ of members before the first false positive, versus $12.1\%$ for \wbc.

% Resolved 2026-09-25: Sections 4.2--4.4 merged into one subsection with run-in paragraphs; original comment preserved: \yuetian{change to one subsection and use mypara}
\subsection{Transfer, Ablations, and Sensitivity}
\label{subsec:targets}
\label{subsec:crossarch}
\label{subsec:ablations}
\label{subsec:sensitivity}
\label{subsec:topk}

\mypara{Transfer across models and corpora} Calibrating \textsc{Ratio} improves both AUC and TPR at $1\%$ FPR for every target and corpus in \Cref{tab:crossmodel}. At $1\%$ FPR, TPR increases $4.1\times$ on \pythia-2.8B, $5.2\times$ on OPT-1.3B, and $5.0\times$ on Mamba-1.4B; these one-epoch targets reduce held-out perplexity by $35.1$--$37.0\%$ (\Cref{app:utility}). The smallest gain among targets is on Qwen2.5-1.5B, from $0.045$ to $0.096$; its fine-tuning also changes the model least (held-out perplexity falls by only $4.9\%$), leaving little domain adaptation to remove. On the non-generated corpora, TPR rises from $0.021$ to $0.835$ on XSum\rev{,} from $0.251$ to $0.879$ on Wikipedia, \rev{and from $0.052$ to $0.788$ on CC-News.} \Cref{app:transfer} adds \wbc, uncertainty, other operating points, target and reference sizes, LoRA, and DP-SGD; \Cref{app:ladder} tracks the signal over training.

\mypara{Contributions of centering and weighting} Centering supplies the main improvement: mean TPR at $0.1\%$ FPR rises from $0.112$ to $0.418$, while weighting the observed gain leaves it at $0.110$ (\Cref{tab:ablation}). Once gains are centered, variance weighting with $\tau=1$ adds $0.056$ TPR. Weighting therefore helps only after centering has removed the domain baseline. These ablations support the two steps in \Cref{eq:diana}: subtract the expected gain, then account for its variability. Further ablations examine the choice of $\tau$, alternative centering terms, and full-null transformations (\Cref{app:ablations,app:floor,app:broadness}); calibrations learned with membership labels do not outperform the closed form (\Cref{app:learned}).

\mypara{Sensitivity to text and model access} At $256$ tokens, \textsc{Ratio}$+$\ourmethod still more than doubles \wbc's detection rate: $20.7\%$ versus $9.7\%$ mean TPR (\Cref{fig:sensitivity}a). For $\tau\in\{0.25,0.5,1,2,4\}$, AUC stays within $0.005$ of the best tested value on every corpus, supporting a fixed $\tau$ without pool estimation (panel b; per-corpus curves in \Cref{app:floor}). Under restricted access, even the union of the models' top-$5$ tokens supplies useful moments: mean TPR is $30.3\%$, versus $7.6\%$ for uncalibrated \textsc{Diff} (panel c). This uses both models' probabilities on the support union; \Cref{app:topk} gives the access protocol and per-corpus results.

\FloatBarrier

\section{Related Work}
\label{sec:related}

Membership inference on language models has been studied in pre-training~\citep{shi2024,duan2024llmmia} and fine-tuning~\citep{mireshghallah2022empirical}. Early attacks threshold the loss~\citep{yeom2018} or train shadow models~\citep{shokri2017membership}, and white-box attacks additionally use gradients or parameter perturbations~\citep{nasr2019comprehensive,li2023mope}. Likelihood-based attacks calibrate for sequence difficulty through reference models~\citep{watson2021importance,mireshghallah2022quantifying} or neighborhood comparisons~\citep{mattern2023neighbourhood}, and shadow-model attacks use auxiliary data to estimate score distributions across training runs~\citep{carlini2022membership,ye2022enhanced,hayes2026exploring}. Min-K\% averages the lowest token log-probabilities~\citep{shi2024}, and Min-K\%++ first standardizes them under the target's predictive distribution~\citep{zhang2025}. DC-PDD calibrates token probabilities with corpus token frequencies~\citep{zhang2024dcpdd}, and ReCall and Con-ReCall compare likelihoods conditioned on known member or non-member prefixes~\citep{xie2024recall,wang2025recall}. In pre-training, systematic evaluations find that such scores discriminate weakly and that text-only classifiers can match them when members and non-members differ in distribution~\citep{duan2024llmmia,das2025blind}. For fine-tuned models, \wbc~\citep{chen2026window} aggregates windowed signs of gains to tolerate sparse contamination, and EZ-MIA~\citep{ilic2026powerful} aggregates gains where the target's top prediction is incorrect. \ourmethod instead pursues the non-member comparison of shadow-model attacks with a token-level baseline estimated from the target's predictive distribution, without auxiliary data or additional training. \Cref{app:related} extends this discussion to memorization, other membership settings and defenses. We compare \ourmethod with these text-only, reference-free, white-box, and reference-based attacks on the same target sequences (\Cref{subsec:main}), where \textsc{Ratio}$+$\ourmethod outperforms all of them in mean AUC and TPR at low FPR.

\section{Conclusion}
\label{sec:conclusion}

We introduced \ourmethod, a calibration for reference-based membership inference on fine-tuned language models that \rev{requires neither auxiliary data nor access to the fine-tuning distribution}. \ourmethod subtracts the target-weighted mean gain from each observed gain and divides by the regularized gain variance. %Under domain matching and single-spike memorization, the calibrated gain has zero mean for non-members and, for $\tau$ above a certain threshold, a positive mean for members; on held-out text, the target-weighted mean explains $91$--$93\%$ of the non-member gain. 
As a drop-in replacement for the observed gain, \ourmethod strengthens \textsc{Diff}, \textsc{Ratio}, \wbc, and EZ-MIA. \textsc{Ratio}$+$\ourmethod raises mean TPR at $0.1\%$ FPR from $0.323$ for the strongest prior attack to $0.474$ and transfers across five further model families and three non-generated corpora. \emph{Limitations.} \ourmethod needs both models' next-token probabilities, although the top $50$ recover most of its gain, and DP-SGD training defeats it along with every compared attack.
 % limitations + implications merged in here
\section*{Ethics Statement}

Membership inference supports privacy auditing but can also expose whether a person's data was used for training. Our experiments use publicly available corpora and models fine-tuned under controlled membership splits. We study aggregate attack performance rather than attributing sensitive records to individuals. Improved attacks should be used for authorized privacy assessments, with target records and inferred membership treated as sensitive information. The repository provides code for preparing data from the original sources.

\section*{Reproducibility Statement}

\Cref{sec:method,sec:algo} specify the calibrated gain and its implementation, and \Cref{app:mixture} provides complete proofs with explicit assumptions. \Cref{app:compute} documents data preparation, training, baseline implementations, and evaluation; \Cref{app:systematic} reports the full primary results and uncertainty. The \ourmethod{} repository includes data preparation, target training, feature collection, and attack evaluation with \textsc{Ratio} and \wbc, together with links to sources for the remaining baselines. The code is available at \url{https://anonymous.4open.science/r/Diana/}.

\section*{AI Use Statement}

Generative AI assisted with table construction, code preparation, and manuscript editing. The authors reviewed and verified all AI-assisted content and take responsibility for the final paper.

\bibliography{references}
\bibliographystyle{iclr2027_conference}

\appendix
\crefalias{section}{appendix}
\crefalias{subsection}{subappendix}
\crefalias{subsubsection}{subsubappendix}
% Appendix sections: proofs, related work, protocol, evaluation detail, and diagnostics.
\FloatBarrier
\section{Proofs of the Theoretical Results}
\label{app:mixture}

We use the same gains $\gain_j$, $\scal_j$, and $\pcal_j$ and moments $\mu_j$ and $\sigma_j^2$ as in \Cref{eq:diana}. Each proof specifies which prediction is used to compute them and what remains random. The non-member and member proofs first establish the mean of the centered gain, then pass to the calibrated gain. For members, this step uses a general bound on weighted means (\Cref{lem:weights}). The concavity proof in \Cref{app:concaveproof} reuses the member mean derived in \Cref{app:memberproof}.

\subsection{Proposition 1: Conditional Null Centering}
\label{app:nullproof}

\dianaNullCentering*

\begin{proof}[Proof of \Cref{prop:null}]
\textbf{Step 1: Fix the distributions and the centering constant.} Fix a prefix $x_{<j}$ and the non-member case $M=0$. Hold the domain law $p_j^{\mathcal D}$, the reference law $p_j^{\mathrm R}$, and the idealized non-member prediction $p_j^{-}$ fixed. Evaluate the gains and moments in \Cref{eq:diana} using $p_j^{-}$. Full support means that each token has positive probability; on the finite vocabulary, this makes every gain finite:
\begin{equation}
\gain_j(v)=\log\frac{p_j^{-}(v)}{p_j^{\mathrm R}(v)},
\qquad v\in\mathcal V,
\label{eq:nulllaw}
\end{equation}
and
\begin{equation}
\mu_j=\sum_vp_j^{-}(v)\gain_j(v),
\qquad
\scal_j=\gain_j(X_j)-\mu_j.
\label{eq:ideal}
\end{equation}
Only the next token $X_j\sim p_j^{\mathcal D}$ is random. The centering constant $\mu_j$ and variance $\sigma_j^2$ are computed from the fixed prediction, so neither changes with the realized token. All expectations in this proof are conditional on the fixed prefix and non-membership.

\textbf{Step 2: Average the observed gain and subtract the center.} Expanding the definition gives
\begin{align*}
\E[\scal_j]
&=\sum_vp_j^{\mathcal D}(v)\left[\gain_j(v)-\mu_j\right]\\
&=\sum_vp_j^{\mathcal D}(v)\gain_j(v)-\mu_j\sum_vp_j^{\mathcal D}(v)\\
&=\sum_vp_j^{\mathcal D}(v)\gain_j(v)-\sum_vp_j^{-}(v)\gain_j(v).
\end{align*}
Combining the sums gives the residual when the two distributions differ:
\begin{equation}
\E[\scal_j]
=\sum_v\bigl(p_j^{\mathcal D}(v)-p_j^{-}(v)\bigr)\gain_j(v).
\label{eq:proxybias}
\end{equation}
This establishes \Cref{eq:proxybias} without assuming that the non-member prediction matches the domain law.
% Resolved: the residual identity is derived and referenced above. Original professor comment: \bruno{missing}

\textbf{Step 3: Apply the domain-matching assumption.} When $p_j^{-}=p_j^{\mathcal D}$, every difference in \Cref{eq:proxybias} is zero. Hence $\E[\scal_j]=0$: the expected observed gain equals the mean removed by centering. This cancellation holds for any full-support reference distribution.

\textbf{Step 4: Divide by the fixed positive denominator.} The target-weighted variance here is $\sigma_j^2=\Var_{W\sim p_j^{-}}[\gain_j(W)]$. It is finite by Step 1 and nonnegative by the definition of variance. Since $\tau>0$, the denominator is positive and can be taken outside the expectation:
\begin{equation*}
\E[\pcal_j]
=\E\!\left[\frac{\scal_j}{\tau+\sigma_j^2}\right]
=\frac{\E[\scal_j]}{\tau+\sigma_j^2}=0.
\end{equation*}
If $p_j^{-}\ne p_j^{\mathcal D}$, the same calculation divides the residual in \Cref{eq:proxybias} by $\tau+\sigma_j^2$. Therefore, for a target sequence not used in training and under $p_j^{-}=p_j^{\mathcal D}$, every $\tau>0$ and scored position $j$ satisfy $\E[\pcal_j]=0$, which proves \Cref{prop:null}.
\end{proof}

% Added 2026-11-13 (rebuttal, Reviewer DE24): scope of Proposition 1 for a single trained target.
\mypara{\rev{Scope of \Cref{prop:null}}} \rev{\Cref{prop:null} is a statement about the mean prediction $p_j^{-}$. The same steps apply to a single trained target. Condition on a target $\mtarget$ trained without the target sequence, and evaluate the gains and moments in \Cref{eq:diana} using its prediction $\ptarget_j$, as \ourmethod does. A non-member's next token is drawn from $p_j^{\mathcal D}$ independently of the fine-tuning set and of the randomness in training, so Step 2 gives $\E[\scal_j\mid\mtarget]=\sum_v\bigl(p_j^{\mathcal D}(v)-\ptarget_j(v)\bigr)\gain_j(v)$, and Step 4 divides it by a denominator that is fixed given $\mtarget$. Hence $\E[\pcal_j\mid\mtarget]=0$ whenever $\ptarget_j=p_j^{\mathcal D}$. This condition is on the trained target itself; agreement between the mean prediction $p_j^{-}$ and $p_j^{\mathcal D}$ does not imply it. A trained target satisfies the condition approximately, and \Cref{subsec:stat,app:null} measure how closely: $\mu_j$ accounts for $91.1$--$93.3\%$ of the average non-member gain on the six corpora (\Cref{tab:nullcentering}).}

\subsection{Theorem 1: Positive Conditional Member Mean}
\label{app:memberproof}

\dianaMemberMean*

\mypara{Roadmap} The proof has two parts. Part~1 (Steps 1--4) computes the centered gain for each possible memorized token and shows that its average is positive. Part~2 (Step 5) passes to the calibrated gain. This step needs a separate argument, because the variance, and hence the weight $1/(\tau+\sigma_j^2)$, depends on which token is memorized, and unequal positive weights can change the sign of an average that contains both positive and negative values. \Cref{lem:weights} bounds how unequal the weights may be.

\begin{lemma}[Bounded weights preserve a positive mean]
\label{lem:weights}
Let $S$ and $W$ be random variables with finitely many values and $0<w_{\min}\le W\le w_{\max}$. Let $m\coloneqq\E[S]>0$ be the mean of $S$, and let $N\coloneqq\E[\max\{-S,0\}]$ be the average size of its negative values, with $N=0$ if $S$ is never negative. If
\begin{equation*}
\frac{w_{\max}}{w_{\min}}<1+\frac{m}{N},
\end{equation*}
where the right side is read as $+\infty$ when $N=0$, then $\E[WS]>0$.
\end{lemma}

\mypara{Intuition} Reweighting can lower a positive mean only by giving the negative values of $S$ more weight than its positive values. On average, the positive values contribute $m+N$ and the negative values contribute $N$, so the ratio $m/N$ measures how strongly the positive values dominate. The lemma says that the mean stays positive as long as the largest weight is less than $1+m/N$ times the smallest weight.

\begin{proof}
Split $S=S^{+}-S^{-}$ into its positive part $S^{+}=\max\{S,0\}$ and negative part $S^{-}=\max\{-S,0\}$, so that $\E[S^{-}]=N$ and $\E[S^{+}]=\E[S]+\E[S^{-}]=m+N$. Both parts are nonnegative, so the worst case gives every positive value the smallest weight and every negative value the largest weight:
\begin{equation*}
\E[WS]=\E[WS^{+}]-\E[WS^{-}]\ge w_{\min}(m+N)-w_{\max}N.
\end{equation*}
If $N=0$, the right side equals $w_{\min}m>0$. Otherwise, dividing by $w_{\min}N>0$ shows that the right side is positive exactly when $w_{\max}/w_{\min}<1+m/N$.
\end{proof}

\begin{proof}[Proof of \Cref{prop:member}]
\textbf{Step 1: Setup.} Fix a prefix $x_{<j}$, full-support domain and reference distributions on a finite vocabulary with at least two tokens, and $0<\alpha_j<1$ in \Cref{eq:mixture}. For a member, the observed token $x_j$ is also a memorized token. As in \Cref{prop:null}, we treat it as random: $Z\sim p_j^{\mathcal D}$, with $z$ denoting one of its values. Memorizing $z$ gives the prediction
\begin{equation*}
p_{j,z}^{+}(v)=(1-\alpha_j)p_j^{\mathcal D}(v)+\alpha_j\mathbf1_{\{v=z\}},
\qquad v\in\mathcal V.
\end{equation*}
All quantities in \Cref{eq:diana} are computed from this prediction and therefore depend on $z$; we write $\scal_j(z)$, $\sigma_j^2(z)$, and $\pcal_j(z)=\scal_j(z)/(\tau+\sigma_j^2(z))$. Expectations average over the memorized token, $\E[f(Z)]=\sum_zp_j^{\mathcal D}(z)f(z)$, with the domain law, the reference law, and $\alpha_j$ held fixed. Within this proof we abbreviate
\begin{equation*}
b_j(v)\coloneqq\log\frac{p_j^{\mathcal D}(v)}{p_j^{\mathrm R}(v)},
\qquad
\bar b_j\coloneqq\sum_vp_j^{\mathcal D}(v)b_j(v),
\qquad
c_j(z)\coloneqq\log\!\left(1+\frac{\alpha_j}{(1-\alpha_j)p_j^{\mathcal D}(z)}\right)>0.
\end{equation*}
Here $b_j$ is the domain-to-reference log-ratio and $c_j(z)$ is the extra log-probability that memorization adds to token $z$.

\textbf{Part 1: the centered gain.}

\textbf{Step 2: The gain function.} For $v\ne z$, the member prediction is $(1-\alpha_j)p_j^{\mathcal D}(v)$. For $v=z$, it is $(1-\alpha_j)p_j^{\mathcal D}(z)+\alpha_j=(1-\alpha_j)p_j^{\mathcal D}(z)\,e^{c_j(z)}$. Dividing by $p_j^{\mathrm R}(v)$ and taking logarithms gives
\begin{equation*}
b_j(v)+\log(1-\alpha_j)+c_j(z)\mathbf1_{\{v=z\}} = \gain_j(v),
\qquad v\in\mathcal V,
\end{equation*}
which is the gain $\gain_j(v)$.

\textbf{Step 3: The centered gain.} Under $p_{j,z}^{+}$, the target-weighted mean is $\mu_j=(1-\alpha_j)\sum_vp_j^{\mathcal D}(v)\gain_j(v)+\alpha_j\gain_j(z)$, so
\begin{equation*}
\scal_j(z)=\gain_j(z)-\mu_j=(1-\alpha_j)\Bigl[\gain_j(z)-\sum_vp_j^{\mathcal D}(v)\gain_j(v)\Bigr].
\end{equation*}
By Step 2, $\gain_j(z)=b_j(z)+\log(1-\alpha_j)+c_j(z)$ and $\sum_vp_j^{\mathcal D}(v)\gain_j(v)=\bar b_j+\log(1-\alpha_j)+p_j^{\mathcal D}(z)c_j(z)$. Subtracting cancels $\log(1-\alpha_j)$:
\begin{equation}
\scal_j(z)
=\underbrace{(1-\alpha_j)\bigl[b_j(z)-\bar b_j\bigr]}_{\text{baseline deviation}}
+\underbrace{(1-\alpha_j)\bigl(1-p_j^{\mathcal D}(z)\bigr)c_j(z)}_{\text{memorization contribution}}.
\label{eq:member}
\end{equation}
The baseline deviation can have either sign; the memorization contribution is strictly positive.
% Resolved: the centered-gain identity is labeled and referenced above; its terms are explained in their current order. Original professor comment: \bruno{missing reference}

\textbf{Step 4: The mean centered gain.} Because $Z\sim p_j^{\mathcal D}$, $\E[b_j(Z)]=\bar b_j$, so the baseline deviation averages to zero and
\begin{equation}
m_j\coloneqq\E[\scal_j(Z)]=(1-\alpha_j)\sum_zp_j^{\mathcal D}(z)\bigl(1-p_j^{\mathcal D}(z)\bigr)\log\!\left(1+\frac{\alpha_j}{(1-\alpha_j)p_j^{\mathcal D}(z)}\right).
\label{eq:membermean_expanded}
\end{equation}
Full support and at least two tokens give $0<p_j^{\mathcal D}(z)<1$, so every summand is positive and $m_j>0$. Individual centered gains can still be negative.

\textbf{Part 2: the calibrated gain.}

\textbf{Step 5: The mean calibrated gain.} We now show that dividing by $\tau+\sigma_j^2$ keeps the mean positive once $\tau$ is large enough. We proceed in five short steps.
\begin{itemize}[leftmargin=*,topsep=2pt,itemsep=3pt]
\item \emph{What changes.} The calibrated gain is the centered gain multiplied by a weight, $\pcal_j(z)=W(z)\scal_j(z)$ with $W(z)\coloneqq1/(\tau+\sigma_j^2(z))$. For a non-member, the variance is computed from a prediction that does not depend on the observed token, so the weight is a constant and the mean keeps its sign (\Cref{app:nullproof}). For a member, the prediction $p_{j,z}^{+}$ depends on which token $z$ is memorized, so the variance $\sigma_j^2(z)$ and the weight $W(z)$ vary with $z$. If negative centered gains happened to receive larger weights than positive ones, the weighted mean could become negative. \Cref{lem:weights} bounds how unequal the weights can be before this happens, with $S=\scal_j(Z)$ and $W=W(Z)$.
\item \emph{The quantities in the lemma.} The mean is $m_j=\E[\scal_j(Z)]>0$ from Step 4. The negative part is $N_j\coloneqq\E[\max\{-\scal_j(Z),0\}]$, the average size of the negative centered gains; these arise from the baseline deviation in \Cref{eq:member} when the memorized token's domain-to-reference log-ratio is below its domain average. Let $\sigma_{j,\min}^2$ and $\sigma_{j,\max}^2$ be the smallest and largest variances over the finitely many possible memorized tokens. All four quantities are determined by the domain law, the reference law, and $\alpha_j$; none depends on $\tau$.
\item \emph{How $\tau$ limits the weight ratio.} For every $z$, the weight lies between $w_{\min}\coloneqq1/(\tau+\sigma_{j,\max}^2)$ and $w_{\max}\coloneqq1/(\tau+\sigma_{j,\min}^2)$. Their ratio is
\begin{equation*}
\frac{w_{\max}}{w_{\min}}=\frac{\tau+\sigma_{j,\max}^2}{\tau+\sigma_{j,\min}^2}=1+\frac{\sigma_{j,\max}^2-\sigma_{j,\min}^2}{\tau+\sigma_{j,\min}^2},
\end{equation*}
which decreases toward one as $\tau$ grows: a larger $\tau$ makes the weights more nearly equal.
\item \emph{Applying the lemma.} The lemma's condition $w_{\max}/w_{\min}<1+m_j/N_j$ becomes $(\sigma_{j,\max}^2-\sigma_{j,\min}^2)/(\tau+\sigma_{j,\min}^2)<m_j/N_j$. Multiplying both sides by $N_j(\tau+\sigma_{j,\min}^2)\ge0$ gives
\begin{equation}
N_j\bigl(\sigma_{j,\max}^2-\sigma_{j,\min}^2\bigr)<m_j\bigl(\tau+\sigma_{j,\min}^2\bigr),
\label{eq:member_floor_condition}
\end{equation}
which also covers $N_j=0$. Whenever \Cref{eq:member_floor_condition} holds, the lemma gives $\E[\pcal_j(Z)]>0$.
\item \emph{Solving for $\tau$.} The left side of \Cref{eq:member_floor_condition} does not depend on $\tau$, and the right side grows linearly in $\tau$ with slope $m_j>0$. Rearranging, the condition holds for every $\tau>\tau_j^{*}$, where
\begin{equation*}
\tau_j^{*}\coloneqq\max\left\{0,\ \frac{N_j}{m_j}\bigl(\sigma_{j,\max}^2-\sigma_{j,\min}^2\bigr)-\sigma_{j,\min}^2\right\}.
\end{equation*}
This threshold is finite because $m_j>0$ and all other quantities are finite.
\end{itemize}
Therefore, for a target sequence included in training and under the single-spike model, every scored position $j$ has a finite threshold $\tau_j^{*}$ such that every $\tau>\tau_j^{*}$ yields $\E[\pcal_j]>0$.
\end{proof}

\mypara{Reading the threshold} The threshold $\tau_j^{*}$ grows with two factors. The first, $N_j/m_j$, compares the negative centered gains with the positive mean: the more negative mass there is, the more equal the weights must be. The second, $\sigma_{j,\max}^2-\sigma_{j,\min}^2$, is the spread of the variance across possible memorized tokens: it is the only source of unequal weights. If the variance does not change with the memorized token, the spread is zero, $\tau_j^{*}=0$, and every $\tau>0$ preserves the positive mean. Taking $\tau$ above $\max_j\tau_j^{*}$ gives one value for all scored positions. Because $\tau_j^{*}$ depends on the domain law, the reference law, and the memorization strength, none of which the attacker observes, the theorem shows that a suitable $\tau$ exists but does not fix its value. We use $\tau=1$, supported by the $\tau$ sweep (\Cref{subsec:sensitivity,app:floor}) and by the positive calibrated member mean at every checkpoint of the training ladder (\Cref{app:ladder}).

\subsection{Proposition 2: Concavity in Memorization Strength}
\label{app:concaveproof}

\dianaConcavity*

\begin{proof}[Proof of \Cref{prop:concave}]
We use the setting of \Cref{app:memberproof}, where Steps 1--4 derive the centered member mean in \Cref{eq:membermean_expanded}.

\textbf{Step 1: Write one memorization contribution in terms of token probability.} Fix one possible memorized token $z$. Its probability after memorization is $u=p_j^{\mathcal D}(z)+(1-p_j^{\mathcal D}(z))\alpha_j$, so $1-u=(1-\alpha_j)(1-p_j^{\mathcal D}(z))$. Substitution gives
\begin{align*}
&(1-\alpha_j)(1-p_j^{\mathcal D}(z))\log\!\left(1+\frac{\alpha_j}{(1-\alpha_j)p_j^{\mathcal D}(z)}\right)\\
&\hspace{3em}=(1-u)\log\frac{u(1-p_j^{\mathcal D}(z))}{p_j^{\mathcal D}(z)(1-u)}.
\end{align*}
This is one summand of \Cref{eq:membermean_expanded} before multiplication by the fixed domain probability $p_j^{\mathcal D}(z)$.

\textbf{Step 2: Differentiate twice.} Holding $p_j^{\mathcal D}(z)$ fixed, the first derivative of the preceding expression is
\begin{equation*}
\frac{d}{du}\left[(1-u)\log\frac{u(1-p_j^{\mathcal D}(z))}{p_j^{\mathcal D}(z)(1-u)}\right]
=-\log\frac{u(1-p_j^{\mathcal D}(z))}{p_j^{\mathcal D}(z)(1-u)}+\frac1u.
\end{equation*}
Differentiating once more gives
\begin{equation}
\frac{d^2}{du^2}\left[(1-u)\log\frac{u(1-p_j^{\mathcal D}(z))}{p_j^{\mathcal D}(z)(1-u)}\right]
=-\frac{1}{u(1-u)}-\frac{1}{u^2}
=-\frac{1}{u^2(1-u)}<0.
\label{eq:reinforcement_concavity}
\end{equation}
The probability $u$ is affine in $\alpha_j$, with derivative $1-p_j^{\mathcal D}(z)$. The chain rule therefore multiplies each second derivative by $(1-p_j^{\mathcal D}(z))^2$. Averaging with the fixed probabilities $p_j^{\mathcal D}(z)$ in \Cref{eq:membermean_expanded} yields
\begin{equation*}
\frac{d^2}{d\alpha_j^2}\E[\scal_j]
=-\sum_z\frac{p_j^{\mathcal D}(z)(1-p_j^{\mathcal D}(z))}{(1-\alpha_j)[p_j^{\mathcal D}(z)+(1-p_j^{\mathcal D}(z))\alpha_j]^2}<0.
\end{equation*}
Therefore, under the single-spike assumptions, the expected centered member gain $\E[\scal_j]$ is strictly concave in the memorization strength $\alpha_j$, which proves \Cref{prop:concave}.

% Commented out 2026-09-23 at the author's request; the proof of Proposition 2 ends at Step 2.
% \textbf{Step 3: Check the endpoints and interpret the shape.} As $\alpha_j\downarrow0$, the logarithm in every term of \Cref{eq:membermean_expanded} tends to zero. As $\alpha_j\uparrow1$, $u\uparrow1$ and each expression in Step 1 also tends to zero, because $(1-u)\log(1/(1-u))\to0$. The finite sum therefore has zero limits at both endpoints. Together with the positive interior mean from Step 4 of \Cref{app:memberproof} and strict concavity from Step 2, this gives a unique interior maximum: the centered member mean first rises and then falls.
\end{proof}

Empirically, the centered and calibrated member means both rise and then fall over training; at $\tau=1$, the calibrated mean remains positive at every checkpoint (\Cref{app:ladder}).

\FloatBarrier
% Moved from Section 3.4 to the appendix on 2026-09-24 at the author's request.
% Algorithmic specification. Split out of the method section so the derivation and the
% implementation can be edited independently. Line numbers in the prose walkthrough are
% verified against the rendered PDF; re-check them after adding or removing pseudocode lines.
\newsavebox{\dianaalgorithmbox}
\begin{lrbox}{\dianaalgorithmbox}
\begin{minipage}{0.54\textwidth}
\footnotesize
\begin{algorithm}[H]
\caption{Attack scoring with \ourmethod}
\label{alg:diana}
\DontPrintSemicolon
\SetKwInOut{Input}{input}\SetKwInOut{Output}{output}
\SetKwComment{Cmt}{$\triangleright$\,}{}
\SetCommentSty{textit}
\SetKwFunction{GM}{GainMoments}
\SetKwProg{Fn}{function}{:}{}
\Input{models $\mtarget,\mref$; target sequence $\mathbf x=(x_1,\ldots,x_n)$; aggregation rule $\mathcal A$; hyperparameter $\tau>0$}
\Output{attack score for $\mathbf x$}
\Fn{\GM{$\mathbf x$}}{
  \For{$j\gets2$ \KwTo $n$}{
    $\ptarget_j\gets\mtarget(\cdot\mid x_{<j})$;\quad $\pref_j\gets\mref(\cdot\mid x_{<j})$\;
    $\gain_j\gets\log\ptarget_j-\log\pref_j$\;
    $\mu_j\gets\langle\ptarget_j,\gain_j\rangle$\;
    $\hat{\sigma}_j^2\gets\max\{\langle\ptarget_j,\gain_j^{\odot2}\rangle-\mu_j^{2},0\}$\;
    $\gain_j^{\mathrm{obs}}\gets\gain_j(x_j)$\;
  }
  \KwRet $(\gain^{\mathrm{obs}},\mu,\hat{\sigma}^2)$\;
}
$(\gain^{\mathrm{obs}},\mu,\hat{\sigma}^2)\gets$ \GM{$\mathbf x$}\;
\For{$j\gets2$ \KwTo $n$}{
  $\scal_j\gets\gain_j^{\mathrm{obs}}-\mu_j$\;
  $\pcal_j\gets\scal_j/(\tau+\hat{\sigma}_j^2)$\;
}
\KwRet $\mathcal A(\pcal_2,\dots,\pcal_n)$
\end{algorithm}
\end{minipage}
\end{lrbox}
\Needspace{\dimexpr\ht\dianaalgorithmbox+\dp\dianaalgorithmbox+6\baselineskip\relax}
\section{Algorithmic Specification}
\label{app:algo}
\label{sec:algo}

\autoref{alg:diana} computes the calibrated gains $\pcal_j$ and passes them to the host attack's aggregation rule $\mathcal A$.

\begingroup
\setlength{\columnsep}{26pt}
\setlength{\intextsep}{3pt}
\begin{wrapfigure}{r}{0.54\textwidth}
\usebox{\dianaalgorithmbox}
\end{wrapfigure}
\noindent
\texttt{GainMoments} (Lines~1--8) needs only one forward pass of each model over $\mathbf x$, because both models are causal. At each prefix, it forms the gain vector over the vocabulary and its target-weighted moments: inner products sum over the vocabulary, $\gain_j^{\odot2}$ squares each entry, and the maximum in Line~6 removes negative roundoff. The hat marks a variance computed from the trained target. Lines~11--12 center each observed gain and divide it by $\tau+\hat{\sigma}_j^2$, as in \Cref{eq:diana}; we use $\tau=1$ throughout (\Cref{app:floor}). Line~13 keeps the host rule; for example, \textsc{Ratio}$+$\ourmethod replaces $\gain_j^{\mathrm{obs}}$ with $\pcal_j$ in \Cref{eq:ratiogain}, and the resulting score is thresholded to predict membership. With top-$k$ probabilities (\Cref{app:topk}), Lines~5--6 use both models' renormalized probabilities on the union of their top-$k$ tokens, and Line~7 stays exact.

\par
\endgroup

\FloatBarrier
\section{Expanded Related Work}
\label{app:related}

\mypara{Attack access and difficulty calibration} Early membership inference attacks use shadow models~\citep{shokri2017membership,salem2018mlleaks} or a loss threshold~\citep{yeom2018}. Subsequent work analyzes Bayes-optimal membership tests~\citep{sablayrolles2019whitebox}, develops white-box attacks using model internals~\citep{nasr2019comprehensive,leino2020stolen,li2023mope}, and studies label-only access~\citep{choquettechoo2021labelonly,he2025labelonly}. Difficulty calibration adjusts for the fact that target sequences can receive favorable scores without being members. Reference-model comparisons~\citep{watson2021importance,mireshghallah2022quantifying}, likelihood-ratio tests built from shadow-model scores~\citep{carlini2022membership,ye2022enhanced}, and cascading or proxy attacks~\citep{ndss26cpmia} pursue this objective with different modeling and access requirements. Shadow-model score distributions describe how a fixed target sequence is scored across training runs; estimating them at LLM scale requires auxiliary data and repeated model training~\citep{hayes2026exploring}. \ourmethod adopts the same counterfactual question: what gain could arise without training on the target sequence? It answers at each prefix by computing gain moments across possible continuations under the queried target. The target supplies a proxy for the domain law $p_j^{\mathcal D}$; for idealized mean predictions satisfying $p_j^{-}=p_j^{\mathcal D}$, \Cref{prop:null} establishes exact null centering. This provides a token-level non-member baseline without training shadow models. The moments describe variation across continuations of a fixed model, whereas shadow-model score distributions describe variation across training runs.

\mypara{Memorization and text recovery} Extraction attacks demonstrate that language models can reproduce training text~\citep{carlini2021extracting,nasr2023scalable}, while memorization studies examine its prevalence and training dynamics~\citep{carlini2023quantifying,tirumala2022memorization,satvaty2025}. Related work investigates private-text reconstruction~\citep{zhang2022text} and copyright leakage~\citep{karamolegkou2023copyright}. Recovering memorized text and determining whether a supplied target sequence was used for training probe different aspects of this behavior. Systematic evaluations report limited membership discrimination in pre-training settings~\citep{duan2024llmmia,das2025blind,meeus2025sokmembershipinferenceattacks}; studies of fine-tuned models document substantial memorization and membership leakage~\citep{mireshghallah2022empirical,zeng2024exploring}.

\mypara{Language-model membership scores} Min-K\% averages the lowest token log-probabilities~\citep{shi2024}, and Min-K\%++ applies lower-tail aggregation after standardizing log-probabilities under the target distribution~\citep{zhang2025}. DC-PDD calibrates probabilities using corpus token frequencies~\citep{zhang2024dcpdd}; neighborhood attacks compare a target sequence with perturbed texts~\citep{mattern2023neighbourhood}. ReCall and Con-ReCall use conditional likelihoods and contrastive scoring~\citep{xie2024recall,wang2025recall}, and other work develops context-aware attacks~\citep{chang2024context} or adapts language models as membership detectors~\citep{fu2025mia}. Min-K\%++ shares the use of predictive moments with \ourmethod: it standardizes a single model's log-probabilities, whereas \ourmethod centers target-to-reference gains and weights them by their regularized variance. \rev{\Cref{app:broadness} compares \ourmethod's centering with centering each model under its own prediction, as the reasoning of Min-K\%++ suggests.} \Cref{app:compute} gives the access and implementation details of our evaluated baselines.

\mypara{Gain aggregation after fine-tuning} Reference-based attacks score changes in a target sequence's likelihood relative to a reference model~\citep{carlini2021extracting,watson2021importance}. \wbc~\citep{chen2026window} decomposes observed gains into membership signal, sparse contamination, and dense noise, motivating a windowed sign-test ensemble. EZ-MIA~\citep{ilic2026powerful} selects positions where the target's most probable token is incorrect and compares positive and negative gains within those positions. \rev{SPV-MIA~\citep{fu2024} and DF-MIA~\citep{huang2025dfmia} each fine-tune an additional reference model, on text generated by the target and on the target sequences under test, respectively, whereas \ourmethod uses the existing pre-trained model and trains nothing. ACMIA~\citep{zarezade2025acmia} calibrates the target's probabilities with a temperature and uses no reference model; it is designed for pre-training data. Token-level InfoRMIA~\citep{tao2025informia} also uses the next-token distributions of the target and reference models and adds a KL term to the token's log-ratio, whereas \ourmethod subtracts the gain that a non-member token receives on average.} \ourmethod uses \wbc's signal model to motivate estimating the gain expected from ordinary domain continuations. Under the idealized domain-matching model, the calibrated gain has zero conditional mean for non-members (\Cref{prop:null}). The calibrated gain can be passed to the existing aggregation rules, as evaluated in \Cref{tab:main,app:systematic}.

\mypara{Other inference settings} Membership inference also considers document-level and user-level evidence~\citep{meeus2024did,kandpal2024,puerto2025}, loss trajectories and sequential metrics~\citep{li2022trajectory,li2024seqmia}, examples supplied through in-context learning~\citep{wen2024membershipinferenceattacksincontext}, preference data used for alignment~\citep{feng2025exposingprivacygapsmembership}, and vision-language models~\citep{hu2025membershipinferenceattacksvisionlanguage}. These settings vary the membership unit, the training procedure, or the observations available to the attacker. Our experiments concern membership of a target sequence in a fine-tuning corpus.

\mypara{Token selection and defenses} Unequal token contributions also motivate Rho-1's selection of pre-training tokens using excess loss against a reference model~\citep{lin2024rho} and analyses of how safety alignment affects a small set of response positions~\citep{qi2024safety}. DP-SGD limits training-data influence through clipped, noisy gradient updates~\citep{abadi2016deep,yu2021dpfederated}; low-rank adaptation learns low-rank parameter updates. \Cref{app:transfer} evaluates membership inference under both training procedures. Unlearning benchmarks study the removal of specified knowledge after training~\citep{maini2024tofu}.

\FloatBarrier
\section{Evaluation Protocol and Baselines}
\label{app:compute}

\mypara{Data and target models} The primary experiment uses six Cosmopedia corpora: Stanford, Khan Academy, Stories, AutoMathText, Web Samples v2, and WikiHow. Members and non-members are sampled from the same corpus and separated before fine-tuning. The primary splits contain $20{,}000$ target sequences per class, except Khan Academy with $10{,}000$ per class; the latter has only $21{,}688$ documents satisfying the $512$-token eligibility criterion. XSum, CC-News, and Wikipedia use $10{,}000$ target sequences per class. \rev{The public CC-News corpus contains repeated articles, so we remove the CC-News non-members that share more than half of their $8$-word sequences with the member set ($8.9\%$ of the non-members, including the $3.8\%$ that are exact copies of a member article) and evaluate on the remaining $9{,}112$. No other corpus has an exact copy of a member among its non-members.} The target model and its reference share a tokenizer within each comparison.

\mypara{Corpus provenance} The non-generated corpora are the documents from \texttt{EdinburghNLP/xsum}~\citep{narayan2018xsum}, articles from \texttt{vblagoje/cc\_news}~\citep{hamborg2017newsplease}, and the \texttt{20231101.en} snapshot of \texttt{wikimedia/wikipedia}~\citep{wikimedia2023wikipedia}. Our synthetic corpora come from the original \texttt{HuggingFaceTB/cosmopedia} release~\citep{benallal2024cosmopedia}.

\mypara{Training} The main \olmoe targets use one epoch and learning rate $5\times10^{-6}$. Llama-3.1-8B uses the same schedule; Qwen2.5-1.5B uses three epochs at $10^{-5}$. The \pythia 160M, 1B, and 6.9B targets use three epochs at $10^{-5}$; the 410M, 1.4B, and 2.8B targets use the one-epoch settings below. Transfer, target-size, reference-size, full fine-tuning, and utility comparisons reuse the same checkpoint for each target. The attack-evaluation ladder uses \olmoe at $2\times10^{-6}$ for ten epochs, with three seeds and one checkpoint per $625$ steps. The centered member-gain diagnostic in \Cref{fig:theory}(a) extends this recipe to twenty epochs and evaluates $800$ members per checkpoint (\Cref{app:ladder}). LoRA and DP-SGD are separate training comparisons described in \Cref{app:transfer}.

\mypara{Checkpoint selection} The XSum, CC-News, and Wikipedia targets use the checkpoints with the lowest token-weighted NLL on $2{,}000$ additional validation documents per corpus, disjoint from both attack classes after text and token-prefix deduplication. Each is selected at epoch $1$ and learning rate $5\times10^{-6}$ from its saved trajectory.

\mypara{Additional model recipes} \pythia-410M, \pythia-1.4B, \pythia-2.8B, and OPT-1.3B use one epoch at learning rates $2\times10^{-5}$, $6\times10^{-6}$, $5\times10^{-6}$, and $10^{-5}$, respectively. Mamba-1.4B uses the first epoch of a ten-epoch trajectory at $3\times10^{-5}$. All use AdamW, effective batch size $32$, weight decay $0.1$, $100$ warmup steps, linear decay, and seed $42$; the scheduler horizon is one epoch for the dense targets and ten for Mamba. The dense targets use FP32 master weights with BF16 autocast. Validation uses $2{,}000$ separate documents.

\mypara{Reference-free baselines} Loss~\citep{yeom2018} uses the target's sequence likelihood. ZLIB and Lowercase~\citep{carlini2021extracting} normalize by compressed text length and by likelihood after lowercasing, respectively. Equal token length does not make compressed byte length constant, so ZLIB remains distinct from Loss. Min-K\%~\citep{shi2024} averages the lowest $20\%$ of token log-probabilities; Min-K\%++~\citep{zhang2025} applies the corresponding lower-tail aggregation after standardizing target log-probabilities by their target-distribution moments. DC-PDD~\citep{zhang2024dcpdd} combines target probabilities with C4 token frequencies, using cap $0.01$ and the first occurrence of each token type among the $511$ predicted positions. Neighborhood~\citep{mattern2023neighbourhood} compares the target sequence's likelihood with the mean likelihood of $50$ single-token substitutions proposed by RoBERTa-base with embedding dropout $0.7$. Substitutions lie within the masked model's context, and each neighbor retains the rest of the document. \textsc{ReCall}~\citep{xie2024recall} conditions on four known non-member examples of at most $256$ tokens each. Con-ReCall~\citep{wang2025recall} contrasts seven such examples from each class with $\gamma=1$; it additionally requires known members (Seq.+M in the tables). Both use five stratified folds: prefixes are drawn outside the scored fold, so every target sequence is evaluated without appearing in its own conditioning context. We score only target-sequence tokens $2$--$512$, excluding prefix tokens from the likelihood. The text-only Bag-of-Words control~\citep{das2025blind} uses a random forest trained on word-frequency features from the original documents and membership labels, with out-of-fold predictions from five stratified folds over the complete primary split. Its forest uses $100$ trees, maximum depth $2$, minimum leaf size $5$, and a minimum document frequency of $0.05$. Its AUC is $0.498$--$0.503$ across the six primary splits, detecting no substantial separation from word frequencies.

\mypara{White-box baselines} MoPe~\citep{li2023mope} and GradNorm~\citep{nasr2019comprehensive} use target parameters and gradients, respectively, and are evaluated on the complete primary splits, as are all other baselines. MoPe averages ten weight perturbations with noise scale $0.002$, selected using Stanford membership labels by maximizing its AUC over scales from $0.0005$ to $0.01$. GradNorm scores the negated norm of the loss gradient over all parameters.

\mypara{Reference-based baselines} \textsc{Diff} and \textsc{Ratio}~\citep{carlini2021extracting,watson2021importance} aggregate target-to-reference gains; \wbc~\citep{chen2026window} uses windowed sign comparisons, with window lengths $\{2,3,4,6,9,13,18,25,32,40\}$ in our implementation. \ourmethod replaces their token gains with $\pcal_j$ while retaining the host aggregation.

EZ-MIA~\citep{ilic2026powerful} uses the same pre-trained reference as \textsc{Diff}, \textsc{Ratio}, and \wbc. It divides the sum of positive gains by the absolute sum of negative gains over positions where the target's most probable token differs from the observed token. Following the released implementation, we skip the first predicted position, require at least two remaining error positions, add $10^{-12}$ to a positive denominator, and return zero if the negative-gain sum is zero. None of the $220{,}000$ target sequences triggers either fallback. EZ-MIA$+$\ourmethod substitutes $\pcal_j$ while retaining the error-position mask and aggregation; it also has no fallback cases. Both variants share fresh target and reference forward passes on the complete primary splits, with the same fixed $\tau=1$. Top-1 access therefore includes observed-token probabilities from both models and the target's most probable token; \ourmethod additionally uses both full-vocabulary distributions.

\mypara{Scoring and uncertainty} All \ourmethod{} evaluations use $\tau=1$, including the primary and transfer comparisons, training ladder, and calibrated baselines. The exceptions are the $\tau$ sweep and the ablation that sets $\tau=0$. \Cref{app:floor} shows robustness across positive values. Scoring requires no membership labels or statistics of the target-sequence pool. The full-split baseline evaluations use $500$ sequence-bootstrap resamples with seed $0$. Appendix performance tables report estimates with smaller $\pm$ bootstrap standard deviations. These intervals measure uncertainty from sampling target sequences for fixed target models; the three-seed ladder separately measures training variability. TPR is the largest empirical ROC value whose FPR is at most the stated budget. With $10{,}000$ and $20{,}000$ non-members, a $0.1\%$ FPR budget allows at most $10$ and $20$ false positives, respectively.

\mypara{Features and computation} \ourmethod{} and the gain-based baselines reuse target and reference forward passes on each target sequence. At each position, extraction records the observed-token log-probabilities, gain, mean gain, and second gain moment; the variance is the second moment minus the squared mean. The vocabulary reductions cost $O(V)$ per position and scoring these stored quantities is CPU-only. Lowercase, Min-K\%++, conditioning-based attacks and the white-box attacks require their respective additional passes or features.

In attack-performance tables, the best and second best entries are bold and underlined, respectively.

\FloatBarrier
\section{Complete Primary Results and Sensitivity Detail}
\label{app:systematic}

The following tables report all six primary corpora, including Khan Academy, Stories, and Web Samples v2 beyond the three shown in \Cref{tab:main}. They give AUC and TPR at $10\%$, $1\%$, and $0.1\%$ FPR. Each cell includes its recorded bootstrap standard deviation. The best result is bold and the second best is underlined. Target-sequence counts and access requirements are specified in \Cref{app:compute}. \textsc{Ratio}$+$\ourmethod has the highest estimate at every operating point on each corpus. Absolute improvements need not increase monotonically as the FPR decreases; the operating points measure different portions of the ROC curve.

\begin{table}[!htbp]
\centering
\caption{\textbf{\olmoe on Stanford.} Complete results with bootstrap standard deviations.}
\label{tab:mainfull}
% Generated by analysis/make_evaluation_assets.py; do not edit numbers by hand.
\begingroup
\dianatablestyle
\setlength{\tabcolsep}{2pt}
\dianafitwidth{14}{
\begin{tabular}{llcrrr>{\columncolor{TableFocus}}r}
\toprule[.8pt]
\bfseries \multirow{2}{*}{Type} & \bfseries \multirow{2}{*}{Method} & \bfseries \multirow{2}{*}{Access} & \bfseries \multirow{2}{*}{AUC} & \multicolumn{3}{c}{\bfseries TPR at FPR} \\
\cmidrule(lr){5-7}
 &  &  &  & 10\% & 1\% & \bfseries 0.1\% \\
\midrule
\multirow{1}{42pt}{\raggedright Text-only} & Bag-of-Words & Text & .501\uncert{.003} & .101\uncert{.003} & .011\uncert{.001} & .001\uncert{.000} \\
\midrule
\multirow{9}{42pt}{\raggedright Reference-free} & Loss & Seq. & .674\uncert{.003} & .270\uncert{.004} & .070\uncert{.003} & .012\uncert{.002} \\
 & ZLIB & Seq. & .608\uncert{.003} & .190\uncert{.004} & .030\uncert{.002} & .006\uncert{.001} \\
 & Lowercase & Seq. & .680\uncert{.002} & .281\uncert{.005} & .054\uncert{.003} & .013\uncert{.002} \\
 & Min-K\% & Token & .702\uncert{.003} & .309\uncert{.005} & .098\uncert{.004} & .025\uncert{.004} \\
 & Min-K\%++ & Vocab. & .805\uncert{.002} & .531\uncert{.005} & .224\uncert{.008} & .080\uncert{.012} \\
 & \textsc{ReCall} & Seq. & .677\uncert{.003} & .248\uncert{.005} & .038\uncert{.002} & .010\uncert{.001} \\
 & Neighborhood & Seq. & .574\uncert{.003} & .146\uncert{.004} & .015\uncert{.001} & .002\uncert{.000} \\
 & Con-ReCall & Seq.+M & .505\uncert{.003} & .125\uncert{.003} & .013\uncert{.001} & .003\uncert{.000} \\
 & DC-PDD & Token & .653\uncert{.003} & .220\uncert{.005} & .025\uncert{.002} & .001\uncert{.000} \\
\midrule
\multirow{2}{42pt}{\raggedright White-box} & MoPe & Weights & .802\uncert{.002} & .514\uncert{.006} & .154\uncert{.006} & .023\uncert{.008} \\
 & GradNorm & Grad. & .780\uncert{.002} & .465\uncert{.006} & .141\uncert{.008} & .019\uncert{.005} \\
\midrule
\multirow{8}{42pt}{\raggedright Reference-based} & \textsc{Diff} & Seq. & .810\uncert{.002} & .533\uncert{.005} & .235\uncert{.007} & .093\uncert{.009} \\
 & \cellcolor{TableDiana}\bfseries \textsc{Diff}\,+\,\ourmethod & \cellcolor{TableDiana}Vocab. & \cellcolor{TableDiana}.918\uncert{.001} & \cellcolor{TableDiana}.799\uncert{.003} & \cellcolor{TableDiana}.623\uncert{.005} & \cellcolor{TableDiana}.470\uncert{.023} \\
\addlinespace[2pt]
 & EZ-MIA & Top-1 & .894\uncert{.002} & .755\uncert{.004} & .542\uncert{.006} & .367\uncert{.013} \\
 & \cellcolor{TableDiana}\bfseries EZ-MIA\,+\,\ourmethod & \cellcolor{TableDiana}Vocab. & \cellcolor{TableDiana}.906\uncert{.002} & \cellcolor{TableDiana}.778\uncert{.003} & \cellcolor{TableDiana}.602\uncert{.006} & \cellcolor{TableDiana}.447\uncert{.013} \\
\addlinespace[2pt]
 & \wbc & Token & .894\uncert{.002} & .746\uncert{.004} & .514\uncert{.007} & .341\uncert{.020} \\
 & \cellcolor{TableDiana}\bfseries \wbc\,+\,\ourmethod & \cellcolor{TableDiana}Vocab. & \cellcolor{TableDiana}\priorbest{.919}\uncert{.001} & \cellcolor{TableDiana}\priorbest{.808}\uncert{.003} & \cellcolor{TableDiana}\priorbest{.630}\uncert{.007} & \cellcolor{TableDiana}\priorbest{.488}\uncert{.021} \\
\addlinespace[2pt]
 & \textsc{Ratio} & Seq. & .876\uncert{.002} & .690\uncert{.005} & .380\uncert{.009} & .146\uncert{.018} \\
 & \cellcolor{TableDiana}\bfseries \textsc{Ratio}\,+\,\ourmethod & \cellcolor{TableDiana}Vocab. & \cellcolor{TableDiana}\oursbest{.925}\uncert{.001} & \cellcolor{TableDiana}\oursbest{.824}\uncert{.003} & \cellcolor{TableDiana}\oursbest{.678}\uncert{.005} & \cellcolor{TableDiana}\oursbest{.542}\uncert{.010} \\
\bottomrule[.8pt]
\end{tabular}
}
\endgroup
\end{table}

\begin{table}[!htbp]
\centering
\caption{\textbf{\olmoe on Khan.} Complete results with bootstrap standard deviations.}
\label{tab:mainfull-khanacademy}
% Generated by analysis/make_evaluation_assets.py; do not edit numbers by hand.
\begingroup
\dianatablestyle
\setlength{\tabcolsep}{2pt}
\dianafitwidth{14}{
\begin{tabular}{llcrrr>{\columncolor{TableFocus}}r}
\toprule[.8pt]
\bfseries \multirow{2}{*}{Type} & \bfseries \multirow{2}{*}{Method} & \bfseries \multirow{2}{*}{Access} & \bfseries \multirow{2}{*}{AUC} & \multicolumn{3}{c}{\bfseries TPR at FPR} \\
\cmidrule(lr){5-7}
 &  &  &  & 10\% & 1\% & \bfseries 0.1\% \\
\midrule
\multirow{1}{42pt}{\raggedright Text-only} & Bag-of-Words & Text & .499\uncert{.004} & .101\uncert{.004} & .008\uncert{.002} & .001\uncert{.000} \\
\midrule
\multirow{9}{42pt}{\raggedright Reference-free} & Loss & Seq. & .643\uncert{.004} & .227\uncert{.007} & .031\uncert{.003} & .002\uncert{.001} \\
 & ZLIB & Seq. & .622\uncert{.004} & .205\uncert{.007} & .024\uncert{.003} & .004\uncert{.001} \\
 & Lowercase & Seq. & .645\uncert{.004} & .229\uncert{.006} & .029\uncert{.004} & .002\uncert{.001} \\
 & Min-K\% & Token & .681\uncert{.004} & .287\uncert{.007} & .055\uncert{.004} & .005\uncert{.002} \\
 & Min-K\%++ & Vocab. & .767\uncert{.003} & .448\uncert{.007} & .153\uncert{.007} & .054\uncert{.011} \\
 & \textsc{ReCall} & Seq. & .680\uncert{.004} & .279\uncert{.007} & .064\uncert{.005} & .010\uncert{.002} \\
 & Neighborhood & Seq. & .566\uncert{.004} & .139\uncert{.005} & .014\uncert{.002} & .002\uncert{.001} \\
 & Con-ReCall & Seq.+M & .486\uncert{.004} & .127\uncert{.005} & .023\uncert{.002} & .005\uncert{.001} \\
 & DC-PDD & Token & .651\uncert{.004} & .223\uncert{.007} & .002\uncert{.002} & .002\uncert{.001} \\
\midrule
\multirow{2}{42pt}{\raggedright White-box} & MoPe & Weights & .776\uncert{.003} & .478\uncert{.007} & .174\uncert{.009} & .040\uncert{.009} \\
 & GradNorm & Grad. & .664\uncert{.004} & .275\uncert{.008} & .039\uncert{.004} & .003\uncert{.001} \\
\midrule
\multirow{8}{42pt}{\raggedright Reference-based} & \textsc{Diff} & Seq. & .796\uncert{.003} & .502\uncert{.007} & .193\uncert{.009} & .023\uncert{.026} \\
 & \cellcolor{TableDiana}\bfseries \textsc{Diff}\,+\,\ourmethod & \cellcolor{TableDiana}Vocab. & \cellcolor{TableDiana}.895\uncert{.002} & \cellcolor{TableDiana}.745\uncert{.006} & \cellcolor{TableDiana}.518\uncert{.013} & \cellcolor{TableDiana}.339\uncert{.016} \\
\addlinespace[2pt]
 & EZ-MIA & Top-1 & .883\uncert{.002} & .732\uncert{.005} & .506\uncert{.009} & .338\uncert{.012} \\
 & \cellcolor{TableDiana}\bfseries EZ-MIA\,+\,\ourmethod & \cellcolor{TableDiana}Vocab. & \cellcolor{TableDiana}.881\uncert{.002} & \cellcolor{TableDiana}.727\uncert{.005} & \cellcolor{TableDiana}.524\uncert{.009} & \cellcolor{TableDiana}\priorbest{.367}\uncert{.020} \\
\addlinespace[2pt]
 & \wbc & Token & .871\uncert{.003} & .695\uncert{.006} & .467\uncert{.008} & .211\uncert{.046} \\
 & \cellcolor{TableDiana}\bfseries \wbc\,+\,\ourmethod & \cellcolor{TableDiana}Vocab. & \cellcolor{TableDiana}\priorbest{.900}\uncert{.002} & \cellcolor{TableDiana}\priorbest{.767}\uncert{.005} & \cellcolor{TableDiana}\priorbest{.561}\uncert{.009} & \cellcolor{TableDiana}.358\uncert{.041} \\
\addlinespace[2pt]
 & \textsc{Ratio} & Seq. & .849\uncert{.003} & .619\uncert{.007} & .230\uncert{.015} & .033\uncert{.012} \\
 & \cellcolor{TableDiana}\bfseries \textsc{Ratio}\,+\,\ourmethod & \cellcolor{TableDiana}Vocab. & \cellcolor{TableDiana}\oursbest{.911}\uncert{.002} & \cellcolor{TableDiana}\oursbest{.790}\uncert{.005} & \cellcolor{TableDiana}\oursbest{.628}\uncert{.007} & \cellcolor{TableDiana}\oursbest{.465}\uncert{.035} \\
\bottomrule[.8pt]
\end{tabular}
}
\endgroup
\end{table}

\begin{table}[!htbp]
\centering
\caption{\textbf{\olmoe on Stories.} Complete results with bootstrap standard deviations.}
\label{tab:mainfull-stories}
% Generated by analysis/make_evaluation_assets.py; do not edit numbers by hand.
\begingroup
\dianatablestyle
\setlength{\tabcolsep}{2pt}
\dianafitwidth{14}{
\begin{tabular}{llcrrr>{\columncolor{TableFocus}}r}
\toprule[.8pt]
\bfseries \multirow{2}{*}{Type} & \bfseries \multirow{2}{*}{Method} & \bfseries \multirow{2}{*}{Access} & \bfseries \multirow{2}{*}{AUC} & \multicolumn{3}{c}{\bfseries TPR at FPR} \\
\cmidrule(lr){5-7}
 &  &  &  & 10\% & 1\% & \bfseries 0.1\% \\
\midrule
\multirow{1}{42pt}{\raggedright Text-only} & Bag-of-Words & Text & .503\uncert{.003} & .099\uncert{.003} & .009\uncert{.001} & .001\uncert{.000} \\
\midrule
\multirow{9}{42pt}{\raggedright Reference-free} & Loss & Seq. & .663\uncert{.003} & .216\uncert{.004} & .049\uncert{.002} & .014\uncert{.003} \\
 & ZLIB & Seq. & .624\uncert{.003} & .201\uncert{.004} & .029\uncert{.002} & .004\uncert{.001} \\
 & Lowercase & Seq. & .652\uncert{.003} & .257\uncert{.005} & .046\uncert{.003} & .005\uncert{.001} \\
 & Min-K\% & Token & .682\uncert{.003} & .249\uncert{.005} & .059\uncert{.003} & .018\uncert{.003} \\
 & Min-K\%++ & Vocab. & .772\uncert{.002} & .453\uncert{.005} & .155\uncert{.005} & .052\uncert{.004} \\
 & \textsc{ReCall} & Seq. & .636\uncert{.003} & .202\uncert{.004} & .026\uncert{.002} & .005\uncert{.001} \\
 & Neighborhood & Seq. & .587\uncert{.003} & .159\uncert{.004} & .016\uncert{.002} & .002\uncert{.000} \\
 & Con-ReCall & Seq.+M & .499\uncert{.003} & .124\uncert{.003} & .015\uncert{.001} & .003\uncert{.000} \\
 & DC-PDD & Token & .660\uncert{.003} & .242\uncert{.005} & .034\uncert{.003} & .000\uncert{.001} \\
\midrule
\multirow{2}{42pt}{\raggedright White-box} & MoPe & Weights & .797\uncert{.002} & .493\uncert{.006} & .112\uncert{.006} & .022\uncert{.006} \\
 & GradNorm & Grad. & .686\uncert{.003} & .347\uncert{.006} & .090\uncert{.006} & .010\uncert{.003} \\
\midrule
\multirow{8}{42pt}{\raggedright Reference-based} & \textsc{Diff} & Seq. & .793\uncert{.002} & .531\uncert{.004} & .276\uncert{.008} & .136\uncert{.007} \\
 & \cellcolor{TableDiana}\bfseries \textsc{Diff}\,+\,\ourmethod & \cellcolor{TableDiana}Vocab. & \cellcolor{TableDiana}.895\uncert{.002} & \cellcolor{TableDiana}.756\uncert{.004} & \cellcolor{TableDiana}\priorbest{.567}\uncert{.007} & \cellcolor{TableDiana}.423\uncert{.016} \\
\addlinespace[2pt]
 & EZ-MIA & Top-1 & .869\uncert{.002} & .700\uncert{.004} & .472\uncert{.008} & .278\uncert{.019} \\
 & \cellcolor{TableDiana}\bfseries EZ-MIA\,+\,\ourmethod & \cellcolor{TableDiana}Vocab. & \cellcolor{TableDiana}.886\uncert{.002} & \cellcolor{TableDiana}.741\uncert{.004} & \cellcolor{TableDiana}.548\uncert{.006} & \cellcolor{TableDiana}.391\uncert{.020} \\
\addlinespace[2pt]
 & \wbc & Token & .867\uncert{.002} & .693\uncert{.004} & .451\uncert{.008} & .280\uncert{.013} \\
 & \cellcolor{TableDiana}\bfseries \wbc\,+\,\ourmethod & \cellcolor{TableDiana}Vocab. & \cellcolor{TableDiana}\priorbest{.897}\uncert{.002} & \cellcolor{TableDiana}\priorbest{.760}\uncert{.004} & \cellcolor{TableDiana}.565\uncert{.007} & \cellcolor{TableDiana}\priorbest{.428}\uncert{.013} \\
\addlinespace[2pt]
 & \textsc{Ratio} & Seq. & .862\uncert{.002} & .674\uncert{.005} & .408\uncert{.008} & .224\uncert{.012} \\
 & \cellcolor{TableDiana}\bfseries \textsc{Ratio}\,+\,\ourmethod & \cellcolor{TableDiana}Vocab. & \cellcolor{TableDiana}\oursbest{.903}\uncert{.002} & \cellcolor{TableDiana}\oursbest{.778}\uncert{.004} & \cellcolor{TableDiana}\oursbest{.607}\uncert{.007} & \cellcolor{TableDiana}\oursbest{.482}\uncert{.018} \\
\bottomrule[.8pt]
\end{tabular}
}
\endgroup
\end{table}

\begin{table}[!htbp]
\centering
\caption{\textbf{\olmoe on AutoMath.} Complete results with bootstrap standard deviations.}
\label{tab:mainfull-auto_math_text}
% Generated by analysis/make_evaluation_assets.py; do not edit numbers by hand.
\begingroup
\dianatablestyle
\setlength{\tabcolsep}{2pt}
\dianafitwidth{14}{
\begin{tabular}{llcrrr>{\columncolor{TableFocus}}r}
\toprule[.8pt]
\bfseries \multirow{2}{*}{Type} & \bfseries \multirow{2}{*}{Method} & \bfseries \multirow{2}{*}{Access} & \bfseries \multirow{2}{*}{AUC} & \multicolumn{3}{c}{\bfseries TPR at FPR} \\
\cmidrule(lr){5-7}
 &  &  &  & 10\% & 1\% & \bfseries 0.1\% \\
\midrule
\multirow{1}{42pt}{\raggedright Text-only} & Bag-of-Words & Text & .498\uncert{.003} & .102\uncert{.003} & .010\uncert{.001} & .001\uncert{.000} \\
\midrule
\multirow{9}{42pt}{\raggedright Reference-free} & Loss & Seq. & .609\uncert{.003} & .174\uncert{.004} & .023\uncert{.002} & .003\uncert{.001} \\
 & ZLIB & Seq. & .589\uncert{.003} & .144\uncert{.004} & .017\uncert{.001} & .002\uncert{.000} \\
 & Lowercase & Seq. & .609\uncert{.003} & .179\uncert{.004} & .028\uncert{.002} & .002\uncert{.001} \\
 & Min-K\% & Token & .647\uncert{.003} & .208\uncert{.005} & .031\uncert{.003} & .004\uncert{.001} \\
 & Min-K\%++ & Vocab. & .747\uncert{.002} & .374\uncert{.006} & .072\uncert{.004} & .013\uncert{.002} \\
 & \textsc{ReCall} & Seq. & .648\uncert{.003} & .214\uncert{.004} & .032\uncert{.002} & .005\uncert{.001} \\
 & Neighborhood & Seq. & .565\uncert{.003} & .146\uncert{.004} & .017\uncert{.002} & .002\uncert{.001} \\
 & Con-ReCall & Seq.+M & .496\uncert{.003} & .116\uncert{.003} & .017\uncert{.001} & .002\uncert{.001} \\
 & DC-PDD & Token & .647\uncert{.003} & .216\uncert{.004} & .030\uncert{.002} & .000\uncert{.002} \\
\midrule
\multirow{2}{42pt}{\raggedright White-box} & MoPe & Weights & .759\uncert{.002} & .460\uncert{.005} & .158\uncert{.006} & .029\uncert{.007} \\
 & GradNorm & Grad. & .633\uncert{.003} & .234\uncert{.005} & .032\uncert{.002} & .005\uncert{.001} \\
\midrule
\multirow{8}{42pt}{\raggedright Reference-based} & \textsc{Diff} & Seq. & .757\uncert{.002} & .452\uncert{.005} & .159\uncert{.008} & .006\uncert{.004} \\
 & \cellcolor{TableDiana}\bfseries \textsc{Diff}\,+\,\ourmethod & \cellcolor{TableDiana}Vocab. & \cellcolor{TableDiana}.886\uncert{.002} & \cellcolor{TableDiana}.722\uncert{.004} & \cellcolor{TableDiana}.462\uncert{.008} & \cellcolor{TableDiana}.254\uncert{.020} \\
\addlinespace[2pt]
 & EZ-MIA & Top-1 & .873\uncert{.002} & .706\uncert{.004} & .467\uncert{.007} & .285\uncert{.020} \\
 & \cellcolor{TableDiana}\bfseries EZ-MIA\,+\,\ourmethod & \cellcolor{TableDiana}Vocab. & \cellcolor{TableDiana}.880\uncert{.002} & \cellcolor{TableDiana}.722\uncert{.004} & \cellcolor{TableDiana}\priorbest{.493}\uncert{.006} & \cellcolor{TableDiana}\priorbest{.308}\uncert{.018} \\
\addlinespace[2pt]
 & \wbc & Token & .840\uncert{.002} & .618\uncert{.004} & .343\uncert{.006} & .170\uncert{.013} \\
 & \cellcolor{TableDiana}\bfseries \wbc\,+\,\ourmethod & \cellcolor{TableDiana}Vocab. & \cellcolor{TableDiana}\priorbest{.891}\uncert{.002} & \cellcolor{TableDiana}\priorbest{.739}\uncert{.004} & \cellcolor{TableDiana}.483\uncert{.007} & \cellcolor{TableDiana}.288\uncert{.015} \\
\addlinespace[2pt]
 & \textsc{Ratio} & Seq. & .842\uncert{.002} & .606\uncert{.005} & .211\uncert{.008} & .025\uncert{.008} \\
 & \cellcolor{TableDiana}\bfseries \textsc{Ratio}\,+\,\ourmethod & \cellcolor{TableDiana}Vocab. & \cellcolor{TableDiana}\oursbest{.900}\uncert{.002} & \cellcolor{TableDiana}\oursbest{.764}\uncert{.004} & \cellcolor{TableDiana}\oursbest{.551}\uncert{.008} & \cellcolor{TableDiana}\oursbest{.354}\uncert{.017} \\
\bottomrule[.8pt]
\end{tabular}
}
\endgroup
\end{table}

\begin{table}[!htbp]
\centering
\caption{\textbf{\olmoe on Web v2.} Complete results with bootstrap standard deviations.}
\label{tab:mainfull-web_samples_v2}
% Generated by analysis/make_evaluation_assets.py; do not edit numbers by hand.
\begingroup
\dianatablestyle
\setlength{\tabcolsep}{2pt}
\dianafitwidth{14}{
\begin{tabular}{llcrrr>{\columncolor{TableFocus}}r}
\toprule[.8pt]
\bfseries \multirow{2}{*}{Type} & \bfseries \multirow{2}{*}{Method} & \bfseries \multirow{2}{*}{Access} & \bfseries \multirow{2}{*}{AUC} & \multicolumn{3}{c}{\bfseries TPR at FPR} \\
\cmidrule(lr){5-7}
 &  &  &  & 10\% & 1\% & \bfseries 0.1\% \\
\midrule
\multirow{1}{42pt}{\raggedright Text-only} & Bag-of-Words & Text & .499\uncert{.003} & .100\uncert{.003} & .009\uncert{.001} & .001\uncert{.000} \\
\midrule
\multirow{9}{42pt}{\raggedright Reference-free} & Loss & Seq. & .643\uncert{.003} & .233\uncert{.005} & .045\uncert{.003} & .006\uncert{.002} \\
 & ZLIB & Seq. & .594\uncert{.003} & .165\uncert{.004} & .023\uncert{.002} & .003\uncert{.001} \\
 & Lowercase & Seq. & .654\uncert{.003} & .248\uncert{.004} & .050\uncert{.003} & .007\uncert{.002} \\
 & Min-K\% & Token & .663\uncert{.003} & .258\uncert{.005} & .054\uncert{.003} & .010\uncert{.002} \\
 & Min-K\%++ & Vocab. & .776\uncert{.002} & .468\uncert{.005} & .163\uncert{.007} & .047\uncert{.008} \\
 & \textsc{ReCall} & Seq. & .626\uncert{.003} & .206\uncert{.004} & .041\uncert{.002} & .007\uncert{.001} \\
 & Neighborhood & Seq. & .576\uncert{.003} & .156\uncert{.004} & .016\uncert{.002} & .001\uncert{.000} \\
 & Con-ReCall & Seq.+M & .493\uncert{.003} & .122\uncert{.004} & .017\uncert{.002} & .001\uncert{.000} \\
 & DC-PDD & Token & .639\uncert{.003} & .219\uncert{.005} & .033\uncert{.003} & .001\uncert{.001} \\
\midrule
\multirow{2}{42pt}{\raggedright White-box} & MoPe & Weights & .800\uncert{.002} & .501\uncert{.006} & .166\uncert{.007} & .035\uncert{.007} \\
 & GradNorm & Grad. & .626\uncert{.003} & .267\uncert{.004} & .065\uncert{.003} & .013\uncert{.002} \\
\midrule
\multirow{8}{42pt}{\raggedright Reference-based} & \textsc{Diff} & Seq. & .814\uncert{.002} & .570\uncert{.005} & .302\uncert{.008} & .143\uncert{.014} \\
 & \cellcolor{TableDiana}\bfseries \textsc{Diff}\,+\,\ourmethod & \cellcolor{TableDiana}Vocab. & \cellcolor{TableDiana}.909\uncert{.001} & \cellcolor{TableDiana}.788\uncert{.003} & \cellcolor{TableDiana}.620\uncert{.007} & \cellcolor{TableDiana}\priorbest{.472}\uncert{.013} \\
\addlinespace[2pt]
 & EZ-MIA & Top-1 & .891\uncert{.002} & .752\uncert{.004} & .553\uncert{.007} & .385\uncert{.012} \\
 & \cellcolor{TableDiana}\bfseries EZ-MIA\,+\,\ourmethod & \cellcolor{TableDiana}Vocab. & \cellcolor{TableDiana}.905\uncert{.002} & \cellcolor{TableDiana}.781\uncert{.003} & \cellcolor{TableDiana}.616\uncert{.005} & \cellcolor{TableDiana}.448\uncert{.013} \\
\addlinespace[2pt]
 & \wbc & Token & .886\uncert{.002} & .731\uncert{.004} & .512\uncert{.007} & .342\uncert{.013} \\
 & \cellcolor{TableDiana}\bfseries \wbc\,+\,\ourmethod & \cellcolor{TableDiana}Vocab. & \cellcolor{TableDiana}\priorbest{.909}\uncert{.001} & \cellcolor{TableDiana}\priorbest{.791}\uncert{.003} & \cellcolor{TableDiana}\priorbest{.622}\uncert{.005} & \cellcolor{TableDiana}.467\uncert{.009} \\
\addlinespace[2pt]
 & \textsc{Ratio} & Seq. & .867\uncert{.002} & .673\uncert{.004} & .380\uncert{.009} & .193\uncert{.015} \\
 & \cellcolor{TableDiana}\bfseries \textsc{Ratio}\,+\,\ourmethod & \cellcolor{TableDiana}Vocab. & \cellcolor{TableDiana}\oursbest{.916}\uncert{.001} & \cellcolor{TableDiana}\oursbest{.808}\uncert{.003} & \cellcolor{TableDiana}\oursbest{.661}\uncert{.006} & \cellcolor{TableDiana}\oursbest{.528}\uncert{.013} \\
\bottomrule[.8pt]
\end{tabular}
}
\endgroup
\end{table}

\begin{table}[!htbp]
\centering
\caption{\textbf{\olmoe on WikiHow.} Complete results with bootstrap standard deviations.}
\label{tab:mainfull-wikihow}
% Generated by analysis/make_evaluation_assets.py; do not edit numbers by hand.
\begingroup
\dianatablestyle
\setlength{\tabcolsep}{2pt}
\dianafitwidth{14}{
\begin{tabular}{llcrrr>{\columncolor{TableFocus}}r}
\toprule[.8pt]
\bfseries \multirow{2}{*}{Type} & \bfseries \multirow{2}{*}{Method} & \bfseries \multirow{2}{*}{Access} & \bfseries \multirow{2}{*}{AUC} & \multicolumn{3}{c}{\bfseries TPR at FPR} \\
\cmidrule(lr){5-7}
 &  &  &  & 10\% & 1\% & \bfseries 0.1\% \\
\midrule
\multirow{1}{42pt}{\raggedright Text-only} & Bag-of-Words & Text & .503\uncert{.003} & .102\uncert{.003} & .010\uncert{.001} & .001\uncert{.000} \\
\midrule
\multirow{9}{42pt}{\raggedright Reference-free} & Loss & Seq. & .689\uncert{.003} & .279\uncert{.006} & .058\uncert{.003} & .012\uncert{.003} \\
 & ZLIB & Seq. & .628\uncert{.003} & .201\uncert{.005} & .026\uncert{.002} & .002\uncert{.000} \\
 & Lowercase & Seq. & .698\uncert{.003} & .299\uncert{.005} & .052\uncert{.004} & .001\uncert{.001} \\
 & Min-K\% & Token & .723\uncert{.003} & .339\uncert{.006} & .077\uncert{.004} & .021\uncert{.002} \\
 & Min-K\%++ & Vocab. & .798\uncert{.002} & .501\uncert{.006} & .185\uncert{.007} & .053\uncert{.006} \\
 & \textsc{ReCall} & Seq. & .669\uncert{.003} & .249\uncert{.005} & .035\uncert{.003} & .006\uncert{.001} \\
 & Neighborhood & Seq. & .559\uncert{.003} & .129\uncert{.003} & .014\uncert{.001} & .001\uncert{.000} \\
 & Con-ReCall & Seq.+M & .474\uncert{.003} & .105\uncert{.003} & .015\uncert{.001} & .002\uncert{.001} \\
 & DC-PDD & Token & .660\uncert{.003} & .220\uncert{.005} & .001\uncert{.000} & .001\uncert{.000} \\
\midrule
\multirow{2}{42pt}{\raggedright White-box} & MoPe & Weights & .804\uncert{.002} & .518\uncert{.006} & .186\uncert{.007} & .036\uncert{.009} \\
 & GradNorm & Grad. & .736\uncert{.003} & .414\uncert{.006} & .106\uncert{.005} & .021\uncert{.004} \\
\midrule
\multirow{8}{42pt}{\raggedright Reference-based} & \textsc{Diff} & Seq. & .808\uncert{.002} & .519\uncert{.007} & .175\uncert{.007} & .055\uncert{.006} \\
 & \cellcolor{TableDiana}\bfseries \textsc{Diff}\,+\,\ourmethod & \cellcolor{TableDiana}Vocab. & \cellcolor{TableDiana}\priorbest{.904}\uncert{.001} & \cellcolor{TableDiana}\priorbest{.775}\uncert{.003} & \cellcolor{TableDiana}\priorbest{.576}\uncert{.007} & \cellcolor{TableDiana}\priorbest{.406}\uncert{.017} \\
\addlinespace[2pt]
 & EZ-MIA & Top-1 & .891\uncert{.002} & .744\uncert{.004} & .494\uncert{.008} & .284\uncert{.026} \\
 & \cellcolor{TableDiana}\bfseries EZ-MIA\,+\,\ourmethod & \cellcolor{TableDiana}Vocab. & \cellcolor{TableDiana}.897\uncert{.002} & \cellcolor{TableDiana}.761\uncert{.003} & \cellcolor{TableDiana}.563\uncert{.007} & \cellcolor{TableDiana}.395\uncert{.013} \\
\addlinespace[2pt]
 & \wbc & Token & .876\uncert{.002} & .696\uncert{.005} & .406\uncert{.007} & .204\uncert{.013} \\
 & \cellcolor{TableDiana}\bfseries \wbc\,+\,\ourmethod & \cellcolor{TableDiana}Vocab. & \cellcolor{TableDiana}.900\uncert{.002} & \cellcolor{TableDiana}.772\uncert{.004} & \cellcolor{TableDiana}.555\uncert{.008} & \cellcolor{TableDiana}.354\uncert{.022} \\
\addlinespace[2pt]
 & \textsc{Ratio} & Seq. & .830\uncert{.002} & .559\uncert{.005} & .171\uncert{.008} & .049\uncert{.008} \\
 & \cellcolor{TableDiana}\bfseries \textsc{Ratio}\,+\,\ourmethod & \cellcolor{TableDiana}Vocab. & \cellcolor{TableDiana}\oursbest{.911}\uncert{.001} & \cellcolor{TableDiana}\oursbest{.793}\uncert{.003} & \cellcolor{TableDiana}\oursbest{.618}\uncert{.006} & \cellcolor{TableDiana}\oursbest{.473}\uncert{.013} \\
\bottomrule[.8pt]
\end{tabular}
}
\endgroup
\end{table}

\mypara{Prefix length and $\tau$} The prefix study in \Cref{fig:sensitivity}a scores the first $n\in\{16,32,64,128,256\}$ predicted positions of the same target sequences, with full scoring using all $511$ positions in a $512$-token record. All six saved evaluations retain their complete target-sequence counts at every displayed prefix length. The sweep in \Cref{app:floor} varies $\tau$ from $0$ to $16$. The prefix study fixes $\tau=1$ at every length and retains the complete target-sequence cohort.

\FloatBarrier
\section{Additional Targets, Scale, References, and Defenses}
\label{app:transfer}

\mypara{Cross-target operating points} The following table expands \Cref{tab:crossmodel} with \wbc, all four metrics, and sequence-bootstrap standard deviations. Each target uses its own pre-trained base reference; the Stanford model comparisons and three additional \olmoe corpora use the training protocols in \Cref{app:compute}.

With $10$k--$20$k non-members, $1\%$ FPR permits $100$--$200$ false positives, versus $10$--$20$ at $0.1\%$. At $0.1\%$ FPR, \textsc{Ratio}$+$\ourmethod has lower TPR than \wbc on Qwen2.5-1.5B, CC-News and Wikipedia\rev{, and higher TPR than \textsc{Ratio} on every target and corpus}.

\begin{table}[!htbp]
\centering
\caption{\textbf{Cross-target performance at all operating points.} Estimate $\pm$ sequence-bootstrap standard deviation. $+$\ourmethod uses \textsc{Ratio} aggregation.}
\label{tab:transfer-auc}
\label{tab:transfer-tpr10}
\label{tab:transfer-tpr1}
\label{tab:transfer-tpr01}
% Generated by analysis/make_evaluation_assets.py; do not edit numbers by hand.
\begingroup
\dianatablestyle
\setlength{\tabcolsep}{2pt}
\dianafitwidth{14}{
\begin{tabular}{lrr>{\columncolor{TableDiana}}rrr>{\columncolor{TableDiana}}r}
\toprule[.8pt]
 & \multicolumn{3}{c}{\bfseries AUC} & \multicolumn{3}{c}{\bfseries TPR at $10\%$ FPR} \\
\cmidrule(lr){2-4}\cmidrule(l){5-7}
\bfseries Target / corpus & \textsc{Ratio} & \wbc & $+$\ourmethod & \textsc{Ratio} & \wbc & $+$\ourmethod \\
\midrule
\multicolumn{7}{l}{\textit{Stanford: target model}} \\
\olmoe-1B-7B & .876\uncert{.002} & \priorbest{.894}\uncert{.002} & \oursbest{.925}\uncert{.001} & .690\uncert{.005} & \priorbest{.746}\uncert{.004} & \oursbest{.824}\uncert{.003} \\
Llama-3.1-8B & .939\uncert{.001} & \priorbest{.947}\uncert{.001} & \oursbest{.960}\uncert{.001} & .854\uncert{.003} & \priorbest{.877}\uncert{.003} & \oursbest{.912}\uncert{.002} \\
\pythia-2.8B & .765\uncert{.002} & \priorbest{.825}\uncert{.002} & \oursbest{.864}\uncert{.002} & .409\uncert{.006} & \priorbest{.576}\uncert{.005} & \oursbest{.679}\uncert{.004} \\
\pythia-1.4B & .740\uncert{.002} & \priorbest{.811}\uncert{.002} & \oursbest{.850}\uncert{.002} & .353\uncert{.005} & \priorbest{.535}\uncert{.005} & \oursbest{.641}\uncert{.005} \\
OPT-1.3B & .708\uncert{.003} & \priorbest{.800}\uncert{.002} & \oursbest{.837}\uncert{.002} & .296\uncert{.006} & \priorbest{.506}\uncert{.005} & \oursbest{.611}\uncert{.005} \\
Qwen2.5-1.5B & .709\uncert{.003} & \oursbest{.788}\uncert{.002} & \priorbest{.780}\uncert{.002} & .295\uncert{.006} & \oursbest{.441}\uncert{.006} & \priorbest{.429}\uncert{.006} \\
Mamba-1.4B & .735\uncert{.002} & \priorbest{.821}\uncert{.002} & \oursbest{.859}\uncert{.002} & .313\uncert{.005} & \priorbest{.514}\uncert{.006} & \oursbest{.637}\uncert{.006} \\
\midrule
\multicolumn{7}{l}{\textit{\olmoe: non-generated corpus}} \\
XSum & .917\uncert{.002} & \priorbest{.966}\uncert{.001} & \oursbest{.967}\uncert{.001} & .832\uncert{.005} & \priorbest{.927}\uncert{.003} & \oursbest{.927}\uncert{.003} \\
% Revised 2026-11-13 (rebuttal): CC-News non-members sharing >50% of their 8-word sequences with members removed (dedup_eval.json). Previous row: .875 .934 .928 | .616 .899 .890
\rev{CC-News} & \rev{.920\uncert{.002}} & \rev{\oursbest{.975}\uncert{.001}} & \rev{\priorbest{.972}\uncert{.001}} & \rev{.793\uncert{.008}} & \rev{\oursbest{.949}\uncert{.002}} & \rev{\priorbest{.946}\uncert{.002}} \\
Wikipedia & .926\uncert{.002} & \oursbest{.974}\uncert{.001} & \priorbest{.972}\uncert{.001} & .824\uncert{.006} & \oursbest{.943}\uncert{.002} & \priorbest{.938}\uncert{.002} \\
\midrule
 & \multicolumn{3}{c}{\bfseries TPR at $1\%$ FPR} & \multicolumn{3}{c}{\bfseries TPR at $0.1\%$ FPR} \\
\cmidrule(lr){2-4}\cmidrule(l){5-7}
\bfseries Target / corpus & \textsc{Ratio} & \wbc & $+$\ourmethod & \cellcolor{TableFocus}\textsc{Ratio} & \cellcolor{TableFocus}\wbc & $+$\ourmethod \\
\midrule
\multicolumn{7}{l}{\textit{Stanford: target model}} \\
\olmoe-1B-7B & .380\uncert{.009} & \priorbest{.514}\uncert{.007} & \oursbest{.678}\uncert{.005} & \cellcolor{TableFocus}.146\uncert{.018} & \cellcolor{TableFocus}\priorbest{.341}\uncert{.020} & \oursbest{.542}\uncert{.010} \\
Llama-3.1-8B & .696\uncert{.007} & \priorbest{.765}\uncert{.005} & \oursbest{.851}\uncert{.003} & \cellcolor{TableFocus}.512\uncert{.013} & \cellcolor{TableFocus}\priorbest{.661}\uncert{.016} & \oursbest{.799}\uncert{.006} \\
\pythia-2.8B & .099\uncert{.006} & \priorbest{.243}\uncert{.009} & \oursbest{.406}\uncert{.008} & \cellcolor{TableFocus}.018\uncert{.004} & \cellcolor{TableFocus}\priorbest{.097}\uncert{.013} & \oursbest{.233}\uncert{.019} \\
\pythia-1.4B & .074\uncert{.004} & \priorbest{.205}\uncert{.006} & \oursbest{.357}\uncert{.007} & \cellcolor{TableFocus}.010\uncert{.002} & \cellcolor{TableFocus}\priorbest{.059}\uncert{.011} & \oursbest{.187}\uncert{.012} \\
OPT-1.3B & .058\uncert{.004} & \priorbest{.184}\uncert{.007} & \oursbest{.302}\uncert{.008} & \cellcolor{TableFocus}.007\uncert{.002} & \cellcolor{TableFocus}\priorbest{.053}\uncert{.007} & \oursbest{.136}\uncert{.012} \\
Qwen2.5-1.5B & .045\uncert{.003} & \oursbest{.120}\uncert{.005} & \priorbest{.096}\uncert{.005} & \cellcolor{TableFocus}.007\uncert{.001} & \cellcolor{TableFocus}\oursbest{.034}\uncert{.005} & \priorbest{.014}\uncert{.003} \\
Mamba-1.4B & .055\uncert{.004} & \priorbest{.161}\uncert{.007} & \oursbest{.276}\uncert{.008} & \cellcolor{TableFocus}.007\uncert{.002} & \cellcolor{TableFocus}\priorbest{.027}\uncert{.007} & \oursbest{.089}\uncert{.015} \\
\midrule
\multicolumn{7}{l}{\textit{\olmoe: non-generated corpus}} \\
XSum & .021\uncert{.002} & \priorbest{.773}\uncert{.012} & \oursbest{.835}\uncert{.006} & \cellcolor{TableFocus}.008\uncert{.002} & \cellcolor{TableFocus}\priorbest{.597}\uncert{.016} & \oursbest{.691}\uncert{.031} \\
% Previous row: .017 .029 .039 | .004 .002 .001
\rev{CC-News} & \rev{.052\uncert{.006}} & \rev{\oursbest{.834}\uncert{.009}} & \rev{\priorbest{.788}\uncert{.014}} & \cellcolor{TableFocus}\rev{.013\uncert{.002}} & \cellcolor{TableFocus}\rev{\oursbest{.614}\uncert{.047}} & \rev{\priorbest{.519}\uncert{.087}} \\
Wikipedia & .251\uncert{.025} & \oursbest{.893}\uncert{.004} & \priorbest{.879}\uncert{.004} & \cellcolor{TableFocus}.019\uncert{.008} & \cellcolor{TableFocus}\oursbest{.836}\uncert{.007} & \priorbest{.781}\uncert{.033} \\
\bottomrule[.8pt]
\end{tabular}
}
\endgroup
\end{table}

\mypara{Weaker fine-tuning} In an earlier training configuration, smaller dense models were evaluated after one epoch at $5\times10^{-6}$. \pythia-1.4B gives AUC $0.516$, $0.519$, and $0.522$ for \textsc{Ratio}, \wbc, and \textsc{Ratio}$+$\ourmethod. These attacks have little discriminatory power in this setting. Chance-level attack performance alone does not establish the absence of memorization.

\mypara{Training duration} \Cref{tab:laddermetrics} reports the first five epochs of the \olmoe--Stanford checkpoint ladder at learning rate $2\times10^{-6}$, with three training seeds and $1{,}500$ members plus $1{,}500$ non-members per seed. At epoch one, \textsc{Ratio}$+$\ourmethod catches $30.6\%$ of members at $0.1\%$ FPR, compared with $10.8\%$ for \wbc. By epoch four, all three attacks exceed $99.4\%$ TPR. This ladder uses the same fixed $\tau=1$ as the primary comparisons. \Cref{app:ladder} examines the centered gains in a twenty-epoch extension.

\begin{table}[!htbp]
\centering
\caption{\textbf{Training-duration sweep, epochs 1--5.} \olmoe on Stanford; mean $\pm$ sample standard deviation across three training seeds. $+$\ourmethod uses \textsc{Ratio} aggregation and $\tau=1$.}
\label{tab:laddermetrics}
% Generated by analysis/make_evaluation_assets.py; do not edit numbers by hand.
\begingroup
\dianatablestyle
\setlength{\tabcolsep}{2pt}
\dianafitwidth{14}{
\begin{tabular}{lrr>{\columncolor{TableDiana}}rrr>{\columncolor{TableDiana}}r}
\toprule[.8pt]
 & \multicolumn{3}{c}{\bfseries AUC} & \multicolumn{3}{c}{\bfseries TPR at $0.1\%$ FPR} \\
\cmidrule(lr){2-4}\cmidrule(l){5-7}
\bfseries Epoch & \textsc{Ratio} & \wbc & $+$\ourmethod & \textsc{Ratio} & \wbc & $+$\ourmethod \\
\midrule
1 & .862\uncert{.001} & \priorbest{.895}\uncert{.001} & \oursbest{.944}\uncert{.001} & .027\uncert{.001} & \priorbest{.108}\uncert{.021} & \oursbest{.306}\uncert{.011} \\
2 & .985\uncert{.000} & \priorbest{.993}\uncert{.000} & \oursbest{.998}\uncert{.000} & .327\uncert{.005} & \priorbest{.583}\uncert{.031} & \oursbest{.901}\uncert{.003} \\
3 & .999\uncert{.000} & \priorbest{1.000}\uncert{.000} & \oursbest{1.000}\uncert{.000} & \priorbest{.898}\uncert{.003} & .875\uncert{.021} & \oursbest{.996}\uncert{.000} \\
4 & \priorbest{1.000}\uncert{.000} & \priorbest{1.000}\uncert{.000} & \oursbest{1.000}\uncert{.000} & .995\uncert{.000} & \priorbest{.997}\uncert{.001} & \oursbest{1.000}\uncert{.000} \\
5 & \priorbest{1.000}\uncert{.000} & \priorbest{1.000}\uncert{.000} & \oursbest{1.000}\uncert{.000} & \priorbest{1.000}\uncert{.000} & \priorbest{1.000}\uncert{.000} & \oursbest{1.000}\uncert{.000} \\
\bottomrule[.8pt]
\end{tabular}
}
\endgroup

\end{table}

\mypara{Target and reference sizes} \Cref{tab:scale} compares \pythia targets from $160$M to $6.9$B on Stanford, each using its own pre-trained base and its training recipe in \Cref{app:compute}. \Cref{tab:misaligned} fixes the $2.8$B target model and target sequences and varies only the reference. All references share the \pythia tokenizer; the moments are recomputed for each pair, with $\tau=1$.

Across target sizes, \ourmethod improves AUC over \textsc{Ratio} for every nonsaturated target; all three attacks round to $1.000$ at $6.9$B. At $1\%$ FPR, calibration raises TPR from $0.092$ to $0.411$ on \pythia-410M and from $0.074$ to $0.357$ on \pythia-1.4B. With the $2.8$B target fixed, \ourmethod has the highest AUC at every tested reference size. Its AUC is $0.715$ with a $160$M reference and $0.864$ with the target's true base.

\begin{table}[!htbp]
\centering
\caption{\textbf{Target-size sweep.} \pythia on Stanford; $+$\ourmethod denotes \textsc{Ratio}$+$\ourmethod. Target size varies, and every target uses its own pre-trained base.}
\label{tab:scale}
% Generated by analysis/make_evaluation_assets.py; do not edit numbers by hand.
\begingroup
\dianatablestyle
\setlength{\tabcolsep}{4pt}
\dianafitwidth{14}{
\begin{tabular}{lrr>{\columncolor{TableDiana}}rrr>{\columncolor{TableDiana}}r}
\toprule[.8pt]
 & \multicolumn{3}{c}{\bfseries AUC} & \multicolumn{3}{c}{\bfseries TPR at $1\%$ FPR} \\
\cmidrule(lr){2-4}\cmidrule(l){5-7}
\bfseries Target size & \textsc{Ratio} & \wbc & $+$\ourmethod & \textsc{Ratio} & \wbc & $+$\ourmethod \\
\midrule
160M & .504 & \oursbest{.506} & \priorbest{.504} & \priorbest{.009} & .009 & \oursbest{.011} \\
410M & .775 & \priorbest{.844} & \oursbest{.877} & .092 & \priorbest{.260} & \oursbest{.411} \\
1B & .577 & \priorbest{.613} & \oursbest{.629} & .017 & \priorbest{.025} & \oursbest{.030} \\
1.4B & .740 & \priorbest{.811} & \oursbest{.850} & .074 & \priorbest{.205} & \oursbest{.357} \\
2.8B & .765 & \priorbest{.825} & \oursbest{.864} & .099 & \priorbest{.243} & \oursbest{.406} \\
6.9B & \priorbest{1.000} & \priorbest{1.000} & \oursbest{1.000} & \priorbest{1.000} & \priorbest{1.000} & \oursbest{1.000} \\
\bottomrule[.8pt]
\end{tabular}
}
\endgroup

\end{table}

\begin{table}[!htbp]
\centering
\caption{\textbf{Reference-size sweep.} Fixed \pythia-2.8B Stanford target; the row label is reference size. $+$\ourmethod denotes \textsc{Ratio}$+$\ourmethod.}
\label{tab:misaligned}
% Generated by analysis/make_evaluation_assets.py; do not edit numbers by hand.
\begingroup
\dianatablestyle
\setlength{\tabcolsep}{4pt}
\dianafitwidth{14}{
\begin{tabular}{lrr>{\columncolor{TableDiana}}rrr>{\columncolor{TableDiana}}r}
\toprule[.8pt]
 & \multicolumn{3}{c}{\bfseries AUC} & \multicolumn{3}{c}{\bfseries TPR at $1\%$ FPR} \\
\cmidrule(lr){2-4}\cmidrule(l){5-7}
\bfseries Reference size & \textsc{Ratio} & \wbc & $+$\ourmethod & \textsc{Ratio} & \wbc & $+$\ourmethod \\
\midrule
160M & \priorbest{.695} & .687 & \oursbest{.715} & \priorbest{.060} & .058 & \oursbest{.067} \\
410M & .749 & \priorbest{.761} & \oursbest{.795} & .086 & \priorbest{.127} & \oursbest{.173} \\
1B & .761 & \priorbest{.781} & \oursbest{.816} & .098 & \priorbest{.161} & \oursbest{.241} \\
1.4B & .762 & \priorbest{.791} & \oursbest{.822} & .098 & \priorbest{.167} & \oursbest{.254} \\
2.8B \textit{(true base)} & .765 & \priorbest{.825} & \oursbest{.864} & .099 & \priorbest{.243} & \oursbest{.406} \\
6.9B & .747 & \priorbest{.770} & \oursbest{.796} & .083 & \priorbest{.132} & \oursbest{.193} \\
\bottomrule[.8pt]
\end{tabular}
}
\endgroup

\end{table}

\mypara{LoRA} The LoRA comparison uses \pythia-2.8B on Stanford for two epochs, with ranks $16$ and $64$ at learning rate $10^{-4}$, evaluated on $20{,}000$ target sequences per class. The full fine-tuning comparator reuses the one-epoch target from the transfer and size comparisons, trained at $5\times10^{-6}$. The LoRA runs use batch size $16$, weight decay $0.1$, and $500$ warmup steps; LoRA applies to the query--key--value projections with scale parameter $2r$ and dropout $0.05$. The comparison evaluates these training recipes jointly, with different learning rates, durations, and update parameterizations. \ourmethod leads AUC and TPR at $1\%$ FPR for all three recipes: its AUC is $0.864$ for full fine-tuning, $0.732$ for rank $64$, and $0.607$ for rank $16$ (\Cref{tab:defensefull}).

\mypara{DP-SGD} The DP-SGD comparison uses \pythia-410M on Khan Academy for three epochs at learning rate $5\times10^{-5}$, with expected batch size $16$, clipping norm $1$, and $\delta=10^{-5}$, evaluated on $10{,}000$ target sequences per class. Opacus uses Poisson sampling and an RDP accountant. The stored final privacy budgets are $99{,}999.996$, $7.9959$, and $3.9955$, with Gaussian noise multipliers $0.0666$, $0.4553$, and $0.5603$, respectively. The high-budget row therefore includes nonzero noise. The no-DP row uses ordinary AdamW with the same learning rate, batch size, model, corpus, and epoch count. Without DP, \ourmethod reaches $1.000$ AUC. At $\varepsilon\approx8$ and $4$, all three attacks have AUC within $0.005$ of $0.5$; even the high-budget, low-noise run reduces their AUC to $0.527$--$0.536$. \Cref{tab:defensefull} supplies all four metrics and their recorded uncertainty.

\begin{table}[!htbp]
\centering
\caption{\textbf{Complete defense results.} Estimate $\pm$ recorded sequence-bootstrap standard deviation. $+$\ourmethod denotes \textsc{Ratio}$+$\ourmethod, with $\tau=1$. LoRA rows use \pythia-2.8B on Stanford; DP rows use \pythia-410M on Khan.}
\label{tab:defensefull}
\label{tab:defense}
% Generated by analysis/make_evaluation_assets.py; do not edit numbers by hand.
\begingroup
\dianatablestyle
\setlength{\tabcolsep}{2pt}
\dianafitwidth{14}{
\begin{tabular}{lrr>{\columncolor{TableDiana}}rrr>{\columncolor{TableDiana}}r}
\toprule[.8pt]
 & \multicolumn{3}{c}{\bfseries AUC} & \multicolumn{3}{c}{\bfseries TPR at $10\%$ FPR} \\
\cmidrule(lr){2-4}\cmidrule(l){5-7}
\bfseries Training recipe & \textsc{Ratio} & \wbc & $+$\ourmethod & \textsc{Ratio} & \wbc & $+$\ourmethod \\
\midrule
Full fine-tuning & .765\uncert{.002} & \priorbest{.825}\uncert{.002} & \oursbest{.864}\uncert{.002} & .409\uncert{.006} & \priorbest{.576}\uncert{.005} & \oursbest{.679}\uncert{.004} \\
LoRA, $r=64$ & .644\uncert{.003} & \priorbest{.685}\uncert{.003} & \oursbest{.732}\uncert{.003} & .211\uncert{.005} & \priorbest{.282}\uncert{.005} & \oursbest{.349}\uncert{.005} \\
LoRA, $r=16$ & .569\uncert{.003} & \priorbest{.581}\uncert{.003} & \oursbest{.607}\uncert{.003} & .145\uncert{.004} & \priorbest{.163}\uncert{.004} & \oursbest{.186}\uncert{.005} \\
\addlinespace[3pt]
No DP & \priorbest{.999}\uncert{.000} & .999\uncert{.000} & \oursbest{1.000}\uncert{.000} & \priorbest{1.000}\uncert{.000} & .997\uncert{.001} & \oursbest{1.000}\uncert{.000} \\
$\varepsilon\approx10^5$ & .527\uncert{.004} & \oursbest{.536}\uncert{.004} & \priorbest{.534}\uncert{.004} & .116\uncert{.005} & \oursbest{.128}\uncert{.005} & \priorbest{.127}\uncert{.004} \\
$\varepsilon\approx8$ & \priorbest{.505}\uncert{.004} & \oursbest{.505}\uncert{.004} & .503\uncert{.004} & .100\uncert{.004} & \oursbest{.106}\uncert{.005} & \priorbest{.104}\uncert{.005} \\
$\varepsilon\approx4$ & \priorbest{.503}\uncert{.004} & \oursbest{.504}\uncert{.004} & .502\uncert{.004} & .102\uncert{.004} & \oursbest{.105}\uncert{.004} & \priorbest{.104}\uncert{.004} \\
\midrule
 & \multicolumn{3}{c}{\bfseries TPR at $1\%$ FPR} & \multicolumn{3}{c}{\bfseries TPR at $0.1\%$ FPR} \\
\cmidrule(lr){2-4}\cmidrule(l){5-7}
\bfseries Training recipe & \textsc{Ratio} & \wbc & $+$\ourmethod & \cellcolor{TableFocus}\textsc{Ratio} & \cellcolor{TableFocus}\wbc & $+$\ourmethod \\
\midrule
Full fine-tuning & .099\uncert{.006} & \priorbest{.243}\uncert{.009} & \oursbest{.406}\uncert{.008} & \cellcolor{TableFocus}.018\uncert{.004} & \cellcolor{TableFocus}\priorbest{.097}\uncert{.013} & \oursbest{.233}\uncert{.019} \\
LoRA, $r=64$ & .034\uncert{.003} & \priorbest{.057}\uncert{.003} & \oursbest{.077}\uncert{.004} & \cellcolor{TableFocus}.005\uncert{.001} & \cellcolor{TableFocus}\priorbest{.010}\uncert{.002} & \oursbest{.018}\uncert{.002} \\
LoRA, $r=16$ & .018\uncert{.002} & \priorbest{.022}\uncert{.002} & \oursbest{.026}\uncert{.002} & \cellcolor{TableFocus}.002\uncert{.001} & \cellcolor{TableFocus}\priorbest{.004}\uncert{.001} & \oursbest{.004}\uncert{.001} \\
\addlinespace[3pt]
No DP & \priorbest{.996}\uncert{.001} & .990\uncert{.001} & \oursbest{.999}\uncert{.000} & \cellcolor{TableFocus}.908\uncert{.060} & \cellcolor{TableFocus}\priorbest{.974}\uncert{.004} & \oursbest{.996}\uncert{.001} \\
$\varepsilon\approx10^5$ & .011\uncert{.001} & \priorbest{.015}\uncert{.002} & \oursbest{.015}\uncert{.002} & \cellcolor{TableFocus}\priorbest{.002}\uncert{.001} & \cellcolor{TableFocus}\priorbest{.002}\uncert{.001} & \oursbest{.002}\uncert{.001} \\
$\varepsilon\approx8$ & \priorbest{.011}\uncert{.002} & .010\uncert{.001} & \oursbest{.011}\uncert{.001} & \cellcolor{TableFocus}\priorbest{.001}\uncert{.001} & \cellcolor{TableFocus}\priorbest{.001}\uncert{.000} & \oursbest{.001}\uncert{.000} \\
$\varepsilon\approx4$ & \oursbest{.010}\uncert{.002} & \priorbest{.010}\uncert{.001} & .009\uncert{.001} & \cellcolor{TableFocus}\priorbest{.001}\uncert{.000} & \cellcolor{TableFocus}\priorbest{.001}\uncert{.001} & \oursbest{.001}\uncert{.000} \\
\bottomrule[.8pt]
\end{tabular}
}
\endgroup

\end{table}

\FloatBarrier
\section{Per-Corpus Component and Gain Ablations}
\label{app:ablations}

\Cref{tab:componentsfull} expands the first group of \Cref{tab:ablation}. Centering improves AUC and TPR on all six corpora, and adding the regularized variance weight improves both metrics further on every corpus. Weighting the observed gain increases AUC everywhere but increases TPR at $0.1\%$ FPR on five of six corpora. \Cref{tab:denom} expands the denominator comparison in the second group of \Cref{tab:ablation}. \rev{Dividing the centered gain by $\sigma_j$ alone, the standardization used by Min-K\%++~\citep{zhang2025}, gives a mean AUC of $0.908$ but a TPR at $0.1\%$ FPR of only $0.373$, below the $0.418$ of the unweighted centered gain.}

\begin{table}[!htbp]
\centering
\caption{\textbf{Centering and weighting by corpus.} \textsc{Ratio} aggregation; weight $1/(1+\sigma_j^2)$ when present.}
\label{tab:componentsfull}
% Generated by analysis/make_evaluation_assets.py; do not edit numbers by hand.
\begingroup
\dianatablestyle
\setlength{\tabcolsep}{5pt}
\dianafitwidth{14}{
\begin{tabular}{lrrrrrr}
\toprule[.8pt]
\bfseries Component & \bfseries Stanford & \bfseries Khan & \bfseries Stories & \bfseries AutoMath & \bfseries Web v2 & \bfseries WikiHow \\
\midrule
\multicolumn{7}{l}{\textit{AUC}} \\
Observed gain & .876 & .849 & .862 & .842 & .867 & .830 \\
Weight only & .881 & .867 & .883 & .866 & .891 & .851 \\
Center only & \priorbest{.915} & \priorbest{.902} & \priorbest{.896} & \priorbest{.887} & \priorbest{.906} & \priorbest{.897} \\
\rowcolor{TableDiana}
\bfseries \ourmethod & \oursbest{.925} & \oursbest{.911} & \oursbest{.903} & \oursbest{.900} & \oursbest{.916} & \oursbest{.911} \\
\midrule
\multicolumn{7}{l}{\textit{TPR at $0.1\%$ FPR}} \\
Observed gain & .146 & .033 & .224 & .025 & .193 & .049 \\
Weight only & .057 & .036 & .253 & .044 & .219 & .049 \\
Center only & \priorbest{.489} & \priorbest{.391} & \priorbest{.443} & \priorbest{.301} & \priorbest{.509} & \priorbest{.374} \\
\rowcolor{TableDiana}
\bfseries \ourmethod & \oursbest{.542} & \oursbest{.465} & \oursbest{.482} & \oursbest{.354} & \oursbest{.528} & \oursbest{.473} \\
\bottomrule[.8pt]
\end{tabular}
}
\endgroup

\end{table}

\begin{table}[!htbp]
\centering
\caption{\textbf{Denominator shapes by corpus.} \textsc{Ratio} aggregation on \olmoe; $\mu_j$ and $\sigma_j^2$ are the target-weighted gain mean and variance. All numerators are centered gains.}
\label{tab:denom}
% Generated by analysis/make_evaluation_assets.py; do not edit numbers by hand.
\begingroup
\dianatablestyle
\setlength{\tabcolsep}{5pt}
\dianafitwidth{14}{
\begin{tabular}{lrrrrrr}
\toprule[.8pt]
\bfseries Weight on $\scal_j$ & \bfseries Stanford & \bfseries Khan & \bfseries Stories & \bfseries AutoMath & \bfseries Web v2 & \bfseries WikiHow \\
\midrule
\multicolumn{7}{l}{\textit{AUC}} \\
$1$ (center only) & .915 & .902 & .896 & .887 & .906 & .897 \\
$1/(1+\sigma_j)$ & \priorbest{.924} & \priorbest{.910} & \priorbest{.902} & \priorbest{.897} & \priorbest{.914} & \priorbest{.908} \\
$1/\sqrt{1+\sigma_j^2}$ & .924 & .910 & .901 & .896 & .913 & .908 \\
\rowcolor{TableDiana}
\bfseries $1/(1+\sigma_j^2)$ & \oursbest{.925} & \oursbest{.911} & \oursbest{.903} & \oursbest{.900} & \oursbest{.916} & \oursbest{.911} \\
$1/\sigma_j^2$ & .847 & .810 & .827 & .798 & .850 & .832 \\
\midrule
\multicolumn{7}{l}{\textit{TPR at $1\%$ FPR}} \\
$1$ (center only) & .641 & .597 & .581 & .506 & .632 & .556 \\
$1/(1+\sigma_j)$ & .675 & .622 & \priorbest{.606} & .546 & \priorbest{.659} & .610 \\
$1/\sqrt{1+\sigma_j^2}$ & \priorbest{.675} & \priorbest{.628} & .605 & \priorbest{.546} & .658 & \priorbest{.611} \\
\rowcolor{TableDiana}
\bfseries $1/(1+\sigma_j^2)$ & \oursbest{.678} & \oursbest{.628} & \oursbest{.607} & \oursbest{.551} & \oursbest{.661} & \oursbest{.618} \\
$1/\sigma_j^2$ & .037 & .018 & .032 & .016 & .036 & .028 \\
\midrule
\multicolumn{7}{l}{\textit{TPR at $0.1\%$ FPR}} \\
$1$ (center only) & .489 & .391 & .443 & .301 & .509 & .374 \\
$1/(1+\sigma_j)$ & .534 & .438 & .475 & .353 & \priorbest{.529} & \priorbest{.450} \\
$1/\sqrt{1+\sigma_j^2}$ & \priorbest{.538} & \priorbest{.452} & \priorbest{.481} & \priorbest{.353} & \oursbest{.532} & .447 \\
\rowcolor{TableDiana}
\bfseries $1/(1+\sigma_j^2)$ & \oursbest{.542} & \oursbest{.465} & \oursbest{.482} & \oursbest{.354} & .528 & \oursbest{.473} \\
$1/\sigma_j^2$ & .002 & .002 & .001 & .001 & .002 & .002 \\
\bottomrule[.8pt]
\end{tabular}
}
\endgroup

\end{table}

\mypara{Using more of the null distribution} Define the upper-tail probability $r_j=\sum_{v\in\mathcal V}\ptarget_j(v)\mathbf1\{\gain_j(v)\ge\gain_j^{\mathrm{obs}}\}$. We compare aggregating $-\log r_j$ and $1/2-r_j$ with centered gains and a Cornish--Fisher skewness correction (\Cref{tab:optimality}). The full-null transformations attain lower AUC than the calibrated gain with $\tau=1$. This comparison concerns those transformations and their sequence aggregation; access to the full null distribution does not itself impose an information loss.

\begin{table}[!htbp]
\centering
\caption{\textbf{Alternative token transformations.} AUC with \textsc{Ratio} aggregation on \olmoe. The center-plus-variance row uses $\tau=1$.}
\label{tab:optimality}
% Generated by analysis/make_evaluation_assets.py; do not edit numbers by hand.
\begingroup
\dianatablestyle
\setlength{\tabcolsep}{4pt}
\dianafitwidth{14}{
\begin{tabular}{lrrrrrr}
\toprule[.8pt]
\bfseries Token transformation & \bfseries Stanford & \bfseries Khan & \bfseries Stories & \bfseries AutoMath & \bfseries Web v2 & \bfseries WikiHow \\
\midrule
Center only & \priorbest{.915} & \priorbest{.902} & \priorbest{.896} & \priorbest{.887} & \priorbest{.906} & \priorbest{.897} \\
\rowcolor{TableDiana}
\bfseries Center + variance & \oursbest{.925} & \oursbest{.911} & \oursbest{.903} & \oursbest{.900} & \oursbest{.916} & \oursbest{.911} \\
Cornish--Fisher & .522 & .535 & .518 & .534 & .518 & .530 \\
Full null: $-\log r_j$ & .834 & .800 & .834 & .822 & .861 & .798 \\
Full null: $1/2-r_j$ & .589 & .545 & .609 & .558 & .613 & .587 \\
\bottomrule[.8pt]
\end{tabular}
}
\endgroup

\end{table}

\begin{table}[!htbp]
\centering
\caption{\textbf{Calibration components on \pythia-2.8B.} AUC with \textsc{Ratio} aggregation at epoch two. The variance weight uses $\tau=1$.}
\label{tab:crossarch}
% Generated by analysis/make_evaluation_assets.py; do not edit numbers by hand.
\begingroup
\dianatablestyle
\setlength{\tabcolsep}{4pt}
\dianafitwidth{14}{
\begin{tabular}{lrrrrrr}
\toprule[.8pt]
\bfseries Calibration & \bfseries Stanford & \bfseries Khan & \bfseries Stories & \bfseries AutoMath & \bfseries Web v2 & \bfseries WikiHow \\
\midrule
Center only & \priorbest{.733} & \priorbest{.834} & \priorbest{.693} & \priorbest{.694} & \priorbest{.729} & \priorbest{.687} \\
\rowcolor{TableDiana}
\bfseries Variance, $\tau=1$ & \oursbest{.757} & \oursbest{.862} & \oursbest{.710} & \oursbest{.718} & \oursbest{.750} & \oursbest{.714} \\
\bottomrule[.8pt]
\end{tabular}
}
\endgroup

\end{table}

\FloatBarrier
\section{Alternative Centering Terms}
\label{app:broadness}

\mypara{The centering term as a KL divergence} The log-gain function in \Cref{eq:gain} is $\gain_j(v)=\log[\ptarget_j(v)/\pref_j(v)]$. Substituting this log-ratio into the target-weighted mean gives $\mu_j=\sum_{v\in\mathcal V}\ptarget_j(v)\log[\ptarget_j(v)/\pref_j(v)]=\KL(\ptarget_j\|\pref_j)$, the KL divergence between the target and reference predictions, so the calibrated gain in \Cref{eq:diana} can be written as
\begin{equation*}
\pcal_j
=\frac{\gain_j^{\mathrm{obs}}-\KL(\ptarget_j\|\pref_j)}{\tau+\nullvar_j}.
\end{equation*}
The centering term is therefore the expected gain that fine-tuning adds to a next token drawn from the target's own prediction.

\mypara{Comparison with other centering terms} This forward KL is the centering term used by \ourmethod. \Cref{tab:centering} compares subtracting this mean with subtracting reverse KL, the average of the two KLs, and changes in model confidence. Each term is evaluated with \textsc{Ratio}, \textsc{Diff}, and \wbc on the same $5{,}000$ members and $5{,}000$ non-members per corpus, without variance weighting. Higher scores indicate membership for every variant.

The confidence changes are target-minus-reference differences in entropy, log top-1 probability, and the observed token's logit margin over its strongest competitor. Both signs of the entropy change are included. \rev{Adding the entropy change centers each model's log-probability under that model's own prediction, which is what the local-maximum reasoning of Min-K\%++~\citep{zhang2025} suggests for a gain; it changes the gain by $H(\ptarget_j)-H(\pref_j)$. \ourmethod instead takes both means under the target's prediction. With \textsc{Ratio}, adding the entropy change also lowers the mean TPR at $0.1\%$ FPR from $0.112$ to $0.074$, while forward-KL centering raises it to $0.429$.} Forward-KL centering has the highest AUC on all six corpora with \textsc{Ratio} and \wbc, and on four with \textsc{Diff}. Averaging the two KLs gives slightly higher \textsc{Diff} AUC on Stories and Web Samples v2. These comparisons distinguish the exact centering identity from the empirical ranking of alternatives under a particular aggregation.

\begin{table}[!htbp]
\centering
\caption{\textbf{Centering-term alternatives.} AUC on six \olmoe corpora, with $5{,}000$ target sequences per class. Every aggregation uses the same alternatives and target sequences; all rows omit variance weighting.}
\label{tab:centering}
% Generated by analysis/make_evaluation_assets.py; do not edit numbers by hand.
\begingroup
\dianatablestyle
\setlength{\tabcolsep}{3pt}
\dianafitwidth{14}{
\begin{tabular}{lrrrrrr}
\toprule[.8pt]
\bfseries Centering term & \bfseries Stanford & \bfseries Khan & \bfseries Stories & \bfseries AutoMath & \bfseries Web v2 & \bfseries WikiHow \\
\midrule
\multicolumn{7}{l}{\textit{Ratio aggregation}} \\
Observed gain & .875 & .844 & .860 & .840 & .861 & .826 \\
\rowcolor{TableDiana}
\bfseries Forward KL & \oursbest{.911} & \oursbest{.904} & \oursbest{.894} & \oursbest{.888} & \oursbest{.899} & \oursbest{.896} \\
Reverse KL & .843 & .805 & .878 & .840 & .881 & .836 \\
Mean of KLs & \priorbest{.887} & \priorbest{.867} & \priorbest{.890} & \priorbest{.871} & \priorbest{.894} & \priorbest{.882} \\
Subtract entropy change & .751 & .696 & .755 & .724 & .758 & .713 \\
Add entropy change & .795 & .750 & .802 & .785 & .796 & .811 \\
Subtract top-1 change & .883 & .866 & .865 & .857 & .865 & .859 \\
Subtract margin change & .395 & .415 & .370 & .392 & .390 & .424 \\
\midrule
\multicolumn{7}{l}{\textit{Diff aggregation}} \\
Observed gain & .808 & .789 & .785 & .757 & .807 & .807 \\
\rowcolor{TableDiana}
\bfseries Forward KL & \oursbest{.901} & \oursbest{.887} & \priorbest{.884} & \oursbest{.872} & \priorbest{.890} & \oursbest{.889} \\
Reverse KL & .863 & .821 & .882 & .843 & .884 & .849 \\
Mean of KLs & \priorbest{.892} & \priorbest{.866} & \oursbest{.887} & \priorbest{.865} & \oursbest{.892} & \priorbest{.886} \\
Subtract entropy change & .699 & .703 & .702 & .697 & .707 & .699 \\
Add entropy change & .798 & .751 & .801 & .753 & .799 & .813 \\
Subtract top-1 change & .838 & .796 & .809 & .763 & .835 & .848 \\
Subtract margin change & .343 & .376 & .324 & .349 & .330 & .398 \\
\midrule
\multicolumn{7}{l}{\textit{WBC aggregation}} \\
Observed gain & .889 & .870 & .864 & .839 & .881 & .874 \\
\rowcolor{TableDiana}
\bfseries Forward KL & \oursbest{.908} & \oursbest{.898} & \oursbest{.892} & \oursbest{.886} & \oursbest{.898} & \oursbest{.892} \\
Reverse KL & .891 & .851 & .882 & .866 & .893 & .882 \\
Mean of KLs & \priorbest{.901} & \priorbest{.875} & \priorbest{.890} & \priorbest{.878} & \priorbest{.897} & \priorbest{.892} \\
Subtract entropy change & .777 & .772 & .775 & .770 & .778 & .767 \\
Add entropy change & .780 & .716 & .782 & .731 & .776 & .803 \\
Subtract top-1 change & .862 & .789 & .838 & .756 & .862 & .871 \\
Subtract margin change & .259 & .295 & .269 & .289 & .259 & .264 \\
\bottomrule[.8pt]
\end{tabular}
}
\endgroup

\end{table}

\FloatBarrier
\section{Robustness to $\tau$}
\label{app:floor}

\begin{figure}[!htbp]
\centering
\includegraphics[width=\linewidth]{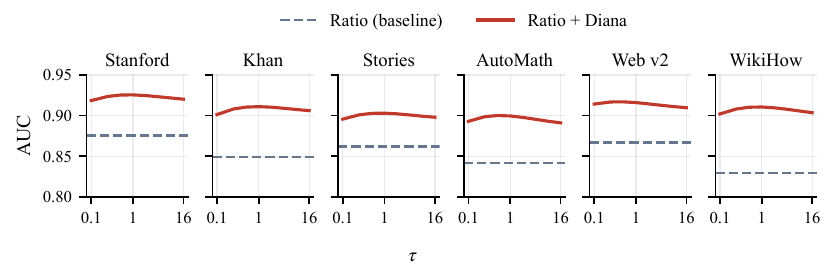}
\caption{\textbf{Sensitivity to $\tau$ by corpus.} The curves from \Cref{fig:sensitivity}b with uncalibrated \textsc{Ratio} baselines, on shared axes. A broad range of fixed $\tau$ values preserves the calibration gain; no pool estimate is used in this sweep.}
\label{fig:floor-by-corpus}
\end{figure}

The hyperparameter $\tau$ in $\scal_j/(\tau+\sigma_j^2)$ can be fixed directly, without an unlabeled pool. Every tested $\tau\in\{0.25,0.5,1,2,4\}$ lies within $0.005$ AUC of the best tested value on each corpus (\Cref{fig:floor-by-corpus}). Across the full positive sweep, $\tau\in\{0.1,0.25,0.5,1,2,4,8,16\}$, all six corpora remain above unadjusted \textsc{Ratio}. With $\tau=0$, AUC falls to $0.798$--$0.850$: a positive variance floor prevents nearly zero variances from receiving excessive weight, while a broad range of fixed values performs similarly.

We therefore use the same fixed $\tau=1$ in the primary, transfer, and supporting evaluations (\Cref{app:compute}). No estimate from the target-sequence pool or model-specific adjustment is needed.

\FloatBarrier
\section{Comparison with Learned Calibrations}
\label{app:learned}

\ourmethod computes its calibration in closed form from the two models' predictions, without membership labels. A natural alternative is to learn a per-token calibration from labeled members and non-members. This appendix tests whether such supervised calibrations improve on the closed form when they are given membership labels and additional per-token features. None does: the best learned calibration reaches a mean TPR of $0.457$ at $0.1\%$ FPR, compared with $0.474$ for \textsc{Ratio}$+$\ourmethod on the same target sequences (\Cref{tab:learned}).

\mypara{Density-ratio classifier} This baseline learns a flexible per-token score. For each token, it uses twelve features: the centered gain, the target-weighted mean gain, the log gain variance, the target and reference log-probabilities, the reverse KL divergence, the changes in entropy, top-1 probability, margin, and rank between the two models, the log $\chi^2$ divergence, and the relative position. A gradient-boosted classifier ($300$ iterations, learning rate $0.1$, $63$ leaves) predicts membership from these features, and the attack score sums its per-token logits over the sequence.

\mypara{Gaussian discriminant fits} These baselines keep \ourmethod's centered gain as the only token-level input but learn how to weight it. Tokens are grouped into bins by their log gain variance and target-weighted mean gain. Within each bin, the member and non-member centered gains are modeled as Gaussians with fitted means. Linear discriminant analysis (LDA) assumes one shared variance per bin, so the per-token log-likelihood ratio is linear in the centered gain, with a bin-dependent slope and intercept. The fitted slope plays the role of \ourmethod's weight $1/(\tau+\sigma_j^2)$. Quadratic discriminant analysis (QDA) fits separate member and non-member variances.

\mypara{Rows of \Cref{tab:learned}}
\begin{itemize}[leftmargin=*,topsep=2pt,itemsep=1pt]
\item \emph{Density ratio, in-domain / LODO}: the classifier above, trained either on half of the target sequences from the same corpus or on the other five corpora.
\item \emph{LDA slope, sum}: sums only the slope term of the LDA log-likelihood ratio over tokens.
\item \emph{LDA + offset, sum}: also adds the bin-dependent intercept.
\item \emph{QDA, sum}: sums the QDA log-likelihood ratio.
\item \emph{LDA + offset, \textsc{Ratio}}: replaces the sum with \textsc{Ratio} aggregation of the same per-token LDA outputs, matching the aggregation used by the comparator.
\end{itemize}

\mypara{Training and comparison protocol} All learned calibrations use membership labels, which \ourmethod does not require. The in-domain density-ratio classifier uses a sequence-level, membership-stratified $50/50$ train/test split within each corpus. All other rows use leave-one-domain-out (LODO) evaluation: they are fit on five corpora and tested on the sixth. Each learned calibration is compared with \textsc{Ratio}$+$\ourmethod ($\tau=1$) on exactly the same test sequences. Because the in-domain split uses a different test subset, its comparator differs slightly ($0.477$ instead of $0.474$).

\mypara{Results} Every learned calibration has lower mean AUC and lower mean TPR at $0.1\%$ FPR than its matched \ourmethod comparator. The density-ratio classifier, despite its twelve features, reaches only $0.331$ in-domain and $0.349$ under LODO. Among the Gaussian fits, adding the intercept improves LDA from $0.392$ to $0.425$, and \textsc{Ratio} aggregation raises it to $0.457$, the closest result to \ourmethod. QDA performs worst, at $0.115$. In these tests, labeled fitting does not recover more membership evidence from the per-token features than the closed-form calibration does without labels.

\begin{table}[!htbp]
\centering
\caption{\textbf{Learned calibrations versus \ourmethod.} Means over six corpora. Each learned calibration uses membership labels; its matched comparator, \textsc{Ratio}$+$\ourmethod with $\tau=1$, uses none and is evaluated on the same test sequences. LODO: fit on five corpora, tested on the sixth.}
\label{tab:learned}
% Generated by analysis/make_evaluation_assets.py; do not edit numbers by hand.
\begingroup
\dianatablestyle
\setlength{\tabcolsep}{3pt}
\dianafitwidth{10}{
\begin{tabular}{lr>{\columncolor{TableFocus}}r>{\columncolor{TableDiana}}r>{\columncolor{TableDiana}}r}
\toprule[.8pt]
 & \multicolumn{2}{c}{\bfseries Learned calibration} & \multicolumn{2}{c}{\bfseries Matched \ourmethod{} variant} \\
\cmidrule(lr){2-3}\cmidrule(lr){4-5}
\bfseries Method / aggregation & AUC & TPR at $0.1\%$ FPR & AUC & TPR at $0.1\%$ FPR \\
\midrule
Density ratio, in-domain & \priorbest{.885} & \priorbest{.331} & \oursbest{.911} & \oursbest{.477} \\
Density ratio, LODO & \priorbest{.889} & \priorbest{.349} & \oursbest{.911} & \oursbest{.474} \\
LDA slope, sum & \priorbest{.900} & \priorbest{.392} & \oursbest{.911} & \oursbest{.474} \\
LDA + offset, sum & \priorbest{.906} & \priorbest{.425} & \oursbest{.911} & \oursbest{.474} \\
QDA, sum & \priorbest{.792} & \priorbest{.115} & \oursbest{.911} & \oursbest{.474} \\
LDA + offset, \textsc{Ratio} & \priorbest{.903} & \priorbest{.457} & \oursbest{.911} & \oursbest{.474} \\
\bottomrule[.8pt]
\end{tabular}
}
\endgroup

\end{table}

\FloatBarrier
\section{Top-$k$ Probability Evaluation}
\label{app:topk}

For each position, we take the union of the two models' top-$k$ token sets. We retain \emph{both} models' probabilities for every token in this union and renormalize each distribution on that support. Their renormalized gain mean and variance, denoted $\mu_{j,k}$ and $\sigma_{j,k}^2$, replace the full-vocabulary moments, while the observed-token gain $\gain_j^{\mathrm{obs}}$ is kept exact. The \textsc{Diff}$+$\ourmethod attack score with top-$k$ moments is the sequence mean of $(\gain_j^{\mathrm{obs}}-\mu_{j,k})/(1+\sigma_{j,k}^2)$: \textsc{Diff} aggregation with $\tau=1$. Its full-vocabulary counterpart uses the same aggregation and $\tau$. Unadjusted \textsc{Diff} provides the matched baseline on the same target sequences; \Cref{tab:topk} also includes \textsc{Ratio}.

This experiment requires cross-model probabilities on the union, as well as the observed token's probability even when it is outside that union. Two independent top-$k$ lists from a conventional API need not expose these quantities. It therefore evaluates how well top-$k$ probabilities approximate the full-vocabulary moments under that access assumption.

\begin{figure}[!htbp]
\centering
\includegraphics[width=\linewidth]{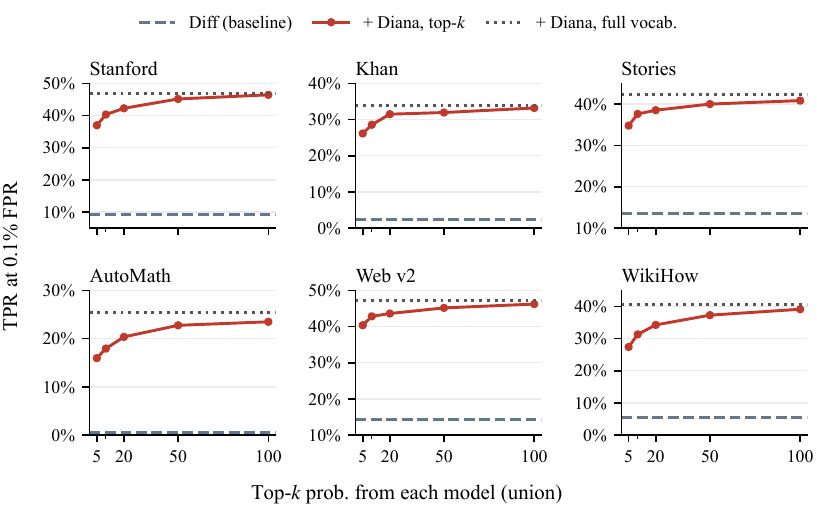}
\caption{\textbf{Top-$k$ moments by corpus.} \textsc{Diff} with and without \ourmethod ($\tau=1$); the dotted line uses full-vocabulary moments. Budgets $k\in\{5,10,20,50,100\}$ use a linear axis; TPR scales vary by corpus.}
\label{fig:topk}
\end{figure}

Even at $k=5$, \textsc{Diff}$+$\ourmethod exceeds both unadjusted attacks in TPR at $0.1\%$ FPR on every corpus, reaching $30.3\%$ on average against unadjusted \textsc{Diff}'s $7.6\%$. At $k=50$, it retains $90\%$--$96\%$ of its full-vocabulary TPR, with mean $37.1\%$ versus $39.4\%$ (\Cref{fig:topk,tab:topk}). Restricting the moments to the top-$k$ union changes the centering term as well as the weight, so these outcomes reflect both approximations.

\begin{table}[!htbp]
\centering
\caption{\textbf{Top-$k$ calibration and unadjusted baselines.} \ourmethod uses exact observed gain, moments on the renormalized support union, $\tau=1$, and \textsc{Diff} aggregation. Budgets are per model.}
\label{tab:topk}
% Generated by analysis/make_evaluation_assets.py; do not edit numbers by hand.
\begingroup
\dianatablestyle
\setlength{\tabcolsep}{5pt}
\dianafitwidth{14}{
\begin{tabular}{lrrrrrr}
\toprule[.8pt]
\bfseries Attack / budget & \bfseries Stanford & \bfseries Khan & \bfseries Stories & \bfseries AutoMath & \bfseries Web v2 & \bfseries WikiHow \\
\midrule
\multicolumn{7}{l}{\textit{AUC}} \\
\textsc{Diff} (raw) & .810 & .796 & .793 & .757 & .814 & .808 \\
\textsc{Ratio} (raw) & .876 & .849 & .862 & .842 & .867 & .830 \\
\addlinespace[2pt]
Top-$5$ & .902 & .882 & .881 & .863 & .894 & .885 \\
Top-$10$ & .908 & .889 & .886 & .874 & .900 & .892 \\
Top-$20$ & .912 & .892 & .889 & .880 & .904 & .896 \\
Top-$50$ & .915 & .893 & .892 & .883 & .906 & .900 \\
Top-$100$ & \priorbest{.916} & \priorbest{.894} & \priorbest{.893} & \priorbest{.884} & \priorbest{.907} & \priorbest{.901} \\
\rowcolor{TableDiana}
\bfseries \ourmethod, full & \oursbest{.918} & \oursbest{.895} & \oursbest{.895} & \oursbest{.886} & \oursbest{.909} & \oursbest{.903} \\
\midrule
\multicolumn{7}{l}{\textit{TPR at $0.1\%$ FPR}} \\
\textsc{Diff} (raw) & .093 & .023 & .136 & .006 & .143 & .055 \\
\textsc{Ratio} (raw) & .146 & .033 & .224 & .025 & .193 & .049 \\
\addlinespace[2pt]
Top-$5$ & .370 & .262 & .348 & .160 & .404 & .274 \\
Top-$10$ & .403 & .286 & .376 & .179 & .428 & .313 \\
Top-$20$ & .423 & .315 & .385 & .204 & .436 & .343 \\
Top-$50$ & .452 & .320 & .400 & .228 & .452 & .373 \\
Top-$100$ & \priorbest{.464} & \priorbest{.332} & \priorbest{.408} & \priorbest{.235} & \priorbest{.462} & \priorbest{.391} \\
\rowcolor{TableDiana}
\bfseries \ourmethod, full & \oursbest{.470} & \oursbest{.339} & \oursbest{.423} & \oursbest{.254} & \oursbest{.472} & \oursbest{.406} \\
\bottomrule[.8pt]
\end{tabular}
}
\endgroup

\end{table}

\FloatBarrier
\section{Utility and Generalization of the Evaluated Targets}
\label{app:utility}

This appendix characterizes every evaluated target checkpoint by its perplexity on member and held-out text, before and after fine-tuning (\Cref{tab:utility}). Two summaries are used throughout. The \emph{gain} is the reduction in held-out perplexity from the pre-trained reference to the target; it measures how much the target has learned about the domain. The \emph{loss gap} is the target's held-out minus member negative log-likelihood per token; it measures how much better the target fits its training sequences than new text from the same domain. A realistic fine-tuning target should show a clear gain, and the loss gap indicates how much membership signal is available. In every row, the reference model's member and held-out perplexities are nearly identical, so differences after fine-tuning come from training.

\mypara{Primary \olmoe targets} On the six Cosmopedia corpora, fine-tuning reduces held-out perplexity by $27$--$37\%$ and member perplexity by $34$--$45\%$, with loss gaps of $0.108$--$0.130$ nats per token. The targets therefore adapt substantially to the domain while fitting their training sequences more closely than held-out text. On the three non-generated corpora, the gain is only $6.9$--$7.2\%$, but the loss gaps are similar or slightly larger ($0.132$--$0.141$).

\mypara{Other model families} The one-epoch Llama-3.1-8B, \pythia-2.8B, OPT-1.3B, and Mamba-1.4B targets reduce held-out perplexity by $28.5$--$37.0\%$, with loss gaps of $0.064$--$0.195$. Qwen2.5-1.5B is the exception: its gain is $4.9\%$ and its loss gap is $0.013$. This small change is consistent with its having the smallest TPR improvement among the target models in \Cref{tab:crossmodel}.

\mypara{Target size} The \pythia size comparison (\Cref{app:transfer}) includes checkpoints with very different loss gaps. The $160$M and $1$B targets have gaps of $0.001$ and $0.017$; attacks are at chance on the $160$M target and weak on the $1$B target (AUC at most $0.629$). The $410$M, $1.4$B, and $2.8$B targets have gains of $36.3$--$39.4\%$ and gaps of $0.074$--$0.106$. The $6.9$B target has a gap of $0.750$, and all attacks on it are saturated.

\mypara{LoRA and DP-SGD} LoRA with ranks $64$ and $16$ keeps most of the gain of full fine-tuning ($34.7\%$ and $32.7\%$) but lowers the loss gap to $0.039$ and $0.017$, matching the weaker attacks on these targets. The DP-SGD rows use \pythia-410M on Khan Academy. Without DP, the loss gap is $0.844$. With DP-SGD, it falls to $0.013$ at $\varepsilon\approx10^5$ and to $0.007$ at $\varepsilon\approx8$ and $4$, where all attacks are close to chance. At these two budgets, the gain also falls to $4.8\%$ and $3.4\%$, so the privacy protection comes with a large loss of utility.

% Resolved 2026-09-21: all 25 utility rows measured. \yuetian{todo: add rest model's utility}
\begin{table}[!htbp]
\centering
\caption{\textbf{Utility and generalization of every evaluated target.} Perplexity (PPL) on member and held-out text for the pre-trained reference $\mref$ and the fine-tuned target $\mtarget$. Gain is the held-out perplexity reduction; loss gap is the target's held-out minus member NLL (nats/token).}
\label{tab:utility}
% Generated by runs/utility_retraining_20260920/build_utility_table.py.
\begingroup
\dianatablestyle
\setlength{\tabcolsep}{4pt}
\dianafitwidth{14}{
\begin{tabular}{lrr>{\columncolor{TableFocus}}r>{\columncolor{TableFocus}}rrr}
\toprule[.8pt]
\multirow{2}{*}{\bfseries Corpus / target} & \multicolumn{2}{c}{\bfseries Member PPL} & \multicolumn{2}{c}{\bfseries Held-out PPL} & \multicolumn{2}{c}{\bfseries Generalization} \\
\cmidrule(lr){2-3}\cmidrule(lr){4-5}\cmidrule(l){6-7}
 & $\mref$ & $\mtarget$ & $\mref$ & $\mtarget$ & Gain (\%) & Loss gap \\
\midrule
\rowcolor{TableGroup}\multicolumn{7}{l}{\textit{OLMoE-1B-7B: corpus}} \\
Stanford & 4.92 & 2.82 & 4.91 & 3.20 & 34.9 & 0.126 \\
Khan & 3.66 & 2.40 & 3.69 & 2.70 & 26.9 & 0.117 \\
Stories & 6.97 & 3.83 & 6.97 & 4.37 & 37.3 & 0.130 \\
AutoMath & 5.21 & 3.27 & 5.22 & 3.64 & 30.2 & 0.108 \\
Web v2 & 6.14 & 3.71 & 6.10 & 4.22 & 30.9 & 0.127 \\
WikiHow & 4.58 & 2.55 & 4.58 & 2.87 & 37.4 & 0.116 \\
XSum & 8.67 & 7.07 & 8.67 & 8.07 & 6.9 & 0.132 \\
CC-News & 8.69 & 6.99 & 8.67 & 8.04 & 7.2 & 0.140 \\
Wikipedia & 8.22 & 6.62 & 8.20 & 7.63 & 7.0 & 0.141 \\
\midrule
\rowcolor{TableGroup}\multicolumn{7}{l}{\textit{Stanford: target model}} \\
Llama-3.1-8B & 3.83 & 2.25 & 3.82 & 2.74 & 28.5 & 0.195 \\
Pythia-160M & 25.72 & 20.04 & 25.71 & 20.05 & 22.0 & 0.001 \\
Pythia-410M & 10.33 & 5.63 & 10.33 & 6.26 & 39.4 & 0.106 \\
Pythia-1B & 8.47 & 5.86 & 8.47 & 5.96 & 29.6 & 0.017 \\
Pythia-1.4B & 7.74 & 4.58 & 7.74 & 4.93 & 36.3 & 0.074 \\
Pythia-2.8B & 6.87 & 3.99 & 6.87 & 4.33 & 37.0 & 0.080 \\
Pythia-6.9B & 6.50 & 1.97 & 6.49 & 4.16 & 35.9 & 0.750 \\
OPT-1.3B & 8.65 & 5.16 & 8.64 & 5.51 & 36.2 & 0.066 \\
Qwen2.5-1.5B & 3.87 & 3.63 & 3.87 & 3.68 & 4.9 & 0.013 \\
Mamba-1.4B & 7.03 & 4.27 & 7.02 & 4.56 & 35.1 & 0.064 \\
\midrule
\rowcolor{TableGroup}\multicolumn{7}{l}{\textit{Training variants: Stanford (LoRA), Khan (DP)}} \\
Pythia-2.8B, LoRA 64 & 6.87 & 4.32 & 6.87 & 4.49 & 34.7 & 0.039 \\
Pythia-2.8B, LoRA 16 & 6.87 & 4.55 & 6.87 & 4.63 & 32.7 & 0.017 \\
Pythia-410M, no DP & 7.30 & 2.04 & 7.35 & 4.74 & 35.5 & 0.844 \\
Pythia-410M, high budget & 7.30 & 6.01 & 7.35 & 6.09 & 17.1 & 0.013 \\
Pythia-410M, DP 8 & 7.30 & 6.95 & 7.35 & 7.00 & 4.8 & 0.007 \\
Pythia-410M, DP 4 & 7.30 & 7.05 & 7.35 & 7.10 & 3.4 & 0.007 \\
\bottomrule[.8pt]
\end{tabular}
}
\endgroup

\end{table}

\FloatBarrier
\section{Empirical Checks of the Calibration}
\label{app:null}

The calibrated gain $\pcal_j=\scal_j/(\tau+\sigma_j^2)$ relies on two quantities that \ourmethod computes from the trained target: the target-weighted mean gain $\mu_j$, which should match the average non-member gain (\Cref{prop:null}), and the variance $\hat{\sigma}_j^2$, which should describe how widely non-member centered gains fluctuate at each prefix. This appendix checks both on held-out text from all six corpora. \Cref{app:nullmeans} extends the non-member check of \Cref{subsec:stat} and confirms that members retain a higher mean. \Cref{app:nullvariance} checks the variance and uses the results to motivate the form of the denominator $\tau+\hat{\sigma}_j^2$.

\mypara{Protocol} For each corpus, we sample $5{,}000$ non-member sequences uniformly without replacement (seed $42$) and score all $511$ predicted positions per sequence with the one-epoch \olmoe target, giving $2{,}555{,}000$ tokens per corpus, all with finite, positive $\hat{\sigma}_j^2$. For binned comparisons, we group tokens into $25$ bins equally spaced in $\log\hat{\sigma}_j^2$ from $-8$ to $2$, keeping both tails in the endpoint bins. Every per-token quantity is computed before averaging. Intervals use $1{,}000$ bootstrap draws of whole sequences.

\subsection{Non-member Mean and Member Separation}
\label{app:nullmeans}

\mypara{Non-member mean} If the target predicts domain continuations well, the gain on the observed token, $\gain_j^{\mathrm{obs}}$, and the target-weighted mean gain $\mu_j$ should agree on average, so the centered gain $\scal_j=\gain_j^{\mathrm{obs}}-\mu_j$ should average zero. \Cref{tab:nullcentering} shows that $\mu_j$ accounts for $91.1$--$93.3\%$ of the average observed non-member gain on every corpus. The remaining centered gain is small and positive, $0.025$--$0.034$ nats. On Stanford, applying the full calibration with $\tau=1$ at each token gives a mean calibrated gain of $0.016$ (95\% interval $[0.0155,0.0167]$), the value shown in \Cref{fig:theory}(b).

\begin{table}[!htbp]
\centering
\caption{\textbf{The target-weighted mean gain explains most non-member gain.} Means over $5$k held-out sequences per corpus (nats). The centered gain is the observed gain minus $\mu_j$; ``Explained'' is the mean of $\mu_j$ divided by the mean observed gain.}
\label{tab:nullcentering}
% Generated 2026-09-23 from moe_mia/report/results/theory_moments_20260920/center_results/moments.json
% (non_members, all-token entry); 5k held-out sequences per corpus, 511 positions each.
\begingroup
\dianatablestyle
\setlength{\tabcolsep}{8pt}
\begin{tabular}{lrrrr}
\toprule[.8pt]
\bfseries Corpus & Observed gain & $\mu_j$ & Centered gain & Explained (\%) \\
\midrule
Stanford & 0.429 & 0.400 & $+$0.029 & 93.3 \\
Khan Acad. & 0.313 & 0.285 & $+$0.028 & 91.1 \\
Stories & 0.468 & 0.433 & $+$0.034 & 92.7 \\
AutoMath & 0.360 & 0.335 & $+$0.025 & 93.1 \\
Web v2 & 0.370 & 0.341 & $+$0.028 & 92.3 \\
WikiHow & 0.467 & 0.434 & $+$0.033 & 92.9 \\
\bottomrule[.8pt]
\end{tabular}
\endgroup

\end{table}

\mypara{Member separation} Removing the non-member mean is useful only if members still retain a larger gain. \Cref{tab:nullstats} compares the first $5$k member and $5$k non-member records of each one-epoch target, using all valid predicted positions. Member means are $0.122$--$0.152$ nats and exceed non-member means by $0.097$--$0.118$ nats on every corpus. The non-member means, $0.025$--$0.035$ nats, have sequence-bootstrap $95\%$ intervals that exclude zero; they quantify the remaining departure from exact centering in \Cref{eq:proxybias}.

\begin{table}[!htbp]
\centering
\caption{\textbf{Members retain higher centered means across corpora.} Each class contains $5$k sequences. Separation is the member mean minus the non-member mean.}
\label{tab:nullstats}
% Generated by analysis/make_evaluation_assets.py; do not edit numbers by hand.
\begingroup
\dianatablestyle
\setlength{\tabcolsep}{10pt}
\begin{tabular}{lrrr}
\toprule[.8pt]
\bfseries \multirow{2}{*}{Corpus} & \multicolumn{3}{c}{\bfseries Centered gain (nats)} \\
\cmidrule(lr){2-4}
 & Mean, $M=0$ & Mean, $M=1$ & Separation \\
\midrule
Stanford & $+$0.028 & $+$0.142 & $+$0.114 \\
Khan Acad. & $+$0.029 & $+$0.127 & $+$0.098 \\
Stories & $+$0.035 & $+$0.152 & $+$0.117 \\
AutoMath & $+$0.025 & $+$0.122 & $+$0.097 \\
Web v2 & $+$0.029 & $+$0.147 & $+$0.118 \\
WikiHow & $+$0.033 & $+$0.137 & $+$0.104 \\
\bottomrule[.8pt]
\end{tabular}
\endgroup
% Source: nonmember_noise_stats.json; 5k+5k sequences per corpus; sequence-level tests.

\end{table}

\FloatBarrier
\subsection{Non-member Variance and the Form of the Denominator}
\label{app:nullvariance}
\label{app:responsefit}

A near-zero average does not make individual non-member gains small. Variance weighting assumes that $\hat{\sigma}_j^2$ measures their spread at each prefix. We first state what the model predicts, then check it directly and after calibration, and finally use the results to motivate each part of the denominator.

\mypara{Prediction} Under the non-member model of \Cref{prop:null}, the observed token follows the same distribution that defines $\mu_j$ and $\sigma_j^2$. The centered gain then has conditional mean zero, so its expected square equals its variance:
\begin{equation}
\E[\scal_j^2\mid X_{<j},M=0]
=\E[(\gain_j^{\mathrm{obs}})^2\mid X_{<j},M=0]-\mu_j^2
=\sigma_j^2.
\label{eq:null_second_moment_check}
\end{equation}
Because $\tau+\sigma_j^2$ is fixed at the prefix, the calibrated gain satisfies
\begin{equation}
\E[\pcal_j^2\mid X_{<j},M=0]
=\frac{\sigma_j^2}{(\tau+\sigma_j^2)^2}.
\label{eq:calibrated_null_moment}
\end{equation}
On a trained target we evaluate both predictions with the computed variance $\hat{\sigma}_j^2$ in place of $\sigma_j^2$, with no fitted parameters.

\mypara{Direct check} \Cref{tab:nullvariance} compares the measured mean of $\scal_j^2$ with the mean of $\hat{\sigma}_j^2$. Across the $25$ variance bins, $\hat{\sigma}_j^2$ predicts the measured $\scal_j^2$ with token-weighted $R^2$ of $0.993$--$0.999$, and over all tokens the measured value exceeds the prediction by only $2$--$7\%$. The same agreement holds after calibration: with $\tau=1$, \Cref{eq:calibrated_null_moment} predicts the measured $\pcal_j^2$ with $R^2$ of $0.977$--$0.999$, and measured values exceed predictions by $0.2$--$9.1\%$. On Stanford, the paired difference between measured and predicted $\pcal_j^2$ has a $95\%$ interval of $[-0.0004,0.0009]$, which includes zero. The computed variance therefore captures the scale of non-member fluctuations that the calibration divides by.

\begin{table}[!htbp]
\centering
\caption{\textbf{The computed variance predicts the spread of non-member centered gains.} Overall means over $5$k held-out sequences per corpus. $R^2$ compares bin means with the unfitted predictions $\hat{\sigma}_j^2$ (\Cref{eq:null_second_moment_check}) and $\hat{\sigma}_j^2/(1+\hat{\sigma}_j^2)^2$ (\Cref{eq:calibrated_null_moment}). The last two columns average the per-token ratio $\scal_j^2/\hat{\sigma}_j^2$, whose predicted value is one, below and above $\hat{\sigma}_j^2=0.01$.}
\label{tab:nullvariance}
% Generated 2026-09-23 from moe_mia/report/results/tau1_20260921/calibrated_corpora/calibrated_null_*.json (tau=1)
% and theory_moments_20260920/center_results/moments.json (standardized_squared_residual); token-weighted over 25 bins.
\begingroup
\dianatablestyle
\setlength{\tabcolsep}{4pt}
\begin{tabular}{lrrrrrr}
\toprule[.8pt]
 & \multicolumn{2}{c}{\bfseries Overall mean} & \multicolumn{2}{c}{\bfseries $R^2$ across bins} & \multicolumn{2}{c}{\bfseries Mean $\scal_j^2/\hat{\sigma}_j^2$} \\
\cmidrule(lr){2-3}\cmidrule(lr){4-5}\cmidrule(l){6-7}
\bfseries Corpus & $\hat{\sigma}_j^2$ & $\scal_j^2$ & $\scal_j^2$ vs.\ $\hat{\sigma}_j^2$ & $\pcal_j^2$ vs.\ pred. & $\hat{\sigma}_j^2<0.01$ & $\hat{\sigma}_j^2\ge0.01$ \\
\midrule
Stanford & 0.597 & 0.609 & 0.999 & 0.999 & 1.19 & 0.96 \\
Khan Acad. & 0.439 & 0.463 & 0.994 & 0.994 & 1.23 & 1.04 \\
Stories & 0.739 & 0.776 & 0.996 & 0.991 & 1.06 & 1.02 \\
AutoMath & 0.589 & 0.632 & 0.996 & 0.977 & 3.56 & 1.36 \\
Web v2 & 0.584 & 0.617 & 0.993 & 0.993 & 1.49 & 1.02 \\
WikiHow & 0.647 & 0.673 & 0.996 & 0.997 & 2.00 & 0.97 \\
\bottomrule[.8pt]
\end{tabular}
\endgroup

\end{table}

\mypara{Why divide by the variance} Because the spread of non-member centered gains follows $\hat{\sigma}_j^2$, the same positive centered gain is weaker evidence of membership at a prefix with large $\hat{\sigma}_j^2$. The member signal shows the matching pattern. Pooling the full feature collections of the six corpora, with the same $25$ bin edges, the member--non-member difference in mean centered gain rises with $\hat{\sigma}_j^2$ and then levels off. The saturating form $A\hat{\sigma}_j^2/(\tau_{\mathrm{fit}}+\hat{\sigma}_j^2)$ fits the bin means with weighted $R^2=0.998$ ($A=0.549$ nats, $\tau_{\mathrm{fit}}=1.647$ nats$^2$), whereas a difference proportional to $\hat{\sigma}_j^2$ fits with $R^2=0.829$. The saturating fit weights each bin by the inverse square of the standard error of its difference. Consider a weighted sum $\sum_jw_j\scal_j$ in which the weight $w_j$ depends only on the prefix, token $j$ has mean difference $b_j$ between the classes, and non-member variance $\sigma_j^2$. Conditional centering removes the cross terms from the non-member variance, which becomes $\sum_jw_j^2\sigma_j^2$. By the Cauchy--Schwarz inequality, the ratio of the squared mean difference $(\sum_jw_jb_j)^2$ to this variance is largest when $w_j\propto b_j/\sigma_j^2$. With the fitted $b_j\propto\sigma_j^2/(\tau_{\mathrm{fit}}+\sigma_j^2)$, this gives $w_j\propto1/(\tau_{\mathrm{fit}}+\sigma_j^2)$, the form of \ourmethod's weight. A difference proportional to $\sigma_j^2$ would instead make equal weights best. This calculation motivates the shape of the weight rather than deriving it: the fit uses binned averages, and the host attacks aggregate calibrated gains in their own ways.

\mypara{Why add a variance floor} The last two columns of \Cref{tab:nullvariance} show where the variance estimate is least accurate. At near-deterministic prefixes with $\hat{\sigma}_j^2<0.01$, which contain $11$--$17\%$ of tokens, the per-token ratio $\scal_j^2/\hat{\sigma}_j^2$ averages $1.06$--$3.56$ instead of one: $\hat{\sigma}_j^2$ underestimates the spread there. The weight $1/\hat{\sigma}_j^2$ would amplify these tokens, consistent with the collapse of detection at $\tau=0$ (\Cref{tab:ablation}). With $\tau>0$, every weight is at most $1/\tau$, so these tokens contribute little after calibration. The fitted $\tau_{\mathrm{fit}}=1.647$ lies inside the range $\tau\in[0.25,4]$ over which AUC stays within $0.005$ of the best tested value (\Cref{app:floor}), which supports the fixed choice $\tau=1$.

\FloatBarrier
% Excluded from the paper on 2026-09-22. Former Appendix M: Figure 10 and Table 25.
% \input{sections/appendix/a05_evidence}
\section{Member Gains over Training}
\label{app:ladder}

\Cref{prop:concave} predicts that the mean centered member gain is concave in the memorization strength, and the saturation argument in \Cref{subsec:measure} predicts that it eventually falls as the memorized token dominates the mean removed by centering. This appendix describes the training ladder behind \Cref{fig:theory}(a), reports the calibrated gain on the same tokens, and explains how the plotted token probability relates to the model.

\mypara{Checkpoint protocol} We train the \olmoe Stanford target for twenty epochs at learning rate $2\times10^{-6}$ with three seeds, saving a checkpoint every $625$ steps (one epoch). At each checkpoint, we score the same $800$ member sequences per seed and average three per-token quantities over their $511$ predicted positions: the target's probability of the observed token, $u_j=\ptarget_j(x_j)$; the centered gain $\scal_j$; and the calibrated gain $\pcal_j=\scal_j/(1+\hat{\sigma}_j^2)$, where $\hat{\sigma}_j^2$ is the variance computed from the target (\Cref{subsec:stat}). We verify that sequence indices, sequence lengths, and reference log-probabilities match across checkpoints, and then average the three seeds.

\mypara{Centered and calibrated trajectories} \Cref{tab:laddertrajectory} lists the checkpoint means. The token probability $\bar u$ increases throughout training, from $0.574$ to $0.956$. The mean centered gain rises from $0.121$, peaks at $0.238$ in epoch six, and falls to $0.089$ by epoch twenty, with the peak at epoch six in every seed. The mean calibrated gain follows the same rise and fall but peaks earlier, at $0.0926$ in epoch four, again in every seed. The difference comes from the variance: the mean $\hat{\sigma}_j^2$ also rises until epoch six, so dividing by $1+\hat{\sigma}_j^2$ reduces the calibrated gains most around the peak of the centered gains. The calibrated mean remains positive at every checkpoint, ending at $0.0362$, consistent with \Cref{prop:member}.

\begin{table}[!htbp]
\centering
\caption{\textbf{Member gains over training.} \olmoe on Stanford; means over the same $800$ member sequences per seed, averaged over three seeds. The calibrated gain uses $\tau=1$. \rev{Held-out PPL is the target's perplexity on $800$ non-member sequences per seed; the pre-trained model's is $4.93$.} Selected epochs of the twenty-epoch ladder.}
\label{tab:laddertrajectory}
% Generated 2026-09-23 from moe_mia/report/results/member_calibration_20260923/member_calibration_ladder.json;
% token-weighted means over 800 member sequences per seed, averaged over three seeds; tau=1.
% Held-out PPL added 2026-11-16 (rebuttal) from rebuttal/analysis/results/ladder_ppl.json: target perplexity on the
% 800 non-member sequences per seed of the same runs (exp of token-weighted NLL), averaged over seeds; reference 4.93.
\begingroup
\dianatablestyle
\setlength{\tabcolsep}{8pt}
\begin{tabular}{rrrrrr}
\toprule[.8pt]
\bfseries Epoch & Token prob.\ $\bar u$ & Centered gain & $\hat{\sigma}_j^2$ & Calibrated gain & \rev{Held-out PPL} \\
\midrule
1 & 0.574 & 0.121 & 0.599 & 0.0670 & \rev{3.26} \\
2 & 0.610 & 0.179 & 0.682 & 0.0877 & \rev{3.19} \\
4 & 0.677 & 0.229 & 0.833 & 0.0926 & \rev{3.34} \\
6 & 0.746 & 0.238 & 0.889 & 0.0862 & \rev{3.82} \\
8 & 0.812 & 0.214 & 0.849 & 0.0743 & \rev{4.75} \\
10 & 0.866 & 0.186 & 0.746 & 0.0650 & \rev{6.23} \\
15 & 0.938 & 0.114 & 0.495 & 0.0438 & \rev{12.18} \\
20 & 0.956 & 0.089 & 0.401 & 0.0362 & \rev{16.85} \\
\bottomrule[.8pt]
\end{tabular}
\endgroup

\end{table}

\mypara{From memorization strength to token probability} Memorization strength is not observable, so \Cref{fig:theory}(a) uses the token probability as its horizontal axis. For one prefix and observed token $x_j$, write $u=p_j^{+}(x_j)$. Under \Cref{eq:mixture}, $u=p_j^{\mathcal D}(x_j)+(1-p_j^{\mathcal D}(x_j))\alpha_j$, so $u$ increases linearly with $\alpha_j$. Substituting $\alpha_j=(u-p_j^{\mathcal D}(x_j))/(1-p_j^{\mathcal D}(x_j))$ into \Cref{eq:member} gives
\begin{equation}
\scal_j=(1-u)\left[\operatorname{logit}(u)-\operatorname{logit}\bigl(p_j^{\mathcal D}(x_j)\bigr)+\frac{\log[p_j^{\mathcal D}(x_j)/p_j^{\mathrm R}(x_j)]-\KL(p_j^{\mathcal D}\|p_j^{\mathrm R})}{1-p_j^{\mathcal D}(x_j)}\right],
\label{eq:ladder_probability}
\end{equation}
where $\operatorname{logit}(u)=\log[u/(1-u)]$. For a fixed token, the last term inside the brackets is a constant, so it contributes a term linear in $u$. The first term, $(1-u)\operatorname{logit}(u)$, has second derivative $-1/[u^2(1-u)]<0$ (\Cref{eq:reinforcement_concavity}). Each token's centered gain is therefore concave in its observed probability, as it is in $\alpha_j$.

\mypara{Fitted shape of the checkpoint means} The checkpoint means pool tokens with different domain probabilities and memorization strengths, so \Cref{eq:ladder_probability} cannot be applied to them directly. We instead compare their trend with the two-parameter family $h(u)=\lambda(1-u)[\operatorname{logit}(u)-\operatorname{logit}(\pi)]$ evaluated at $u=\bar u$. The amplitude $\lambda>0$ allows an overall scale, and $\pi\in(0,1)$ is an effective baseline that absorbs the constant term. Ordinary least squares over the twenty checkpoint means, with equal weights, gives $\lambda=0.661$, $\pi=0.438$, and $R^2=0.952$; this is the dashed curve in \Cref{fig:theory}(a). The fit tests whether the pooled trajectory has the predicted rise and fall. Neither fitted parameter estimates a model quantity: $\pi$ is not the domain probability, and $\bar u$ is not the mean memorization strength.

\mypara{Following individual tokens} Pooling mixes tokens with different domain probabilities, which flattens the relation in \Cref{eq:ladder_probability}. Following each token across checkpoints removes this variation. For a fixed token, \Cref{eq:ladder_probability} predicts that $\scal_j/(1-u_j)$ is linear in $\operatorname{logit}(u_j)$ with slope one. We test this on a separate ten-epoch run of the same recipe, using its ten checkpoints, three seeds, and $600$ member sequences per seed, keeping tokens whose probability lies in $[0.02,0.97]$. A regression with a separate intercept for each token gives slope $0.74$, and the median of the per-token slopes is $0.80$. Pooling different tokens without per-token intercepts gives slope $0.23$. Continuing domain adaptation, which changes the effective domain probability during training, and measurement noise can both lower the within-token slope below one.

\mypara{Relation to detection} The attacks saturate before the centered gain turns over. On the first five epochs of the same recipe, evaluated with $1{,}500$ target sequences per class, all three attacks exceed $99.4\%$ TPR at $0.1\%$ FPR by epoch four (\Cref{tab:laddermetrics}). \rev{The later decrease of the centered gain does not reduce detection. Scoring $800$ non-members per seed at every checkpoint of the twenty-epoch ladder, all three attacks detect every member at $1\%$ FPR from epoch four on, while the centered gain falls from $0.238$ at epoch six to $0.089$ at epoch twenty; its standard deviation over member tokens falls with it, from $0.755$ to $0.298$. The decrease also begins only after the model starts to overfit: held-out perplexity is lowest at epoch two and exceeds the pre-trained model's $4.93$ from epoch nine on (\Cref{tab:laddertrajectory}).}

\FloatBarrier
% Excluded from the paper on 2026-09-22. Former Appendix O: tilt diagnostic and clipping ablation.
% \input{sections/appendix/a17_tilt}
\clearpage
\section{Notation}
\label{app:notation}

\autoref{tab:notation} collects the symbols used in the paper, grouped by role.

\begin{table}[!htbp]
\centering
\caption{\textbf{Notation used in the paper.}}
\label{tab:notation}
\begingroup\dianatablestyle\fontsize{9.5}{11.5}\selectfont
\begin{tabular}{@{}>{\raggedright\arraybackslash}p{.29\linewidth}@{\hspace{12pt}}>{\raggedright\arraybackslash}p{\dimexpr.71\linewidth-12pt\relax}@{}}
\toprule[.8pt]
\bfseries Symbol & \bfseries Meaning \\
\midrule
\multicolumn{2}{l}{\textit{Data and setting}} \\
$\mathbf x=(x_1,\dots,x_n)$ & target text sequence; positions $j\in\{2,\dots,n\}$ \\
$x_{<j}$;\;\; $x_j$ & realized prefix at position $j$; observed next token \\
$X_{<j},\,X_j$ & random prefix and next token; $X_j$ is also the memorized-token draw in the member proof \\
$\mathcal V$, $V$ & vocabulary and its size \\
$M\in\{0,1\}$ & fine-tuning membership indicator of the target sequence \\
$\mathcal A$ & host attack's aggregation rule (mean, normalized mean, sign test) \\
\midrule
\multicolumn{2}{l}{\textit{Models and distributions}} \\
$\mtarget$, $\mref$ & fine-tuned target model; pre-trained reference model \\
$\ptarget_j$, $\pref_j$ & their next-token distributions at prefix $x_{<j}$ \\
$\ell^{\mathrm T}$, $\ell^{\mathrm R}$ & sequence losses under target and reference (\Cref{sec:pre}) \\
$\mathcal D$, $p_j^{\mathcal D}$ & fine-tuning text distribution and its next-token law at $x_{<j}$ \\
$p_j^{-}$, $p_j^{+}$ & mean predictions without / with the target sequence \\
$\alpha_j$ & memorization strength; mixture weight on the memorized token (\Cref{eq:mixture}) \\
\midrule
\multicolumn{2}{l}{\textit{Per-token quantities}} \\
$\gain_j(v)$ & log-gain function evaluated at token $v$; $(\gain_j(v))_{v\in\mathcal V}$ is the gain vector \\
$\gain_j^{\mathrm{obs}}$ & observed gain $\gain_j(x_j)$, used to form sequence-level attack scores \\
$\mu_j$ & target-weighted mean gain $\E_{\ptarget_j}[\gain_j]=\KL(\ptarget_j\|\pref_j)$ \\
$\nullvar_j$ & target-weighted gain variance $\Var_{\ptarget_j}[\gain_j]$ \\
$\hat{\sigma}_j^2$ & variance computed from a trained target in the empirical checks (\Cref{subsec:stat}) \\
$\scal_j$ & centered gain $\gain_j^{\mathrm{obs}}-\mu_j$ in the membership case under consideration \\
$\pcal_j$ & calibrated gain $\scal_j/(\tau+\nullvar_j)$, \Cref{eq:diana} \\
% Weight-and-tilt group excluded with Proposition 3; the shared floor remains below.
% \midrule
% \multicolumn{2}{l}{\textit{Weight and tilt}} \\
$\tau$ & hyperparameter acting as a variance floor; $\tau=1$ except in the $\tau$ sweep and ablation \\
% $q_{\eta,j}$, $\eta$ & local next-token distribution with mean centered gain $\eta$; the gain function stays fixed (\Cref{app:weight}) \\
% $\theta_j(\eta)$, $\psi_j$ & tilt parameter and log-normalizer (\Cref{eq:tilt}) \\
% $w_j$, $T_w$, $\mathcal R_\tau$ & prefix-dependent weight, sequence-level weighted score, and regularized sensitivity \\
\bottomrule[.8pt]
\end{tabular}
\endgroup
\end{table}

\FloatBarrier
% Added 2026-11-13 (rebuttal): placed last so earlier appendix letters and table numbers are unchanged.
% Added 2026-11-13 (rebuttal, Reviewer vhBq Q3). Numbers: rebuttal/analysis/results/thresholds_conformal.txt.
% Placed after the notation appendix so that existing appendix letters and table numbers do not change.
\clearpage
\section{\rev{Threshold Selection from Known Non-members}}
\label{app:threshold}

\rev{The operating points in the other tables fix the FPR on the evaluated non-members. A threshold can instead be set in advance from a small set of known non-members~\citep{ye2022enhanced}. For a target FPR $\alpha$, we draw $2{,}000$ non-members from each primary corpus, set the threshold to the $\lceil(1-\alpha)(2000+1)\rceil$-th smallest of their scores, and apply it to all remaining target sequences. \Cref{tab:threshold} reports the realized FPR and TPR, averaged over the six corpora and $200$ random draws of the $2{,}000$ non-members. It also reports precision, the fraction of flagged sequences that are members, when a fraction $\pi$ of the candidates are members: $\pi\,\mathrm{TPR}/(\pi\,\mathrm{TPR}+(1-\pi)\,\mathrm{FPR})$. On average the thresholds give the intended FPR, and \textsc{Ratio}$+$\ourmethod has the highest TPR and precision at both targets.}

\begin{table}[!h]
\centering
\caption{\rev{\textbf{Thresholds chosen from $2{,}000$ known non-members.} Means over the six \olmoe corpora and $200$ random draws; the range is the $5$--$95\%$ interval of the realized FPR. Precision is given for candidate pools in which a fraction $\pi$ of the sequences are members.}}
\label{tab:threshold}
\begingroup
\dianatablestyle
\revcolor
\setlength{\tabcolsep}{6pt}
\begin{tabular}{llrrrrrr}
\toprule[.8pt]
 & & \multicolumn{2}{c}{\bfseries Realized FPR (\%)} & & \multicolumn{3}{c}{\bfseries Precision} \\
\cmidrule(lr){3-4}\cmidrule(l){6-8}
\bfseries Target FPR & \bfseries Attack & Mean & $5$--$95\%$ & \bfseries TPR & $\pi=10\%$ & $\pi=1\%$ & $\pi=0.1\%$ \\
\midrule
$1\%$ & \textsc{Ratio} & 1.01 & 0.64--1.43 & .298 & .765 & .229 & .029 \\
$1\%$ & \wbc & 1.00 & 0.63--1.42 & .447 & .832 & .311 & .043 \\
$1\%$ & \textsc{Ratio}$+$\ourmethod & 1.00 & 0.63--1.44 & \textbf{.623} & \textbf{.873} & \textbf{.385} & \textbf{.059} \\
\midrule
$0.1\%$ & \textsc{Ratio} & 0.099 & 0.013--0.250 & .102 & .920 & .510 & .094 \\
$0.1\%$ & \wbc & 0.099 & 0.011--0.233 & .240 & .964 & .709 & .195 \\
$0.1\%$ & \textsc{Ratio}$+$\ourmethod & 0.105 & 0.013--0.263 & \textbf{.454} & \textbf{.980} & \textbf{.813} & \textbf{.301} \\
\bottomrule[.8pt]
\end{tabular}
\endgroup
\end{table}

\end{document}